%% file: ms.tex
\documentclass[11pt,letterpaper]{article}
\usepackage[top=1.15in,bottom=0.98in,left=0.94in,right=0.94in]{geometry}
\usepackage[T1]{fontenc}
\usepackage{lmodern}
\usepackage{microtype}
\usepackage{amsmath,amssymb,amsthm}
\usepackage{graphicx,booktabs,array}
\usepackage[font=small,labelfont=bf]{caption}
\usepackage{xcolor}
\usepackage[authoryear,round]{natbib}
\usepackage{hyperref}

\definecolor{ink}{HTML}{183949}
\hypersetup{
  colorlinks=true, linkcolor=ink, citecolor=ink, urlcolor=ink,
  pdftitle={Frozen RNA Foundation Models Already Generalize: On-Policy Iterative Refinement with Vizsla},
  pdfauthor={Qunbo Zhou},
  pdfsubject={Preprint on post-training and test-time scaling for frozen RNA foundation models},
  pdfkeywords={RNA secondary structure, frozen foundation models, on-policy distillation, test-time scaling, out-of-distribution generalization}
}
\providecommand{\doi}[1]{\href{https://doi.org/#1}{#1}}
\newcommand{\fscore}{\ensuremath{F_1}}
\newtheorem{proposition}{Proposition}
\newcounter{algorithm}
\input{tables/values}
\input{tables/values_imrad}

\begin{document}
\thispagestyle{plain}
\begingroup
\noindent{\LARGE\bfseries Frozen RNA Foundation Models Already Generalize:\\On-Policy Iterative Refinement with Vizsla\par}
\vspace{10pt}
\noindent{\large Qunbo Zhou}\par
\noindent Colby College\par
\noindent\href{mailto:qzhou29@colby.edu}{qzhou29@colby.edu}\quad\textbar\quad
\href{https://github.com/bobzhou-source/vizsla-rna}{github.com/bobzhou-source/vizsla-rna}\par
\vspace{8pt}
\noindent{\color{ink}\rule{\linewidth}{0.55pt}}\par
\endgroup

\section*{Abstract}
{\hyphenpenalty=10000 \exhyphenpenalty=10000
RNA foundation models predict secondary structure accurately within familiar families but often generalize poorly to new ones. Here, we show that a decoder can recover transferable folding patterns from these models without updating their weights. Our method, Vizsla, combines intermediate layers of frozen RNA foundation models with thermodynamic pairing probabilities to predict a two-dimensional map of base pairs. Vizsla encodes the sequence once, then revises the map by preserving confident stems and reconsidering competing pairs. Training on incomplete reference structures teaches the decoder to add missing pairs but gives it no examples of incorrect pairs to remove. We therefore train it for one additional epoch on its own partial predictions, with three teachers providing feedback on each candidate pair. On 18,718 RNAs from held-out families in CHANRG, increasing refinement from one to eight rounds lowers F1 under supervised training alone but raises it after on-policy distillation in all three variants. On RNAs of at least 280 nucleotides, replacing the baseline decoder on frozen RiboLoop with Vizsla reduces the false positive rate for pseudoknots by a factor of 28. Combining three open-weight encoders with 1.66 million trainable parameters, Vizsla-Open improves equal-stratum F1 by 17.2 points over RiNALMo-651M and 7.4 over structRFM. In leave-one-family-out tests on ArchiveII, Vizsla outperforms Loop-148M on all nine matched families without distillation, gaining 13.3 macro F1 points. \hfil\break Code and adapter weights are available at \url{https://github.com/bobzhou-source/vizsla-rna}.\par}

\section{Introduction}
\label{sec:intro}
Over 2025 and 2026, RNA foundation models advanced across three pretraining lines: large masked-language and evolutionary sequence encoders such as RiNALMo \citep{rinalmo} and Orthrus \citep{orthrus}, motif- and structure-guided pretraining in ERNIE-RNA \citep{ernierna} and structRFM \citep{structrfm}, and weight-shared recurrent-depth transformers \citep{universaltransformer,huginn} adapted to RNA in Eco-RNA \citep{ecorna} and RiboLoop \citep{riboloop}. Yet on the homology- and clan-audited CHANRG benchmark \citep{chanrg}, RNA foundation models retain under one-third of their in-distribution accuracy on unseen families and Rfam clans, falling behind specialized motif-energy BPfold \citep{bpfold} and 3D-PDB-supervised OFoldNA-SS \citep{ofoldna}. Studying nine RNA transfer benchmarks, \citet{li2026understanding} found that frozen final-layer probing consistently trailed full fine-tuning, and left open whether non-final-layer or parameter-efficient adaptation can avoid overwriting pretrained weights.

\begin{figure}[!t]
  \centering
  \includegraphics[width=\linewidth]{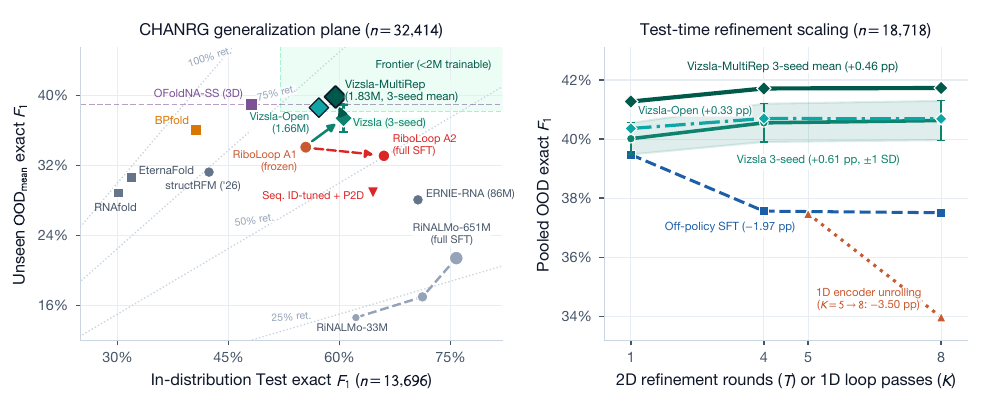}
  \caption{\textbf{Transfer and test-time scaling on CHANRG.} Left, ID exact \fscore{} versus equal-stratum OOD exact \fscore{}. Rays indicate constant retention of ID accuracy. The arrow connects frozen and fine-tuned RiboLoop. Right, pooled OOD exact \fscore{} as a function of encoder passes ($K$) or pair refinement rounds ($T$). Vizsla and Vizsla-MultiRep average three fits each; Vizsla-Open uses one.}
  \label{fig:hero}
\end{figure}

We test four frozen RNA foundation models ($86\mathrm{M}$ to $651\mathrm{M}$ parameters) and show that pretrained encoders do not lack cross-clan structure; instead, out-of-distribution (OOD) collapse and negative test-time scaling come from two post-training mismatches (Fig.~\ref{fig:hero}):
\begin{enumerate}
  \item \textbf{Depth mismatch and fine-tuning erasure:} Pairwise folding information sits in interior layers and recurrent passes, while final masked-language-modeling (MLM) layers receive only $2.9\%$ to $20.1\%$ of learned structural weight (and standard BF16 inference overflows interior activations of RiNALMo-651M at $1{,}024$ tokens). Conversely, full fine-tuning \citep{fesser2026posttraining} or sequential stage tuning \citep{nemotroncascade2} overwrites cross-clan invariance onto dominant training families.
  \item \textbf{1D recurrence drift and off-policy 2D exposure bias:} Unrolling RiboLoop-160M from $K=5$ to $K=8$ sequence passes never recycles 2D base-pair constraints, losing $-3.50$ OOD points and hallucinating false pseudoknots on \metricpct{a1_t5}{ood_fp_pk}\% of pseudoknot-free OOD RNAs ($98.4\%$ to $100\%$ above $280$~nt). Moving iteration into a teacher-forced 2D pair head still loses $-1.97$ points from $T=1$ to $T=8$ because clean reference subsets never expose the scorer to its own intermediate false-positive pairs.
\end{enumerate}

\begin{figure}[!t]
  \centering
  \includegraphics[width=\linewidth]{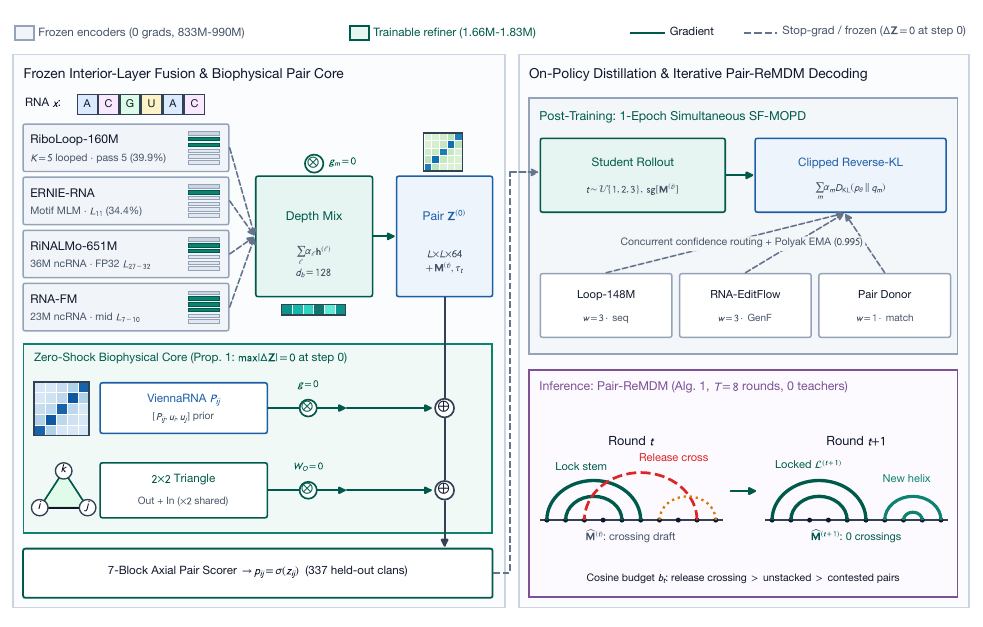}
  \caption{\textbf{Vizsla architecture and on-policy iterative post-training.} \emph{Left:} Frozen pretrained RNA encoders ($833\mathrm{M}$ to $990\mathrm{M}$ frozen parameters; zero encoder gradients) feed a learned interior-layer softmax depth mix ($d_b=128$) with zero-initialized secondary gates ($g_m=0$). Candidate pairs $Z^{(0)}$ pass through a zero-shock biophysical core injecting soft ViennaRNA marginals $[P_{ij},u_i,u_j]$ ($g=0$) and $2\times 2$ weight-shared triangle multiplicative updates ($W_O=0$) at exact step-0 identity ($\max|\Delta Z|=0$; Proposition~\ref{prop:identity}) ahead of a seven-block axial scorer selected on $337$ held-out Rfam clans and families. \emph{Right:} One simultaneous on-policy distillation epoch (SF-MOPD) rolls out the student's own partial matchings $M^{(t)}$ under stop-gradient and minimizes confidence-routed, clipped reverse-KL against three concurrent teachers with Polyak EMA ($0.995$), supporting teacher-free $T=8$ Pair-ReMDM stem locking and crossing release at test time.}
  \label{fig:architecture}
\end{figure}

We address both problems with \textbf{Vizsla}, a two-pillar post-training method that keeps all pretrained RNA encoders $100\%$ frozen (Fig.~\ref{fig:architecture}). The first pillar extracts learned depth-mixture weights across all interior encoder states via zero-initialized secondary trunk gates, soft ViennaRNA partition-function marginals, and $2\times 2$ weight-shared triangle multiplicative updates initialized at exact step-0 functional identity ($\max|\Delta Z|=0$; Proposition~\ref{prop:identity}), fitted briefly under clan-disjoint checkpoint selection. The second pillar runs a single epoch of simultaneous multi-teacher on-policy distillation \citep{mopd,minimaxm4} on the student's own partial-fold rollouts, so the scorer learns to revise its own errors across $T=8$ deterministic stem-locking rounds (Pair-ReMDM; Algorithm~\ref{alg:remdm}).

We make three main contributions:
\begin{enumerate}
  \item \textbf{Mechanistic account of frozen RNA transfer:} Across four frozen encoders, learned weights peak $2.06\times$ to $4.47\times$ above uniform in interior layers, while zero-initialized bottleneck gates prune redundant trunks and fuse complementary motif, evolutionary, and recurrent features without forgetting.
  \item \textbf{Positive test-time scaling and $6\times$ to $28\times$ fewer false pseudoknots:} Single-epoch simultaneous on-policy distillation flips multi-round 2D decoding from $-1.97$ points to net gains in all three configurations, whereas post-hoc heuristic search without retraining gives zero gain.
  \item \textbf{Cross-clan OOD transfer surpassing 3D-supervised predictors:} With zero 3D training data, Vizsla-Open ($1.66\mathrm{M}$ trainable over three open-source encoders) beats all prior RNA foundation models by $+7.37$ to $+17.21$ equal-stratum OOD points, and Vizsla-MultiRep ($1.83\mathrm{M}$ trainable over four frozen encoders) averages \metric{m2_3seed_t8}{ood_exact} $\pm$ \metric{m2_3seed_sd}{ood_exact} pooled and \metric{m2_3seed_t8}{ood_macro_exact} $\pm$ \metric{m2_3seed_sd}{ood_macro_exact} equal-stratum OOD exact \fscore{} across three seeds (original fit \metric{m2_t8}{ood_exact} / \metric{m2_t8}{ood_macro_exact}), exceeding 3D-supervised OFoldNA-SS (\metric{ofoldna}{ood_macro_exact}). On leave-one-family-out ArchiveII ($3{,}950$ RNAs), fresh-core Vizsla reaches $0.8088$ ten-family pooled exact \fscore{} (\metric{lofo_v_t8}{macro_exact} nine-family macro, $+13.29$ macro points over Loop-148M across all nine families) and $0.5556$ ten-family pseudoknot \fscore{} (\metric{lofo_ten_t8}{tmrna_pk} on tmRNA).
\end{enumerate}

\section{Why final-layer probing, fine-tuning, and 1D unrolling fail}
\label{sec:failures}
Before detailing Vizsla, we examine the three failure modes that govern OOD transfer and test-time iteration across our locked diagnostic controls (Table~\ref{tab:ablations}).

\subsection{Final-layer MLM mismatch and BF16 precision collapse}
Standard linear or U-Net probes read only the last hidden layer of an RNA foundation model \citep{chanrg,li2026understanding}. In masked-language pretraining, however, final transformer layers map hidden features back toward single-token nucleotide predictions and discard intermediate pairwise contact structure. When our pair refiner learns softmax weights across all frozen layers (Section~\ref{sec:pillar1}; Fig.~\ref{fig:depth}), the final layer receives only $2.9\%$ of total weight in RiNALMo-651M, $4.7\%$ in RNA-FM, $14.5\%$ in RiboLoop-160M, and $20.1\%$ in ERNIE-RNA, while interior layers peak at $2.06\times$ to $4.47\times$ uniform weight. In addition, checking numerical precision at $1{,}024$ tokens shows that running frozen RiNALMo-651M in BF16 overflows interior activations and drops minimum hidden-state cosine similarity against IEEE FP32 down to $0.22$ (Appendix~\ref{app:training}); running RiNALMo-651M in FP32 restores $1.0000$ cosine similarity in $52.8\mathrm{ms}$ per sequence.

\subsection{Full fine-tuning and sequential staging overwrite cross-clan invariance}
Unfreezing RNA encoders on family-skewed training sets boosts in-distribution (ID) accuracy but hurts unseen-clan OOD transfer, as also observed for other biological reasoning models \citep{fesser2026posttraining}. In particular, the RiNALMo series ($33.5\mathrm{M}$, $148\mathrm{M}$, $651\mathrm{M}$) achieves progressively higher ID exact \fscore{} (from \metric{rinalmo_micro}{id_exact} to \metric{rinalmo_giga}{id_exact}) at the cost of stagnant equal-stratum OOD performance (\metric{rinalmo_micro}{ood_macro_exact} to \metric{rinalmo_giga}{ood_macro_exact}; Fig.~\ref{fig:hero}, \emph{Left}). Uncapped unweighted SFT on Loop-148M achieves \metric{micro_loop}{id_exact} ID exact \fscore{}, with pooled OOD dropping to \metric{micro_loop}{ood_exact}. Even with per-family sampling caps, unfreezing RiboLoop-160M end-to-end (control A2 versus frozen A1) produces a large gain in ID \fscore{} ($+10.56$ points, from \metric{a1_t5}{id_exact} to \metric{a2_t5}{id_exact}) at the expense of lower pooled OOD \fscore{} (from \metric{a1_t5}{ood_exact} to \metric{a2_t5}{ood_exact}).

Sequential multi-stage fine-tuning causes the same permanent loss of cross-clan features, akin to benchmark regressions in sequential \emph{Cascade} RL pipelines \citep{nemotroncascade2,mopd}. As a controlled ablation, if we first fine-tune Loop-148M on CHANRG training families and only then freeze it for our biophysical pair adapter and on-policy distillation, unseen-clan GenC remains stuck at \metric{loop_id_drifted_t8}{genc_exact} (\metric{loop_id_drifted_t8}{ood_exact} pooled OOD). Applying the exact same $<2\mathrm{M}$-parameter post-training recipe to untouched frozen open-source encoders (Vizsla-Open) reaches \metric{m1_t8}{genc_exact} GenC and \metric{m1_t8}{ood_exact} pooled OOD ($+7.26$ points pooled, $+9.74$ points equal-stratum, family-clustered $p<10^{-4}$; Table~\ref{tab:ablations}, Table~\ref{tab:paired}). The pretrained encoder must therefore remain frozen from step~0.

\subsection{1D latent recurrence drift and off-policy 2D exposure bias}
Single-pass pair heads decode edges without global coordination across stems, so frozen RiboLoop-160M A1 ($K=5$) predicts false crossing pairs on \metricpct{a1_t5}{ood_fp_pk}\% of pseudoknot-free OOD RNAs. Adding test-time compute fails in two ways (Fig.~\ref{fig:hero}, \emph{Right}). First, unrolling RiboLoop's 1D encoder core from $K=5$ to $K=8$ updates token embeddings without feeding back 2D base-pair decisions \citep{riboloop}, which drops pooled OOD exact \fscore{} by $-3.50$ points (\metric{a1_t5}{ood_exact} to \metric{a1_t8}{ood_exact}) and raises false pseudoknots to \metricpct{a1_t8}{ood_fp_pk}\%. Second, putting our zero-shock 2D biophysical pair head on frozen $K=5$ under teacher-forced supervision (Stage~a) raises single-pass OOD \fscore{} to \metric{stage_a_t1}{ood_exact}, but running $T=8$ Pair-ReMDM rounds drops OOD \fscore{} by $-1.97$ points to \metric{stage_a_t8}{ood_exact} because clean ground-truth subsets $M_r$ contain zero false positives, leaving the scorer unable to retract its own mistakes at test time.

\input{method_final}

\section{Experiments}
\label{sec:experiments}
\subsection{Benchmark protocol, dual OOD estimands, and statistical testing}
The locked CHANRG cohort of $32{,}414$ RNAs within the $1{,}024$-token encoder window ($\le 1{,}022$~nt; Appendix~\ref{app:hygiene}) contains $13{,}696$ held-out ID Test RNAs and $18{,}718$ OOD RNAs divided across GenA ($12{,}497$ unseen families within clans present during training), GenC ($4{,}424$ unseen Rfam clans), and GenF ($1{,}797$ short, genome-sparse families) \citep{chanrg}. We compare Vizsla against published baselines from \citet{chanrg} and \citet{ofoldna} in Table~\ref{tab:chanrg}. For predicted and reference base-pair sets $P$ and $Y$, per-RNA exact \fscore{} is $2|P\cap Y|/(|P|+|Y|)$ ($1$ when $P=Y=\varnothing$), while flex \fscore{} allows a $\pm 1$-nt shift at one end of a pair. Writing $m_s$ and $n_s$ for the mean score and RNA count on stratum $s \in \{\text{GenA},\text{GenC},\text{GenF}\}$, we report both sequence-pooled OOD ($\sum_s n_s m_s / \sum_s n_s$, weighting each OOD sequence equally) and equal-stratum macro OOD ($(m_{\text{GenA}}+m_{\text{GenC}}+m_{\text{GenF}})/3$, weighting each stratum equally), along with false-positive pseudoknot rate (FP-PK) on pseudoknot-free OOD RNAs.

We train Vizsla and Vizsla-MultiRep independently with seeds 42, 43 and 44 (Table~\ref{tab:confirmations}). We report means and sample standard deviations over fits. For fixed checkpoints, we estimate uncertainty by resampling families or individual RNAs in 10,000 paired bootstrap draws (Table~\ref{tab:paired}; Appendix~\ref{app:statistics}).

\begin{table}[!tbp]
  \centering
  \caption{\textbf{CHANRG secondary-structure benchmark across ID and OOD regimes.} Published baselines report per-stratum and equal-stratum macro exact \fscore{} from \citet{chanrg} and \citet{ofoldna}; dashes denote unreported metrics. Matched locked models share identical sequence cohorts ($13{,}696$ ID, $18{,}718$ OOD). Bold highlights the best score in each column; FP-PK reports false-positive crossing rates on pseudoknot-free OOD RNAs (lower is better).}
  \label{tab:chanrg}
  \input{tables/chanrg_imrad}
\end{table}

\subsection{Transfer across unseen families and clans}
Table~\ref{tab:chanrg} summarizes results across all $32{,}414$ benchmark RNAs:
\begin{itemize}
  \item \textbf{Single frozen trunk across three seeds (Vizsla):} Post-training frozen RiboLoop-160M (held at native $K=5$ passes) across seeds $42, 43,$ and $44$ achieves \metric{vizsla_3seed_t8}{ood_exact} $\pm$ \metric{vizsla_3seed_std}{ood_exact} pooled OOD exact \fscore{} (\metric{vizsla_3seed_t8}{ood_flex} $\pm$ \metric{vizsla_3seed_std}{ood_flex} flex), \metric{vizsla_3seed_t8}{ood_macro_exact} $\pm$ \metric{vizsla_3seed_std}{ood_macro_exact} equal-stratum OOD \fscore{}, and \metric{vizsla_3seed_t8}{id_exact} $\pm$ \metric{vizsla_3seed_std}{id_exact} ID Test exact \fscore{} (reaching \metric{vizsla_seed44}{ood_exact} pooled and \metric{vizsla_seed44}{ood_macro_exact} macro on seed~$44$; Table~\ref{tab:confirmations}). Compared with frozen RiboLoop-160M A1, Vizsla improves pooled OOD by $+3.15$ points, equal-stratum OOD by $+3.31$ points, and ID Test by $+5.10$ points while reducing false-positive pseudoknots more than sixfold from \metricpct{a1_t5}{ood_fp_pk}\% down to \metricpct{vizsla_3seed_t8}{ood_fp_pk}\% (\metricpct{vizsla_seed43}{ood_fp_pk}\% on seed~$43$).
  \item \textbf{Open-source multi-backbone fusion (Vizsla-Open, $1.66\mathrm{M}$ trainable):} Dropping RiboLoop and fusing frozen FP32 RiNALMo-651M, RNA-FM, and ERNIE-RNA into a $1.66\mathrm{M}$-parameter refiner reaches \metric{m1_t8}{ood_exact} pooled OOD (\metric{m1_t8}{ood_flex} flex) and \metric{m1_t8}{ood_macro_exact} equal-stratum OOD. Using $392\times$ fewer trainable parameters than full fine-tuning on RiNALMo-651M (\metric{rinalmo_giga}{ood_macro_exact}), Vizsla-Open beats RiNALMo-651M by $+17.21$ equal-stratum points, ERNIE-RNA (\metric{ernie_rna}{ood_macro_exact}) by $+10.54$ points, structRFM (\metric{structrfm}{ood_macro_exact}) by $+7.37$ points, frozen RiboLoop-160M (\metric{a1_t5}{ood_macro_exact}) by $+4.52$ points, and specialized BPfold (\metric{bpfold}{ood_macro_exact}) by $+2.53$ points, raising sparse-family GenF to \metric{m1_t8}{genf_exact}.
  \item \textbf{Four frozen encoders (Vizsla-MultiRep, $1.83\mathrm{M}$ trainable):} After eight rounds, pooled exact \fscore{} reaches \metric{m2_3seed_t8}{ood_exact} $\pm$ \metric{m2_3seed_sd}{ood_exact} and pooled flex \fscore{} reaches \metric{m2_3seed_t8}{ood_flex} $\pm$ \metric{m2_3seed_sd}{ood_flex}. Equal-stratum exact \fscore{} averages \metric{m2_3seed_t8}{ood_macro_exact} $\pm$ \metric{m2_3seed_sd}{ood_macro_exact}, 0.86 percentage points above the published 3D-supervised OFoldNA-SS score of \metric{ofoldna}{ood_macro_exact}. Two of three fits exceed that reference. Seed~42 scores \metric{m2_seed42_t8}{ood_exact} pooled and \metric{m2_seed42_t8}{ood_macro_exact} with equal stratum weights.
\end{itemize}

\begin{figure}[!t]
  \centering
  \includegraphics[width=\linewidth]{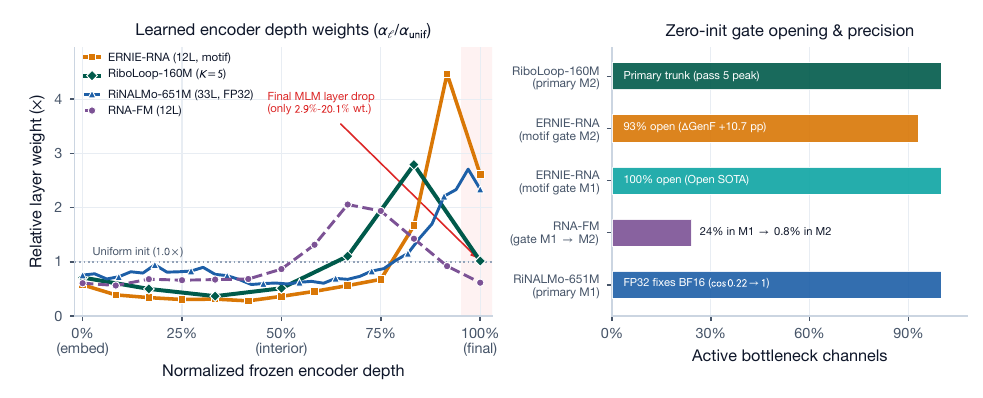}
  \caption{\textbf{Mechanistic verification of frozen interior-layer extraction and zero-gated fusion.} \emph{Left:} Learned softmax layer weights normalized by uniform initialization ($\alpha_\ell / \alpha_{\mathrm{unif}}$) across normalized depth for all four frozen encoders. Structural weight peaks $2.06\times$ to $4.47\times$ above uniform in interior layers and recurrent passes while dropping sharply at the final masked-language-modeling state (shaded red). \emph{Right:} Fraction of active bottleneck channels ($|g^{\mathrm{tr}}_{m,c}| > 0.05$) opened from zero initialization alongside RiNALMo-651M FP32 activation rescue.}
  \label{fig:depth}
\end{figure}

\subsection{Verifying Pillar 1: interior-layer synergy and automatic gate pruning}
For seed~42, the learned fusion weights in Vizsla-Open and Vizsla-MultiRep show directly how frozen multi-backbone post-training extracts complementary structure (Fig.~\ref{fig:depth}):
\begin{itemize}
  \item \textbf{Interior structural peaks across architectures:} Learned softmax layer mixtures place weight in interior states rather than final token heads (Fig.~\ref{fig:depth}, \emph{Left}). RiboLoop-160M peaks at recurrent pass~$5$ of~$6$ ($39.9\%$ weight, $2.80\times$ uniform vs.\ $14.5\%$ final); ERNIE-RNA peaks at layer~$11$ of~$12$ ($34.4\%$ in MultiRep and $39.9\%$ in Open, $4.47\times$ uniform); RiNALMo-651M concentrates in layers~$27$--$32$ ($2.70\times$ uniform vs.\ $2.9\%$ final in MultiRep and $6.9\%$ in Open); and RNA-FM peaks across mid-layers~$7$--$10$ ($2.06\times$ uniform vs.\ $4.7\%$ final).
  \item \textbf{Complementary motif gating and automatic redundancy pruning:} Starting from $g^{\mathrm{tr}}_m = \mathbf{0}$, ERNIE-RNA opens $100.0\%$ of its $128$ bottleneck channels in Vizsla-Open and $93.0\%$ in Vizsla-MultiRep (Fig.~\ref{fig:depth}, \emph{Right}), supplying local motif pairing signals that raise sparse-family GenF by $+10.72$ points over single-trunk seed~$42$ (\metric{vizsla_t8}{genf_exact} to \metric{m2_t8}{genf_exact}). Meanwhile, RNA-FM opens $24.2\%$ of channels in Vizsla-Open, but prunes itself down to $0.8\%$ ($1$ of $128$ channels) once RiboLoop-160M enters Vizsla-MultiRep, suppressing redundant features without manual selection.
\end{itemize}

\begin{table}[!tbp]
  \centering
  \caption{\textbf{Controlled post-training, depth, and multi-backbone ablations on locked CHANRG splits.} $K$ denotes frozen encoder passes ($1$ for non-recurrent trunks); $T$ denotes Pair-ReMDM refinement rounds ($T=1$ is single-pass greedy matching). MultiRep rows use seed~42 and report false crossings as a fraction of all OOD RNAs (23.7\% at eight rounds, or 24.18\% among RNAs without annotated crossings). Every row is scored on the identical locked cohort ($13{,}696$ ID, $18{,}718$ OOD RNAs).}
  \label{tab:ablations}
  \input{tables/ablations}
\end{table}

\begin{figure}[!t]
  \centering
  \includegraphics[width=\linewidth]{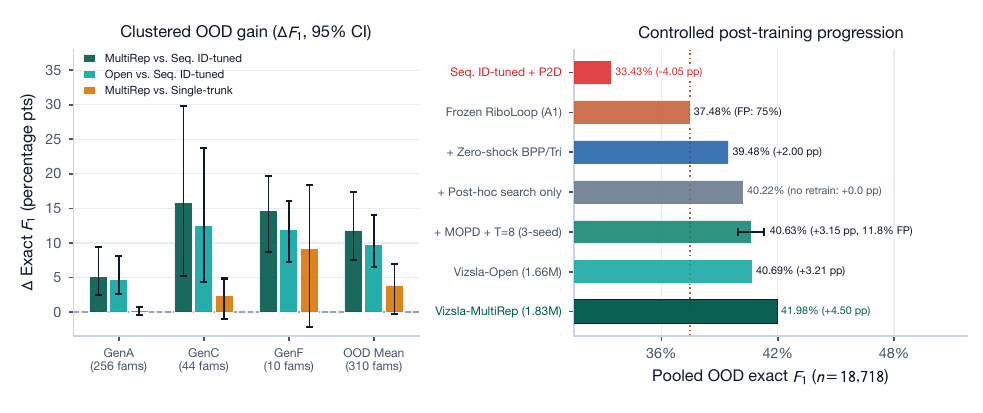}
  \caption{\textbf{Family-clustered bootstrap gains and controlled post-training progression for seed~42.} \emph{Left:} Paired exact-\fscore{} gains ($\Delta F_1$ in percentage points, $95\%$ CIs from $10{,}000$ family-clustered resamples across $310$ unseen OOD families) comparing Vizsla-MultiRep and Vizsla-Open against the sequentially ID-tuned frozen control and single-trunk Vizsla. \emph{Right:} Controlled pooled OOD progression ($n=18{,}718$), contrasting sequential ID-tuning degradation (\metricpct{loop_id_drifted_t8}{ood_exact}\%) and post-hoc heuristic search without retraining (\metricpct{posthoc_search_t8}{ood_exact}\%, $+0.0$~pp) against learned on-policy SF-MOPD and multi-backbone fusion (\metricpct{m2_t8}{ood_exact}\%).}
  \label{fig:ablations}
\end{figure}

\subsection{Verifying Pillar 2: exposure-bias removal, search control, and clustered tests}
We use the original seed-42 fits for the multi-encoder ablations and paired contrasts (Table~\ref{tab:ablations}, Fig.~\ref{fig:ablations}). These comparisons hold the fitted weights fixed when varying decoder depth:
\begin{itemize}
  \item \textbf{Effect of on-policy training:} Increasing $T$ from one to eight after supervised training reduces pooled OOD exact \fscore{} by 1.97 points for Vizsla, 3.49 for Vizsla-Open and 2.46 for Vizsla-MultiRep. After one epoch of SF-MOPD, all six independent Vizsla and MultiRep fits improve from one to eight rounds. Mean pooled gains are 0.61 and 0.46 points, respectively. Most of the improvement comes in the first four rounds (Table~\ref{tab:confirmations}). Vizsla-Open gains 0.33 points.
  \item \textbf{Post-hoc heuristic search negative control:} To test whether extra test-time compute works without on-policy training, we run a training-free Best-of-$13$ search over threshold-jittered proposals reranked by Turner free energy and coaxial helix-stacking bonuses on the trained single-trunk checkpoint (Table~\ref{tab:ablations}; Fig.~\ref{fig:ablations}, \emph{Right}). Post-hoc search reaches \metric{posthoc_search_t8}{ood_exact} pooled OOD ($0.00$ gain over deterministic decoding), confirming that learned on-policy revision drives the gain.
  \item \textbf{Family-clustered and per-RNA paired bootstrap significance:} Across all $310$ unseen OOD families ($10{,}000$ family-clustered resamples; Table~\ref{tab:paired}), untouched frozen fusion beats sequentially ID-tuned frozen post-training by $+8.55$ pooled and $+11.86$ macro points on Vizsla-MultiRep ($p<10^{-4}$; GenC $+15.84$, GenF $+14.65$) and by $+7.26$ pooled and $+9.74$ macro points on Vizsla-Open ($p<10^{-4}$). Vizsla-MultiRep also beats single-trunk Vizsla ($+1.58$ pooled, $p=0.0204$; $+3.91$ macro, $p=0.0390$) and Vizsla-Open ($+1.29$ pooled, $p=0.0084$; $+2.12$ macro, $p=0.0102$, driven by $+3.24$ points on unseen clans in GenC at $p=0.0058$). Every per-RNA single-trunk stage contrast achieves $p = 9.999\times 10^{-5}$.
\end{itemize}

\begin{table}[!tbp]
  \centering
  \caption{\textbf{Paired $10{,}000$-resample bootstrap contrasts across unseen OOD families and RNAs.} Top block reports family-clustered paired resamples across all $310$ unseen OOD families ($p$ denotes one-sided $\Pr(\Delta^* \le 0)$). Bottom block reports per-RNA paired resamples on single-trunk seed~$42$ ($p$ denotes two-sided null-centered bootstrap $p$-values, floor $1/10{,}001$).}
  \label{tab:paired}
  \input{tables/paired}
\end{table}

\begin{figure}[!t]
  \centering
  \includegraphics[width=\linewidth]{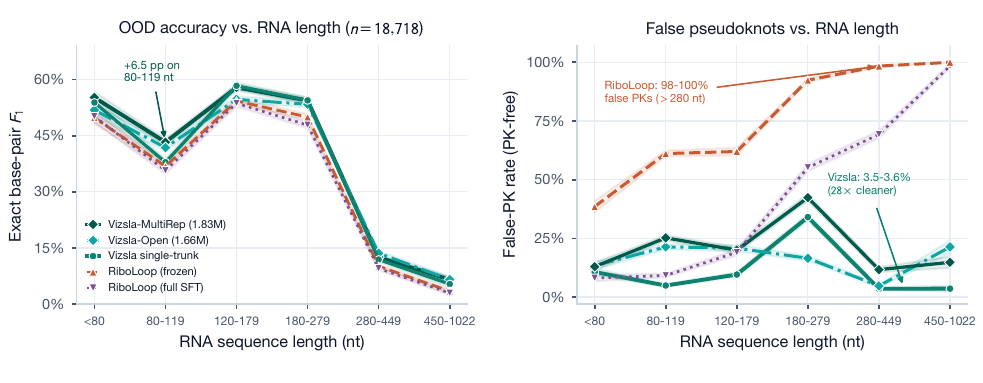}
  \caption{\textbf{Sequence-length scaling and false-pseudoknot suppression across $18{,}718$ OOD RNAs.} \emph{Left:} Mean exact base-pair \fscore{} ($\pm 1.96\,\mathrm{SE}$ bands) across sequence-length bins; multi-backbone fusion lifts $80$--$119$~nt folding by $+6.5$ percentage points while maintaining gains across $120$--$279$~nt multi-stem domains. \emph{Right:} False-pseudoknot rate on pseudoknot-free OOD RNAs; frozen and fine-tuned RiboLoop reach $98.4\%$ to $100.0\%$ false crossings above $280$~nt, whereas single-trunk Vizsla holds false crossings to $3.5\%$--$3.6\%$ ($28\times$ cleaner).}
  \label{fig:length}
\end{figure}

\subsection{Length scaling, structural case studies, and ArchiveII leave-one-family-out}
Grouping all $18{,}718$ OOD RNAs by sequence length (Fig.~\ref{fig:length}) separates short-motif accuracy from long-range topology errors. Vizsla-MultiRep and Vizsla-Open gain the most ($+6.5$ percentage points) on the $80$--$119$~nt bin, where compact multiloop and GenF families lie, while maintaining $+4.1$ to $+4.7$-point improvements across $120$--$279$~nt RNAs. On pseudoknot-free RNAs, RiboLoop-160M's false-pseudoknot rate climbs with length, hitting $98.4\%$ among $280$--$449$~nt RNAs and $100.0\%$ for $450$--$1{,}022$~nt sequences. Pair-ReMDM stem locking suppresses these false crossings: single-trunk Vizsla holds false-positive pseudoknots to $3.5\%$--$3.6\%$ above $280$~nt ($28\times$ cleaner), and compact $C=64$ multi-backbone models stay between $11.8\%$ and $21.5\%$.

\begin{figure}[!t]
  \centering
  \includegraphics[width=\linewidth]{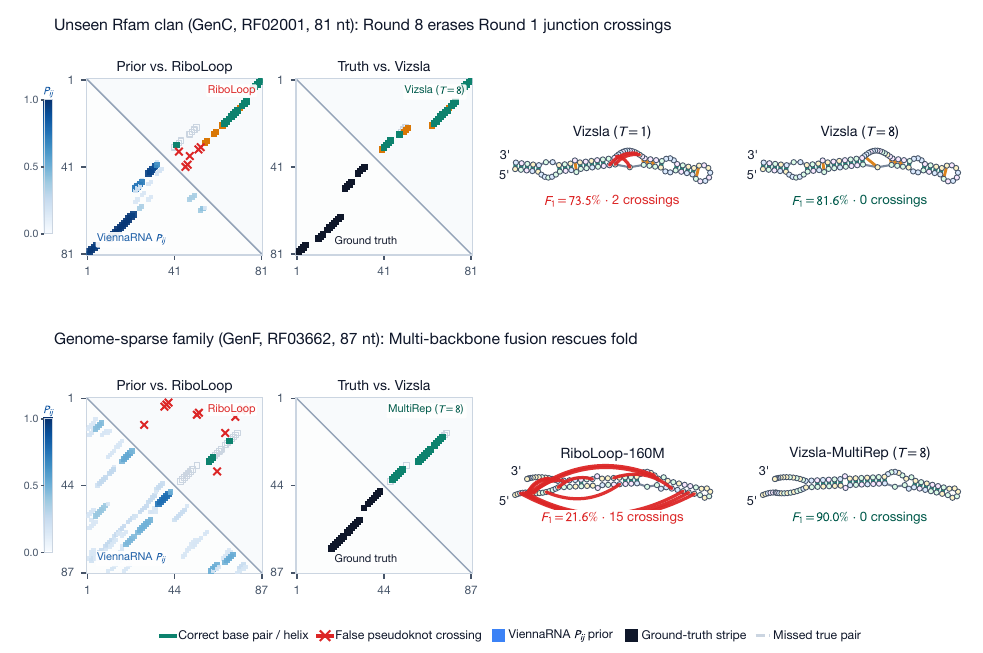}
  \caption{\textbf{Calibrated split contact matrices and planar 2D stem-loop structures on unseen RNAs.} Left two columns compare the soft ViennaRNA prior $P_{ij}$ (lower-left triangle, calibrated colorbar) against RiboLoop-160M predictions (upper-right, red crosses marking false crossings), and ground-truth anti-diagonal helices (lower-left) against Vizsla at $T=8$ (upper-right). Right two columns display planar 2D stem-loop topologies. \emph{Top:} Unseen Rfam clan (\texttt{QRGR01000053.1\_4847-4767}, GenC \texttt{RF02001}, $81$~nt), where Round~$8$ releases two Round~$1$ junction crossings and locks the contiguous stem ($73.5\%\to 81.6\%$ \fscore{}, zero crossings). \emph{Bottom:} Genome-sparse family (\texttt{NC\_049991.1\_4538754-4538668}, GenF \texttt{RF03662}, $87$~nt), where frozen multi-backbone fusion clears all $15$ RiboLoop crossings and recovers the multi-bulge stem ($21.6\%\to 90.0\%$ \fscore{}).}
  \label{fig:case}
\end{figure}

Figure~\ref{fig:case} shows two nucleotide-level case studies on unseen RNAs. On \texttt{QRGR01000053.1\_\allowbreak 4847-4767} (GenC \texttt{RF02001}, $81$~nt), $T=1$ Vizsla clears RiboLoop's long-range crossings, but two local crossings remain in the central loop ($73.5\%$ \fscore{}); Round~$8$ releases these contested links and locks them into the adjacent stem ($81.6\%$ \fscore{}, zero crossings). On \texttt{NC\_049991.1\_\allowbreak 4538754-4538668} (GenF \texttt{RF03662}, $87$~nt), ViennaRNA shows diffuse off-diagonal alternatives and RiboLoop collapses into $15$ crossings ($21.6\%$ \fscore{}), whereas Vizsla-MultiRep recovers the multi-bulge stem ($90.0\%$ \fscore{}, zero crossings).

\begin{table}[!tbp]
  \centering
  \caption{\textbf{ArchiveII 10-fold leave-one-family-out generalization and pseudoknot folding.} Each fold trains a fresh zero-shock biophysical pair core ($4$ SFT epochs, zero CHANRG pair weights or distillation teachers) over frozen RiboLoop-160M, selecting checkpoint and threshold strictly on held-in family dev sets. Left columns compare against Loop-148M on the matched nine-family contract ($\le 512$~nt, $n=3{,}865$, $1{,}008$ PK RNAs); right columns report the full ten-family contract ($\le 1{,}022$~nt, $n=3{,}950$). Dashes indicate families without reference pseudoknots (PK \fscore{}) or without pseudoknot-free RNAs (FP-PK).}
  \label{tab:archiveii}
  \input{tables/archiveii}
\end{table}

To test cross-family transfer and true pseudoknot folding on an independent benchmark without CHANRG pair weights or teachers, we run 10-fold leave-one-family-out cross-validation on ArchiveII \citep{archiveii} ($3{,}950$ eligible RNAs $\le 1{,}022$~nt across $10$ families; $25$ longer sequences excluded), training a fresh zero-shock biophysical pair core on frozen RiboLoop-160M for four SFT epochs per fold and selecting checkpoints strictly on held-in training families (Table~\ref{tab:archiveii}). On the matched nine-family contract ($\le 512$~nt, $n=3{,}865$; excluding Group~II introns, which all exceed $512$~nt), Vizsla ($T=8$) achieves \metric{lofo_v_t8}{macro_exact} macro exact \fscore{} (\metric{lofo_v_t8}{macro_flex} flex) and \metric{lofo_v_t8}{micro_exact} pooled exact \fscore{} (\metric{lofo_v_t8}{micro_flex} flex), outperforming our retrofitted Loop-148M baseline (\metric{lofo_s2}{macro_exact} macro, \metric{lofo_s2}{micro_exact} pooled; which itself improved $+1.19$ macro points over its static base here and $+1.08$ points to $70.13\%$ on bpRNA TS0, \citealp{bprna,spotrna}) by $+13.29$ macro points ($95\%$ cluster-bootstrap CI $[+12.33,+14.29]$) and $+13.51$ pooled points ($[+12.96,+14.08]$), winning all nine held-out families (including $+33.81$ points on Group~I introns to \metric{lofo_v_t8}{grpi}, $+22.74$ on SRP to \metric{lofo_v_t8}{srp}, and $+15.06$ on RNase~P to \metric{lofo_v_t8}{rnasep}). Across the $1{,}008$ pseudoknot-bearing RNAs, crossing-pair exact \fscore{} rises from \metric{lofo_s2}{pk_f1} to \metric{lofo_v_t8}{pk_f1} (\metric{lofo_v_t1}{pk_f1} at $T=1$), reaching \metric{lofo_ten_t8}{tmrna_pk} on tmRNA ($n=462$, $0.0\%$ FP-PK) and \metric{lofo_ten_t8}{grpi_pk} on Group~I introns ($n=98$), confirming that soft ViennaRNA marginals do not prevent genuine pseudoknot recovery. Across all ten families ($n=3{,}950$), Vizsla reaches \metric{lofo_ten_t8}{micro_exact} pooled (\metric{lofo_ten_t8}{micro_flex} flex; \metric{lofo_ten_t1}{micro_exact} at $T=1$) and \metric{lofo_ten_t8}{macro_exact} macro exact \fscore{}, while $T=1\to 8$ Pair-ReMDM cuts macro FP-PK nearly in half from \metricpct{lofo_ten_t1}{macro_fp_pk}\% to \metricpct{lofo_ten_t8}{macro_fp_pk}\% (\metricpct{lofo_ten_t8}{micro_fp_pk}\% pooled).

\subsection{Does tertiary supervision improve crossing pairs?}
We compare the seed-42 MultiRep fit with a control trained on 620 PDB chains from the BGSU RNA 3D Hub at $4$~\AA{} resolution or better \citep{bgsu3d}. On the 351 OOD RNAs with annotated crossings, crossing-only \fscore{} rises from \metric{m2_seed42_t8}{ood_pk_f1} to \metric{wave4_v2_3d}{ood_pk_f1}, a 42\% relative gain. On ID RNAs with crossings it rises from \metric{m2_seed42_t8}{id_pk_f1} to \metric{wave4_v2_3d}{id_pk_f1}. On the other 18,367 OOD RNAs, false crossing predictions also increase, from \metricpct{m2_seed42_t8}{ood_fp_pk}\% to \metricpct{wave4_v2_3d}{ood_fp_pk}\%.

Across all OOD RNAs, the change in pooled exact \fscore{} is $+0.11$~pp (95\% CI $-0.99$ to $+1.11$, $p=0.93$). The equal-stratum change is $-0.08$~pp (95\% CI $-1.55$ to $+1.36$, $p=0.82$). Neither estimate establishes an overall gain.

\section{Discussion}
Poor transfer from a final-layer probe does not imply that an encoder needs fine-tuning \citep{li2026understanding}. On CHANRG, selecting interior states and training the decoder to revise its own errors improves transfer while the encoders remain frozen. The advantage over OFoldNA-SS depends on the stratum: MultiRep leads on GenA and GenC but trails on GenF in every fit (mean \metric{m2_3seed_t8}{genf_exact} versus \metric{ofoldna}{genf_exact}). The geometry control recovers more crossing pairs but also predicts more spurious crossings. Because it changes the teacher penalty and thermodynamic inputs alongside supervision, it cannot isolate the contribution of coordinates alone.

Upstream distillation teachers on CHANRG were fitted on the audited $117{,}477$-RNA training pool before the $337$-group student holdout (Appendix~\ref{app:hygiene}), so true out-of-lineage transfer is measured strictly on the locked $18{,}718$-RNA OOD cohort (which shares zero sequences and zero families with teacher or student training). On ArchiveII LOFO, pretrained encoders (RiboLoop-160M and RiNALMo/Loop-148M) were pretrained on unlabeled public ncRNA corpora containing ArchiveII sequences without structure labels; ArchiveII LOFO therefore isolates cross-family label transfer, whereas CHANRG also audits sequence-homology and Rfam-clan separation. Vizsla-Open has only one fit. The paired bootstrap measures variation across test samples, not training seeds.

\section*{Data and code availability}
The Vizsla source code, evaluation and reproduction scripts, benchmark ledgers, and pretrained adapter weights for Vizsla, Vizsla-Open and Vizsla-MultiRep are publicly available at \url{https://github.com/bobzhou-source/vizsla-rna}. The code is licensed under AGPL-3.0-or-later. The frozen encoders are distributed separately. Vizsla and Vizsla-MultiRep require RiboLoop-160M \citep{riboloop}, whose upstream weights are restricted to noncommercial use under CC~BY-NC~4.0. Vizsla-Open uses RiNALMo, RNA-FM and ERNIE-RNA without RiboLoop and is not subject to that restriction. The benchmark data come from CHANRG \citep{chanrg}, ArchiveII \citep{archiveii} and bpRNA TS0 \citep{bprna,spotrna}.

\section*{Funding}
This research received no external grant funding. Computational resources were provided by the Davis Institute for Artificial Intelligence at Colby College.

\section*{Acknowledgments}
The author thanks the Davis Institute for Artificial Intelligence at Colby College for access to the Colby GPU cluster.

\section*{Competing interests}
The author declares no competing interests.

\bibliographystyle{plainnat}
\bibliography{references}

\clearpage
\appendix
\input{appendix_method}

\section{Statistical bootstrap and multi-seed protocols}
\label{app:statistics}
For family-clustered paired inference across the $18{,}718$ locked OOD RNAs (Table~\ref{tab:paired}, top), sequences are grouped by their $310$ ground-truth Rfam family identifiers ($256$ in GenA, $44$ in GenC, $10$ in GenF). Each of $B=10{,}000$ bootstrap draws resamples families with replacement across the full panel for pooled scores and separately within each stratum for equal-stratum scores (seed~$0$), preserving intra-family correlation when computing pooled and equal-stratum $\Delta F_1$, $95\%$ percentile intervals, and one-sided empirical non-improvement probabilities $\Pr(\Delta^* \le 0)$. For per-RNA paired inference on single-trunk seed~$42$ (Table~\ref{tab:paired}, bottom), $B=10{,}000$ paired RNA resamples (seed~$20261211$) define $95\%$ percentile intervals and two-sided null-centered $p$-values $(\#\{b : |\bar d^{*}_b - \bar d| \ge |\bar d|\} + 1)/(B + 1)$. Table~\ref{tab:confirmations} reports independent end-to-end Stage~a and Stage~b runs across seeds $42, 43,$ and $44$. The geometry contrast uses 10,000 paired family draws within strata (seed~42), percentile intervals and two-sided tests against the original MultiRep fit.

\begin{table}[!htbp]
  \centering
  \caption{\textbf{Independent fits on CHANRG.} The upper block reports exact \fscore{} by refinement depth. The lower block reports additional endpoints after eight rounds. PK \fscore{} and FP-PK use RNAs with and without reference crossings, respectively. SD denotes the sample standard deviation across three fits.}
  \label{tab:confirmations}
  \input{tables/confirmations_imrad}
\end{table}

\end{document}

%% file: tables/values.tex
\newcommand{\metric}[2]{\ifcsname ledger@metric@#1@#2\endcsname\csname ledger@metric@#1@#2\endcsname\else\textendash{}\fi}
\newcommand{\metricpct}[2]{\ifcsname ledger@metricpct@#1@#2\endcsname\csname ledger@metricpct@#1@#2\endcsname\else\textendash{}\fi}
\newcommand{\cohortn}[1]{\csname ledger@cohortn@#1\endcsname}
\expandafter\def\csname ledger@cohortn@gena\endcsname{12497}
\expandafter\def\csname ledger@cohortn@genc\endcsname{4424}
\expandafter\def\csname ledger@cohortn@genf\endcsname{1797}
\expandafter\def\csname ledger@cohortn@id\endcsname{13696}
\expandafter\def\csname ledger@cohortn@ood\endcsname{18718}
\expandafter\def\csname ledger@metric@a1_t1@gena_exact\endcsname{0.1323}
\expandafter\def\csname ledger@metricpct@a1_t1@gena_exact\endcsname{13.23}
\expandafter\def\csname ledger@metric@a1_t1@genc_exact\endcsname{0.1449}
\expandafter\def\csname ledger@metricpct@a1_t1@genc_exact\endcsname{14.49}
\expandafter\def\csname ledger@metric@a1_t1@genf_exact\endcsname{0.2060}
\expandafter\def\csname ledger@metricpct@a1_t1@genf_exact\endcsname{20.60}
\expandafter\def\csname ledger@metric@a1_t1@id_exact\endcsname{0.1849}
\expandafter\def\csname ledger@metricpct@a1_t1@id_exact\endcsname{18.49}
\expandafter\def\csname ledger@metric@a1_t1@id_flex\endcsname{0.2130}
\expandafter\def\csname ledger@metricpct@a1_t1@id_flex\endcsname{21.30}
\expandafter\def\csname ledger@metric@a1_t1@ood_exact\endcsname{0.1424}
\expandafter\def\csname ledger@metricpct@a1_t1@ood_exact\endcsname{14.24}
\expandafter\def\csname ledger@metric@a1_t1@ood_flex\endcsname{0.1761}
\expandafter\def\csname ledger@metricpct@a1_t1@ood_flex\endcsname{17.61}
\expandafter\def\csname ledger@metric@a1_t1@ood_fp_pk\endcsname{0.9926}
\expandafter\def\csname ledger@metricpct@a1_t1@ood_fp_pk\endcsname{99.26}
\expandafter\def\csname ledger@metric@a1_t1@ood_macro_exact\endcsname{0.1611}
\expandafter\def\csname ledger@metricpct@a1_t1@ood_macro_exact\endcsname{16.11}
\expandafter\def\csname ledger@metric@a1_t3@gena_exact\endcsname{0.3545}
\expandafter\def\csname ledger@metricpct@a1_t3@gena_exact\endcsname{35.45}
\expandafter\def\csname ledger@metric@a1_t3@genc_exact\endcsname{0.3449}
\expandafter\def\csname ledger@metricpct@a1_t3@genc_exact\endcsname{34.49}
\expandafter\def\csname ledger@metric@a1_t3@genf_exact\endcsname{0.2489}
\expandafter\def\csname ledger@metricpct@a1_t3@genf_exact\endcsname{24.89}
\expandafter\def\csname ledger@metric@a1_t3@id_exact\endcsname{0.4990}
\expandafter\def\csname ledger@metricpct@a1_t3@id_exact\endcsname{49.90}
\expandafter\def\csname ledger@metric@a1_t3@id_flex\endcsname{0.5704}
\expandafter\def\csname ledger@metricpct@a1_t3@id_flex\endcsname{57.04}
\expandafter\def\csname ledger@metric@a1_t3@ood_exact\endcsname{0.3421}
\expandafter\def\csname ledger@metricpct@a1_t3@ood_exact\endcsname{34.21}
\expandafter\def\csname ledger@metric@a1_t3@ood_flex\endcsname{0.3917}
\expandafter\def\csname ledger@metricpct@a1_t3@ood_flex\endcsname{39.17}
\expandafter\def\csname ledger@metric@a1_t3@ood_fp_pk\endcsname{0.8546}
\expandafter\def\csname ledger@metricpct@a1_t3@ood_fp_pk\endcsname{85.46}
\expandafter\def\csname ledger@metric@a1_t3@ood_macro_exact\endcsname{0.3161}
\expandafter\def\csname ledger@metricpct@a1_t3@ood_macro_exact\endcsname{31.61}
\expandafter\def\csname ledger@metric@a1_t5@gena_exact\endcsname{0.3890}
\expandafter\def\csname ledger@metricpct@a1_t5@gena_exact\endcsname{38.90}
\expandafter\def\csname ledger@metric@a1_t5@genc_exact\endcsname{0.3864}
\expandafter\def\csname ledger@metricpct@a1_t5@genc_exact\endcsname{38.64}
\expandafter\def\csname ledger@metric@a1_t5@genf_exact\endcsname{0.2474}
\expandafter\def\csname ledger@metricpct@a1_t5@genf_exact\endcsname{24.74}
\expandafter\def\csname ledger@metric@a1_t5@id_exact\endcsname{0.5545}
\expandafter\def\csname ledger@metricpct@a1_t5@id_exact\endcsname{55.45}
\expandafter\def\csname ledger@metric@a1_t5@id_flex\endcsname{0.6324}
\expandafter\def\csname ledger@metricpct@a1_t5@id_flex\endcsname{63.24}
\expandafter\def\csname ledger@metric@a1_t5@ood_exact\endcsname{0.3748}
\expandafter\def\csname ledger@metricpct@a1_t5@ood_exact\endcsname{37.48}
\expandafter\def\csname ledger@metric@a1_t5@ood_flex\endcsname{0.4277}
\expandafter\def\csname ledger@metricpct@a1_t5@ood_flex\endcsname{42.77}
\expandafter\def\csname ledger@metric@a1_t5@ood_fp_pk\endcsname{0.7467}
\expandafter\def\csname ledger@metricpct@a1_t5@ood_fp_pk\endcsname{74.67}
\expandafter\def\csname ledger@metric@a1_t5@ood_macro_exact\endcsname{0.3409}
\expandafter\def\csname ledger@metricpct@a1_t5@ood_macro_exact\endcsname{34.09}
\expandafter\def\csname ledger@metric@a1_t8@gena_exact\endcsname{0.3612}
\expandafter\def\csname ledger@metricpct@a1_t8@gena_exact\endcsname{36.12}
\expandafter\def\csname ledger@metric@a1_t8@genc_exact\endcsname{0.3503}
\expandafter\def\csname ledger@metricpct@a1_t8@genc_exact\endcsname{35.03}
\expandafter\def\csname ledger@metric@a1_t8@genf_exact\endcsname{0.1653}
\expandafter\def\csname ledger@metricpct@a1_t8@genf_exact\endcsname{16.53}
\expandafter\def\csname ledger@metric@a1_t8@id_exact\endcsname{0.4964}
\expandafter\def\csname ledger@metricpct@a1_t8@id_exact\endcsname{49.64}
\expandafter\def\csname ledger@metric@a1_t8@id_flex\endcsname{0.5755}
\expandafter\def\csname ledger@metricpct@a1_t8@id_flex\endcsname{57.55}
\expandafter\def\csname ledger@metric@a1_t8@ood_exact\endcsname{0.3398}
\expandafter\def\csname ledger@metricpct@a1_t8@ood_exact\endcsname{33.98}
\expandafter\def\csname ledger@metric@a1_t8@ood_flex\endcsname{0.3893}
\expandafter\def\csname ledger@metricpct@a1_t8@ood_flex\endcsname{38.93}
\expandafter\def\csname ledger@metric@a1_t8@ood_fp_pk\endcsname{0.8041}
\expandafter\def\csname ledger@metricpct@a1_t8@ood_fp_pk\endcsname{80.41}
\expandafter\def\csname ledger@metric@a1_t8@ood_macro_exact\endcsname{0.2923}
\expandafter\def\csname ledger@metricpct@a1_t8@ood_macro_exact\endcsname{29.23}
\expandafter\def\csname ledger@metric@a2_t1@gena_exact\endcsname{0.0214}
\expandafter\def\csname ledger@metricpct@a2_t1@gena_exact\endcsname{2.14}
\expandafter\def\csname ledger@metric@a2_t1@genc_exact\endcsname{0.0554}
\expandafter\def\csname ledger@metricpct@a2_t1@genc_exact\endcsname{5.54}
\expandafter\def\csname ledger@metric@a2_t1@genf_exact\endcsname{0.1216}
\expandafter\def\csname ledger@metricpct@a2_t1@genf_exact\endcsname{12.16}
\expandafter\def\csname ledger@metric@a2_t1@id_exact\endcsname{0.0721}
\expandafter\def\csname ledger@metricpct@a2_t1@id_exact\endcsname{7.21}
\expandafter\def\csname ledger@metric@a2_t1@id_flex\endcsname{0.1094}
\expandafter\def\csname ledger@metricpct@a2_t1@id_flex\endcsname{10.94}
\expandafter\def\csname ledger@metric@a2_t1@ood_exact\endcsname{0.0391}
\expandafter\def\csname ledger@metricpct@a2_t1@ood_exact\endcsname{3.91}
\expandafter\def\csname ledger@metric@a2_t1@ood_flex\endcsname{0.0733}
\expandafter\def\csname ledger@metricpct@a2_t1@ood_flex\endcsname{7.33}
\expandafter\def\csname ledger@metric@a2_t1@ood_fp_pk\endcsname{0.9237}
\expandafter\def\csname ledger@metricpct@a2_t1@ood_fp_pk\endcsname{92.37}
\expandafter\def\csname ledger@metric@a2_t1@ood_macro_exact\endcsname{0.0661}
\expandafter\def\csname ledger@metricpct@a2_t1@ood_macro_exact\endcsname{6.61}
\expandafter\def\csname ledger@metric@a2_t3@gena_exact\endcsname{0.3084}
\expandafter\def\csname ledger@metricpct@a2_t3@gena_exact\endcsname{30.84}
\expandafter\def\csname ledger@metric@a2_t3@genc_exact\endcsname{0.2980}
\expandafter\def\csname ledger@metricpct@a2_t3@genc_exact\endcsname{29.80}
\expandafter\def\csname ledger@metric@a2_t3@genf_exact\endcsname{0.2465}
\expandafter\def\csname ledger@metricpct@a2_t3@genf_exact\endcsname{24.65}
\expandafter\def\csname ledger@metric@a2_t3@id_exact\endcsname{0.5561}
\expandafter\def\csname ledger@metricpct@a2_t3@id_exact\endcsname{55.61}
\expandafter\def\csname ledger@metric@a2_t3@id_flex\endcsname{0.6582}
\expandafter\def\csname ledger@metricpct@a2_t3@id_flex\endcsname{65.82}
\expandafter\def\csname ledger@metric@a2_t3@ood_exact\endcsname{0.3000}
\expandafter\def\csname ledger@metricpct@a2_t3@ood_exact\endcsname{30.00}
\expandafter\def\csname ledger@metric@a2_t3@ood_flex\endcsname{0.3631}
\expandafter\def\csname ledger@metricpct@a2_t3@ood_flex\endcsname{36.31}
\expandafter\def\csname ledger@metric@a2_t3@ood_fp_pk\endcsname{0.4983}
\expandafter\def\csname ledger@metricpct@a2_t3@ood_fp_pk\endcsname{49.83}
\expandafter\def\csname ledger@metric@a2_t3@ood_macro_exact\endcsname{0.2843}
\expandafter\def\csname ledger@metricpct@a2_t3@ood_macro_exact\endcsname{28.43}
\expandafter\def\csname ledger@metric@a2_t5@gena_exact\endcsname{0.3798}
\expandafter\def\csname ledger@metricpct@a2_t5@gena_exact\endcsname{37.98}
\expandafter\def\csname ledger@metric@a2_t5@genc_exact\endcsname{0.3715}
\expandafter\def\csname ledger@metricpct@a2_t5@genc_exact\endcsname{37.15}
\expandafter\def\csname ledger@metric@a2_t5@genf_exact\endcsname{0.2417}
\expandafter\def\csname ledger@metricpct@a2_t5@genf_exact\endcsname{24.17}
\expandafter\def\csname ledger@metric@a2_t5@id_exact\endcsname{0.6601}
\expandafter\def\csname ledger@metricpct@a2_t5@id_exact\endcsname{66.01}
\expandafter\def\csname ledger@metric@a2_t5@id_flex\endcsname{0.7496}
\expandafter\def\csname ledger@metricpct@a2_t5@id_flex\endcsname{74.96}
\expandafter\def\csname ledger@metric@a2_t5@ood_exact\endcsname{0.3646}
\expandafter\def\csname ledger@metricpct@a2_t5@ood_exact\endcsname{36.46}
\expandafter\def\csname ledger@metric@a2_t5@ood_flex\endcsname{0.4196}
\expandafter\def\csname ledger@metricpct@a2_t5@ood_flex\endcsname{41.96}
\expandafter\def\csname ledger@metric@a2_t5@ood_fp_pk\endcsname{0.3574}
\expandafter\def\csname ledger@metricpct@a2_t5@ood_fp_pk\endcsname{35.74}
\expandafter\def\csname ledger@metric@a2_t5@ood_macro_exact\endcsname{0.3310}
\expandafter\def\csname ledger@metricpct@a2_t5@ood_macro_exact\endcsname{33.10}
\expandafter\def\csname ledger@metric@a2_t8@gena_exact\endcsname{0.3484}
\expandafter\def\csname ledger@metricpct@a2_t8@gena_exact\endcsname{34.84}
\expandafter\def\csname ledger@metric@a2_t8@genc_exact\endcsname{0.3426}
\expandafter\def\csname ledger@metricpct@a2_t8@genc_exact\endcsname{34.26}
\expandafter\def\csname ledger@metric@a2_t8@genf_exact\endcsname{0.1244}
\expandafter\def\csname ledger@metricpct@a2_t8@genf_exact\endcsname{12.44}
\expandafter\def\csname ledger@metric@a2_t8@id_exact\endcsname{0.6117}
\expandafter\def\csname ledger@metricpct@a2_t8@id_exact\endcsname{61.17}
\expandafter\def\csname ledger@metric@a2_t8@id_flex\endcsname{0.7095}
\expandafter\def\csname ledger@metricpct@a2_t8@id_flex\endcsname{70.95}
\expandafter\def\csname ledger@metric@a2_t8@ood_exact\endcsname{0.3255}
\expandafter\def\csname ledger@metricpct@a2_t8@ood_exact\endcsname{32.55}
\expandafter\def\csname ledger@metric@a2_t8@ood_flex\endcsname{0.3753}
\expandafter\def\csname ledger@metricpct@a2_t8@ood_flex\endcsname{37.53}
\expandafter\def\csname ledger@metric@a2_t8@ood_fp_pk\endcsname{0.4603}
\expandafter\def\csname ledger@metricpct@a2_t8@ood_fp_pk\endcsname{46.03}
\expandafter\def\csname ledger@metric@a2_t8@ood_macro_exact\endcsname{0.2718}
\expandafter\def\csname ledger@metricpct@a2_t8@ood_macro_exact\endcsname{27.18}
\expandafter\def\csname ledger@metric@bpfold@approx_ood_weighted_exact\endcsname{0.3835}
\expandafter\def\csname ledger@metricpct@bpfold@approx_ood_weighted_exact\endcsname{38.35}
\expandafter\def\csname ledger@metric@bpfold@gena_exact\endcsname{0.3876}
\expandafter\def\csname ledger@metricpct@bpfold@gena_exact\endcsname{38.76}
\expandafter\def\csname ledger@metric@bpfold@genc_exact\endcsname{0.4137}
\expandafter\def\csname ledger@metricpct@bpfold@genc_exact\endcsname{41.37}
\expandafter\def\csname ledger@metric@bpfold@genf_exact\endcsname{0.2811}
\expandafter\def\csname ledger@metricpct@bpfold@genf_exact\endcsname{28.11}
\expandafter\def\csname ledger@metric@bpfold@id_exact\endcsname{0.4065}
\expandafter\def\csname ledger@metricpct@bpfold@id_exact\endcsname{40.65}
\expandafter\def\csname ledger@metric@bpfold@ood_macro_exact\endcsname{0.3608}
\expandafter\def\csname ledger@metricpct@bpfold@ood_macro_exact\endcsname{36.08}
\expandafter\def\csname ledger@metric@editflow_t1@gena_exact\endcsname{0.3455}
\expandafter\def\csname ledger@metricpct@editflow_t1@gena_exact\endcsname{34.55}
\expandafter\def\csname ledger@metric@editflow_t1@genc_exact\endcsname{0.2934}
\expandafter\def\csname ledger@metricpct@editflow_t1@genc_exact\endcsname{29.34}
\expandafter\def\csname ledger@metric@editflow_t1@genf_exact\endcsname{0.2926}
\expandafter\def\csname ledger@metricpct@editflow_t1@genf_exact\endcsname{29.26}
\expandafter\def\csname ledger@metric@editflow_t1@id_exact\endcsname{0.5423}
\expandafter\def\csname ledger@metricpct@editflow_t1@id_exact\endcsname{54.23}
\expandafter\def\csname ledger@metric@editflow_t1@id_flex\endcsname{0.6124}
\expandafter\def\csname ledger@metricpct@editflow_t1@id_flex\endcsname{61.24}
\expandafter\def\csname ledger@metric@editflow_t1@ood_exact\endcsname{0.3281}
\expandafter\def\csname ledger@metricpct@editflow_t1@ood_exact\endcsname{32.81}
\expandafter\def\csname ledger@metric@editflow_t1@ood_flex\endcsname{0.3789}
\expandafter\def\csname ledger@metricpct@editflow_t1@ood_flex\endcsname{37.89}
\expandafter\def\csname ledger@metric@editflow_t1@ood_fp_pk\endcsname{0.3508}
\expandafter\def\csname ledger@metricpct@editflow_t1@ood_fp_pk\endcsname{35.08}
\expandafter\def\csname ledger@metric@editflow_t1@ood_macro_exact\endcsname{0.3105}
\expandafter\def\csname ledger@metricpct@editflow_t1@ood_macro_exact\endcsname{31.05}
\expandafter\def\csname ledger@metric@editflow_t4@gena_exact\endcsname{0.3269}
\expandafter\def\csname ledger@metricpct@editflow_t4@gena_exact\endcsname{32.69}
\expandafter\def\csname ledger@metric@editflow_t4@genc_exact\endcsname{0.2926}
\expandafter\def\csname ledger@metricpct@editflow_t4@genc_exact\endcsname{29.26}
\expandafter\def\csname ledger@metric@editflow_t4@genf_exact\endcsname{0.2939}
\expandafter\def\csname ledger@metricpct@editflow_t4@genf_exact\endcsname{29.39}
\expandafter\def\csname ledger@metric@editflow_t4@id_exact\endcsname{0.5284}
\expandafter\def\csname ledger@metricpct@editflow_t4@id_exact\endcsname{52.84}
\expandafter\def\csname ledger@metric@editflow_t4@id_flex\endcsname{0.5811}
\expandafter\def\csname ledger@metricpct@editflow_t4@id_flex\endcsname{58.11}
\expandafter\def\csname ledger@metric@editflow_t4@ood_exact\endcsname{0.3156}
\expandafter\def\csname ledger@metricpct@editflow_t4@ood_exact\endcsname{31.56}
\expandafter\def\csname ledger@metric@editflow_t4@ood_flex\endcsname{0.3577}
\expandafter\def\csname ledger@metricpct@editflow_t4@ood_flex\endcsname{35.77}
\expandafter\def\csname ledger@metric@editflow_t4@ood_fp_pk\endcsname{0.0754}
\expandafter\def\csname ledger@metricpct@editflow_t4@ood_fp_pk\endcsname{7.54}
\expandafter\def\csname ledger@metric@editflow_t4@ood_macro_exact\endcsname{0.3045}
\expandafter\def\csname ledger@metricpct@editflow_t4@ood_macro_exact\endcsname{30.45}
\expandafter\def\csname ledger@metric@editflow_t8@gena_exact\endcsname{0.3319}
\expandafter\def\csname ledger@metricpct@editflow_t8@gena_exact\endcsname{33.19}
\expandafter\def\csname ledger@metric@editflow_t8@genc_exact\endcsname{0.2966}
\expandafter\def\csname ledger@metricpct@editflow_t8@genc_exact\endcsname{29.66}
\expandafter\def\csname ledger@metric@editflow_t8@genf_exact\endcsname{0.2980}
\expandafter\def\csname ledger@metricpct@editflow_t8@genf_exact\endcsname{29.80}
\expandafter\def\csname ledger@metric@editflow_t8@id_exact\endcsname{0.5327}
\expandafter\def\csname ledger@metricpct@editflow_t8@id_exact\endcsname{53.27}
\expandafter\def\csname ledger@metric@editflow_t8@id_flex\endcsname{0.5874}
\expandafter\def\csname ledger@metricpct@editflow_t8@id_flex\endcsname{58.74}
\expandafter\def\csname ledger@metric@editflow_t8@ood_exact\endcsname{0.3203}
\expandafter\def\csname ledger@metricpct@editflow_t8@ood_exact\endcsname{32.03}
\expandafter\def\csname ledger@metric@editflow_t8@ood_flex\endcsname{0.3635}
\expandafter\def\csname ledger@metricpct@editflow_t8@ood_flex\endcsname{36.35}
\expandafter\def\csname ledger@metric@editflow_t8@ood_fp_pk\endcsname{0.0733}
\expandafter\def\csname ledger@metricpct@editflow_t8@ood_fp_pk\endcsname{7.33}
\expandafter\def\csname ledger@metric@editflow_t8@ood_macro_exact\endcsname{0.3088}
\expandafter\def\csname ledger@metricpct@editflow_t8@ood_macro_exact\endcsname{30.88}
\expandafter\def\csname ledger@metric@ernie_rna@approx_ood_weighted_exact\endcsname{0.3093}
\expandafter\def\csname ledger@metricpct@ernie_rna@approx_ood_weighted_exact\endcsname{30.93}
\expandafter\def\csname ledger@metric@ernie_rna@gena_exact\endcsname{0.3308}
\expandafter\def\csname ledger@metricpct@ernie_rna@gena_exact\endcsname{33.08}
\expandafter\def\csname ledger@metric@ernie_rna@genc_exact\endcsname{0.2803}
\expandafter\def\csname ledger@metricpct@ernie_rna@genc_exact\endcsname{28.03}
\expandafter\def\csname ledger@metric@ernie_rna@genf_exact\endcsname{0.2309}
\expandafter\def\csname ledger@metricpct@ernie_rna@genf_exact\endcsname{23.09}
\expandafter\def\csname ledger@metric@ernie_rna@id_exact\endcsname{0.7061}
\expandafter\def\csname ledger@metricpct@ernie_rna@id_exact\endcsname{70.61}
\expandafter\def\csname ledger@metric@ernie_rna@ood_macro_exact\endcsname{0.2807}
\expandafter\def\csname ledger@metricpct@ernie_rna@ood_macro_exact\endcsname{28.07}
\expandafter\def\csname ledger@metric@eternafold@approx_ood_weighted_exact\endcsname{0.3131}
\expandafter\def\csname ledger@metricpct@eternafold@approx_ood_weighted_exact\endcsname{31.31}
\expandafter\def\csname ledger@metric@eternafold@gena_exact\endcsname{0.3171}
\expandafter\def\csname ledger@metricpct@eternafold@gena_exact\endcsname{31.71}
\expandafter\def\csname ledger@metric@eternafold@genc_exact\endcsname{0.3108}
\expandafter\def\csname ledger@metricpct@eternafold@genc_exact\endcsname{31.08}
\expandafter\def\csname ledger@metric@eternafold@genf_exact\endcsname{0.2913}
\expandafter\def\csname ledger@metricpct@eternafold@genf_exact\endcsname{29.13}
\expandafter\def\csname ledger@metric@eternafold@id_exact\endcsname{0.3189}
\expandafter\def\csname ledger@metricpct@eternafold@id_exact\endcsname{31.89}
\expandafter\def\csname ledger@metric@eternafold@ood_macro_exact\endcsname{0.3064}
\expandafter\def\csname ledger@metricpct@eternafold@ood_macro_exact\endcsname{30.64}
\expandafter\def\csname ledger@metric@lofo_diff_t8@macro_exact\endcsname{0.1329}
\expandafter\def\csname ledger@metricpct@lofo_diff_t8@macro_exact\endcsname{13.29}
\expandafter\def\csname ledger@metric@lofo_diff_t8@macro_high\endcsname{0.1429}
\expandafter\def\csname ledger@metricpct@lofo_diff_t8@macro_high\endcsname{14.29}
\expandafter\def\csname ledger@metric@lofo_diff_t8@macro_low\endcsname{0.1233}
\expandafter\def\csname ledger@metricpct@lofo_diff_t8@macro_low\endcsname{12.33}
\expandafter\def\csname ledger@metric@lofo_diff_t8@micro_exact\endcsname{0.1351}
\expandafter\def\csname ledger@metricpct@lofo_diff_t8@micro_exact\endcsname{13.51}
\expandafter\def\csname ledger@metric@lofo_diff_t8@micro_high\endcsname{0.1408}
\expandafter\def\csname ledger@metricpct@lofo_diff_t8@micro_high\endcsname{14.08}
\expandafter\def\csname ledger@metric@lofo_diff_t8@micro_low\endcsname{0.1296}
\expandafter\def\csname ledger@metricpct@lofo_diff_t8@micro_low\endcsname{12.96}
\expandafter\def\csname ledger@metric@lofo_s2@macro_exact\endcsname{0.6018}
\expandafter\def\csname ledger@metricpct@lofo_s2@macro_exact\endcsname{60.18}
\expandafter\def\csname ledger@metric@lofo_s2@macro_flex\endcsname{0.6170}
\expandafter\def\csname ledger@metricpct@lofo_s2@macro_flex\endcsname{61.70}
\expandafter\def\csname ledger@metric@lofo_s2@micro_exact\endcsname{0.6799}
\expandafter\def\csname ledger@metricpct@lofo_s2@micro_exact\endcsname{67.99}
\expandafter\def\csname ledger@metric@lofo_s2@micro_flex\endcsname{0.6965}
\expandafter\def\csname ledger@metricpct@lofo_s2@micro_flex\endcsname{69.65}
\expandafter\def\csname ledger@metric@lofo_s2@pk_f1\endcsname{0.3598}
\expandafter\def\csname ledger@metricpct@lofo_s2@pk_f1\endcsname{35.98}
\expandafter\def\csname ledger@metric@lofo_ten_t1@grpi_pk\endcsname{0.6607}
\expandafter\def\csname ledger@metricpct@lofo_ten_t1@grpi_pk\endcsname{66.07}
\expandafter\def\csname ledger@metric@lofo_ten_t1@macro_exact\endcsname{0.6772}
\expandafter\def\csname ledger@metricpct@lofo_ten_t1@macro_exact\endcsname{67.72}
\expandafter\def\csname ledger@metric@lofo_ten_t1@macro_flex\endcsname{0.6940}
\expandafter\def\csname ledger@metricpct@lofo_ten_t1@macro_flex\endcsname{69.40}
\expandafter\def\csname ledger@metric@lofo_ten_t1@macro_fp_pk\endcsname{0.2872}
\expandafter\def\csname ledger@metricpct@lofo_ten_t1@macro_fp_pk\endcsname{28.72}
\expandafter\def\csname ledger@metric@lofo_ten_t1@macro_pk_f1\endcsname{0.3462}
\expandafter\def\csname ledger@metricpct@lofo_ten_t1@macro_pk_f1\endcsname{34.62}
\expandafter\def\csname ledger@metric@lofo_ten_t1@micro_exact\endcsname{0.8150}
\expandafter\def\csname ledger@metricpct@lofo_ten_t1@micro_exact\endcsname{81.50}
\expandafter\def\csname ledger@metric@lofo_ten_t1@micro_flex\endcsname{0.8377}
\expandafter\def\csname ledger@metricpct@lofo_ten_t1@micro_flex\endcsname{83.77}
\expandafter\def\csname ledger@metric@lofo_ten_t1@micro_fp_pk\endcsname{0.1974}
\expandafter\def\csname ledger@metricpct@lofo_ten_t1@micro_fp_pk\endcsname{19.74}
\expandafter\def\csname ledger@metric@lofo_ten_t1@micro_pk_f1\endcsname{0.5862}
\expandafter\def\csname ledger@metricpct@lofo_ten_t1@micro_pk_f1\endcsname{58.62}
\expandafter\def\csname ledger@metric@lofo_ten_t1@tmrna_pk\endcsname{0.8160}
\expandafter\def\csname ledger@metricpct@lofo_ten_t1@tmrna_pk\endcsname{81.60}
\expandafter\def\csname ledger@metric@lofo_ten_t4@grpi_pk\endcsname{0.6829}
\expandafter\def\csname ledger@metricpct@lofo_ten_t4@grpi_pk\endcsname{68.29}
\expandafter\def\csname ledger@metric@lofo_ten_t4@macro_exact\endcsname{0.6751}
\expandafter\def\csname ledger@metricpct@lofo_ten_t4@macro_exact\endcsname{67.51}
\expandafter\def\csname ledger@metric@lofo_ten_t4@macro_flex\endcsname{0.6913}
\expandafter\def\csname ledger@metricpct@lofo_ten_t4@macro_flex\endcsname{69.13}
\expandafter\def\csname ledger@metric@lofo_ten_t4@macro_fp_pk\endcsname{0.1693}
\expandafter\def\csname ledger@metricpct@lofo_ten_t4@macro_fp_pk\endcsname{16.93}
\expandafter\def\csname ledger@metric@lofo_ten_t4@macro_pk_f1\endcsname{0.3382}
\expandafter\def\csname ledger@metricpct@lofo_ten_t4@macro_pk_f1\endcsname{33.82}
\expandafter\def\csname ledger@metric@lofo_ten_t4@micro_exact\endcsname{0.8078}
\expandafter\def\csname ledger@metricpct@lofo_ten_t4@micro_exact\endcsname{80.78}
\expandafter\def\csname ledger@metric@lofo_ten_t4@micro_flex\endcsname{0.8297}
\expandafter\def\csname ledger@metricpct@lofo_ten_t4@micro_flex\endcsname{82.97}
\expandafter\def\csname ledger@metric@lofo_ten_t4@micro_fp_pk\endcsname{0.1129}
\expandafter\def\csname ledger@metricpct@lofo_ten_t4@micro_fp_pk\endcsname{11.29}
\expandafter\def\csname ledger@metric@lofo_ten_t4@micro_pk_f1\endcsname{0.5547}
\expandafter\def\csname ledger@metricpct@lofo_ten_t4@micro_pk_f1\endcsname{55.47}
\expandafter\def\csname ledger@metric@lofo_ten_t4@tmrna_pk\endcsname{0.8100}
\expandafter\def\csname ledger@metricpct@lofo_ten_t4@tmrna_pk\endcsname{81.00}
\expandafter\def\csname ledger@metric@lofo_ten_t8@grpi_pk\endcsname{0.6778}
\expandafter\def\csname ledger@metricpct@lofo_ten_t8@grpi_pk\endcsname{67.78}
\expandafter\def\csname ledger@metric@lofo_ten_t8@macro_exact\endcsname{0.6757}
\expandafter\def\csname ledger@metricpct@lofo_ten_t8@macro_exact\endcsname{67.57}
\expandafter\def\csname ledger@metric@lofo_ten_t8@macro_flex\endcsname{0.6922}
\expandafter\def\csname ledger@metricpct@lofo_ten_t8@macro_flex\endcsname{69.22}
\expandafter\def\csname ledger@metric@lofo_ten_t8@macro_fp_pk\endcsname{0.1649}
\expandafter\def\csname ledger@metricpct@lofo_ten_t8@macro_fp_pk\endcsname{16.49}
\expandafter\def\csname ledger@metric@lofo_ten_t8@macro_pk_f1\endcsname{0.3368}
\expandafter\def\csname ledger@metricpct@lofo_ten_t8@macro_pk_f1\endcsname{33.68}
\expandafter\def\csname ledger@metric@lofo_ten_t8@micro_exact\endcsname{0.8088}
\expandafter\def\csname ledger@metricpct@lofo_ten_t8@micro_exact\endcsname{80.88}
\expandafter\def\csname ledger@metric@lofo_ten_t8@micro_flex\endcsname{0.8306}
\expandafter\def\csname ledger@metricpct@lofo_ten_t8@micro_flex\endcsname{83.06}
\expandafter\def\csname ledger@metric@lofo_ten_t8@micro_fp_pk\endcsname{0.1091}
\expandafter\def\csname ledger@metricpct@lofo_ten_t8@micro_fp_pk\endcsname{10.91}
\expandafter\def\csname ledger@metric@lofo_ten_t8@micro_pk_f1\endcsname{0.5556}
\expandafter\def\csname ledger@metricpct@lofo_ten_t8@micro_pk_f1\endcsname{55.56}
\expandafter\def\csname ledger@metric@lofo_ten_t8@tmrna_pk\endcsname{0.8096}
\expandafter\def\csname ledger@metricpct@lofo_ten_t8@tmrna_pk\endcsname{80.96}
\expandafter\def\csname ledger@metric@lofo_v_t1@grpi\endcsname{0.7513}
\expandafter\def\csname ledger@metricpct@lofo_v_t1@grpi\endcsname{75.13}
\expandafter\def\csname ledger@metric@lofo_v_t1@macro_exact\endcsname{0.7354}
\expandafter\def\csname ledger@metricpct@lofo_v_t1@macro_exact\endcsname{73.54}
\expandafter\def\csname ledger@metric@lofo_v_t1@macro_flex\endcsname{0.7533}
\expandafter\def\csname ledger@metricpct@lofo_v_t1@macro_flex\endcsname{75.33}
\expandafter\def\csname ledger@metric@lofo_v_t1@micro_exact\endcsname{0.8213}
\expandafter\def\csname ledger@metricpct@lofo_v_t1@micro_exact\endcsname{82.13}
\expandafter\def\csname ledger@metric@lofo_v_t1@micro_flex\endcsname{0.8442}
\expandafter\def\csname ledger@metricpct@lofo_v_t1@micro_flex\endcsname{84.42}
\expandafter\def\csname ledger@metric@lofo_v_t1@pk_f1\endcsname{0.6045}
\expandafter\def\csname ledger@metricpct@lofo_v_t1@pk_f1\endcsname{60.45}
\expandafter\def\csname ledger@metric@lofo_v_t1@rnasep\endcsname{0.8134}
\expandafter\def\csname ledger@metricpct@lofo_v_t1@rnasep\endcsname{81.34}
\expandafter\def\csname ledger@metric@lofo_v_t1@rrna5s\endcsname{0.8651}
\expandafter\def\csname ledger@metricpct@lofo_v_t1@rrna5s\endcsname{86.51}
\expandafter\def\csname ledger@metric@lofo_v_t1@srp\endcsname{0.7351}
\expandafter\def\csname ledger@metricpct@lofo_v_t1@srp\endcsname{73.51}
\expandafter\def\csname ledger@metric@lofo_v_t1@tmrna\endcsname{0.8126}
\expandafter\def\csname ledger@metricpct@lofo_v_t1@tmrna\endcsname{81.26}
\expandafter\def\csname ledger@metric@lofo_v_t1@trna\endcsname{0.9394}
\expandafter\def\csname ledger@metricpct@lofo_v_t1@trna\endcsname{93.94}
\expandafter\def\csname ledger@metric@lofo_v_t4@grpi\endcsname{0.7385}
\expandafter\def\csname ledger@metricpct@lofo_v_t4@grpi\endcsname{73.85}
\expandafter\def\csname ledger@metric@lofo_v_t4@macro_exact\endcsname{0.7336}
\expandafter\def\csname ledger@metricpct@lofo_v_t4@macro_exact\endcsname{73.36}
\expandafter\def\csname ledger@metric@lofo_v_t4@macro_flex\endcsname{0.7504}
\expandafter\def\csname ledger@metricpct@lofo_v_t4@macro_flex\endcsname{75.04}
\expandafter\def\csname ledger@metric@lofo_v_t4@micro_exact\endcsname{0.8141}
\expandafter\def\csname ledger@metricpct@lofo_v_t4@micro_exact\endcsname{81.41}
\expandafter\def\csname ledger@metric@lofo_v_t4@micro_flex\endcsname{0.8360}
\expandafter\def\csname ledger@metricpct@lofo_v_t4@micro_flex\endcsname{83.60}
\expandafter\def\csname ledger@metric@lofo_v_t4@pk_f1\endcsname{0.5702}
\expandafter\def\csname ledger@metricpct@lofo_v_t4@pk_f1\endcsname{57.02}
\expandafter\def\csname ledger@metric@lofo_v_t4@rnasep\endcsname{0.8008}
\expandafter\def\csname ledger@metricpct@lofo_v_t4@rnasep\endcsname{80.08}
\expandafter\def\csname ledger@metric@lofo_v_t4@rrna5s\endcsname{0.8546}
\expandafter\def\csname ledger@metricpct@lofo_v_t4@rrna5s\endcsname{85.46}
\expandafter\def\csname ledger@metric@lofo_v_t4@srp\endcsname{0.7276}
\expandafter\def\csname ledger@metricpct@lofo_v_t4@srp\endcsname{72.76}
\expandafter\def\csname ledger@metric@lofo_v_t4@tmrna\endcsname{0.8088}
\expandafter\def\csname ledger@metricpct@lofo_v_t4@tmrna\endcsname{80.88}
\expandafter\def\csname ledger@metric@lofo_v_t4@trna\endcsname{0.9376}
\expandafter\def\csname ledger@metricpct@lofo_v_t4@trna\endcsname{93.76}
\expandafter\def\csname ledger@metric@lofo_v_t8@grpi\endcsname{0.7396}
\expandafter\def\csname ledger@metricpct@lofo_v_t8@grpi\endcsname{73.96}
\expandafter\def\csname ledger@metric@lofo_v_t8@macro_exact\endcsname{0.7347}
\expandafter\def\csname ledger@metricpct@lofo_v_t8@macro_exact\endcsname{73.47}
\expandafter\def\csname ledger@metric@lofo_v_t8@macro_flex\endcsname{0.7517}
\expandafter\def\csname ledger@metricpct@lofo_v_t8@macro_flex\endcsname{75.17}
\expandafter\def\csname ledger@metric@lofo_v_t8@micro_exact\endcsname{0.8150}
\expandafter\def\csname ledger@metricpct@lofo_v_t8@micro_exact\endcsname{81.50}
\expandafter\def\csname ledger@metric@lofo_v_t8@micro_flex\endcsname{0.8370}
\expandafter\def\csname ledger@metricpct@lofo_v_t8@micro_flex\endcsname{83.70}
\expandafter\def\csname ledger@metric@lofo_v_t8@pk_f1\endcsname{0.5720}
\expandafter\def\csname ledger@metricpct@lofo_v_t8@pk_f1\endcsname{57.20}
\expandafter\def\csname ledger@metric@lofo_v_t8@rnasep\endcsname{0.8018}
\expandafter\def\csname ledger@metricpct@lofo_v_t8@rnasep\endcsname{80.18}
\expandafter\def\csname ledger@metric@lofo_v_t8@rrna5s\endcsname{0.8557}
\expandafter\def\csname ledger@metricpct@lofo_v_t8@rrna5s\endcsname{85.57}
\expandafter\def\csname ledger@metric@lofo_v_t8@srp\endcsname{0.7288}
\expandafter\def\csname ledger@metricpct@lofo_v_t8@srp\endcsname{72.88}
\expandafter\def\csname ledger@metric@lofo_v_t8@tmrna\endcsname{0.8099}
\expandafter\def\csname ledger@metricpct@lofo_v_t8@tmrna\endcsname{80.99}
\expandafter\def\csname ledger@metric@lofo_v_t8@trna\endcsname{0.9375}
\expandafter\def\csname ledger@metricpct@lofo_v_t8@trna\endcsname{93.75}
\expandafter\def\csname ledger@metric@loop_id_drifted_t1@gena_exact\endcsname{0.3724}
\expandafter\def\csname ledger@metricpct@loop_id_drifted_t1@gena_exact\endcsname{37.24}
\expandafter\def\csname ledger@metric@loop_id_drifted_t1@genc_exact\endcsname{0.2661}
\expandafter\def\csname ledger@metricpct@loop_id_drifted_t1@genc_exact\endcsname{26.61}
\expandafter\def\csname ledger@metric@loop_id_drifted_t1@genf_exact\endcsname{0.2229}
\expandafter\def\csname ledger@metricpct@loop_id_drifted_t1@genf_exact\endcsname{22.29}
\expandafter\def\csname ledger@metric@loop_id_drifted_t1@id_exact\endcsname{0.6456}
\expandafter\def\csname ledger@metricpct@loop_id_drifted_t1@id_exact\endcsname{64.56}
\expandafter\def\csname ledger@metric@loop_id_drifted_t1@id_flex\endcsname{0.7298}
\expandafter\def\csname ledger@metricpct@loop_id_drifted_t1@id_flex\endcsname{72.98}
\expandafter\def\csname ledger@metric@loop_id_drifted_t1@ood_exact\endcsname{0.3329}
\expandafter\def\csname ledger@metricpct@loop_id_drifted_t1@ood_exact\endcsname{33.29}
\expandafter\def\csname ledger@metric@loop_id_drifted_t1@ood_flex\endcsname{0.3898}
\expandafter\def\csname ledger@metricpct@loop_id_drifted_t1@ood_flex\endcsname{38.98}
\expandafter\def\csname ledger@metric@loop_id_drifted_t1@ood_fp_pk\endcsname{0.1515}
\expandafter\def\csname ledger@metricpct@loop_id_drifted_t1@ood_fp_pk\endcsname{15.15}
\expandafter\def\csname ledger@metric@loop_id_drifted_t1@ood_macro_exact\endcsname{0.2871}
\expandafter\def\csname ledger@metricpct@loop_id_drifted_t1@ood_macro_exact\endcsname{28.71}
\expandafter\def\csname ledger@metric@loop_id_drifted_t4@gena_exact\endcsname{0.3730}
\expandafter\def\csname ledger@metricpct@loop_id_drifted_t4@gena_exact\endcsname{37.30}
\expandafter\def\csname ledger@metric@loop_id_drifted_t4@genc_exact\endcsname{0.2686}
\expandafter\def\csname ledger@metricpct@loop_id_drifted_t4@genc_exact\endcsname{26.86}
\expandafter\def\csname ledger@metric@loop_id_drifted_t4@genf_exact\endcsname{0.2241}
\expandafter\def\csname ledger@metricpct@loop_id_drifted_t4@genf_exact\endcsname{22.41}
\expandafter\def\csname ledger@metric@loop_id_drifted_t4@id_exact\endcsname{0.6454}
\expandafter\def\csname ledger@metricpct@loop_id_drifted_t4@id_exact\endcsname{64.54}
\expandafter\def\csname ledger@metric@loop_id_drifted_t4@id_flex\endcsname{0.7293}
\expandafter\def\csname ledger@metricpct@loop_id_drifted_t4@id_flex\endcsname{72.93}
\expandafter\def\csname ledger@metric@loop_id_drifted_t4@ood_exact\endcsname{0.3340}
\expandafter\def\csname ledger@metricpct@loop_id_drifted_t4@ood_exact\endcsname{33.40}
\expandafter\def\csname ledger@metric@loop_id_drifted_t4@ood_flex\endcsname{0.3907}
\expandafter\def\csname ledger@metricpct@loop_id_drifted_t4@ood_flex\endcsname{39.07}
\expandafter\def\csname ledger@metric@loop_id_drifted_t4@ood_fp_pk\endcsname{0.1338}
\expandafter\def\csname ledger@metricpct@loop_id_drifted_t4@ood_fp_pk\endcsname{13.38}
\expandafter\def\csname ledger@metric@loop_id_drifted_t4@ood_macro_exact\endcsname{0.2886}
\expandafter\def\csname ledger@metricpct@loop_id_drifted_t4@ood_macro_exact\endcsname{28.86}
\expandafter\def\csname ledger@metric@loop_id_drifted_t8@gena_exact\endcsname{0.3732}
\expandafter\def\csname ledger@metricpct@loop_id_drifted_t8@gena_exact\endcsname{37.32}
\expandafter\def\csname ledger@metric@loop_id_drifted_t8@genc_exact\endcsname{0.2690}
\expandafter\def\csname ledger@metricpct@loop_id_drifted_t8@genc_exact\endcsname{26.90}
\expandafter\def\csname ledger@metric@loop_id_drifted_t8@genf_exact\endcsname{0.2241}
\expandafter\def\csname ledger@metricpct@loop_id_drifted_t8@genf_exact\endcsname{22.41}
\expandafter\def\csname ledger@metric@loop_id_drifted_t8@id_exact\endcsname{0.6454}
\expandafter\def\csname ledger@metricpct@loop_id_drifted_t8@id_exact\endcsname{64.54}
\expandafter\def\csname ledger@metric@loop_id_drifted_t8@id_flex\endcsname{0.7293}
\expandafter\def\csname ledger@metricpct@loop_id_drifted_t8@id_flex\endcsname{72.93}
\expandafter\def\csname ledger@metric@loop_id_drifted_t8@ood_exact\endcsname{0.3343}
\expandafter\def\csname ledger@metricpct@loop_id_drifted_t8@ood_exact\endcsname{33.43}
\expandafter\def\csname ledger@metric@loop_id_drifted_t8@ood_flex\endcsname{0.3910}
\expandafter\def\csname ledger@metricpct@loop_id_drifted_t8@ood_flex\endcsname{39.10}
\expandafter\def\csname ledger@metric@loop_id_drifted_t8@ood_fp_pk\endcsname{0.1312}
\expandafter\def\csname ledger@metricpct@loop_id_drifted_t8@ood_fp_pk\endcsname{13.12}
\expandafter\def\csname ledger@metric@loop_id_drifted_t8@ood_macro_exact\endcsname{0.2888}
\expandafter\def\csname ledger@metricpct@loop_id_drifted_t8@ood_macro_exact\endcsname{28.88}
\expandafter\def\csname ledger@metric@loop_mopd_fast_t1@gena_exact\endcsname{0.3392}
\expandafter\def\csname ledger@metricpct@loop_mopd_fast_t1@gena_exact\endcsname{33.92}
\expandafter\def\csname ledger@metric@loop_mopd_fast_t1@genc_exact\endcsname{0.2601}
\expandafter\def\csname ledger@metricpct@loop_mopd_fast_t1@genc_exact\endcsname{26.01}
\expandafter\def\csname ledger@metric@loop_mopd_fast_t1@genf_exact\endcsname{0.2072}
\expandafter\def\csname ledger@metricpct@loop_mopd_fast_t1@genf_exact\endcsname{20.72}
\expandafter\def\csname ledger@metric@loop_mopd_fast_t1@id_exact\endcsname{0.6153}
\expandafter\def\csname ledger@metricpct@loop_mopd_fast_t1@id_exact\endcsname{61.53}
\expandafter\def\csname ledger@metric@loop_mopd_fast_t1@id_flex\endcsname{0.6892}
\expandafter\def\csname ledger@metricpct@loop_mopd_fast_t1@id_flex\endcsname{68.92}
\expandafter\def\csname ledger@metric@loop_mopd_fast_t1@ood_exact\endcsname{0.3078}
\expandafter\def\csname ledger@metricpct@loop_mopd_fast_t1@ood_exact\endcsname{30.78}
\expandafter\def\csname ledger@metric@loop_mopd_fast_t1@ood_flex\endcsname{0.3473}
\expandafter\def\csname ledger@metricpct@loop_mopd_fast_t1@ood_flex\endcsname{34.73}
\expandafter\def\csname ledger@metric@loop_mopd_fast_t1@ood_fp_pk\endcsname{0.0683}
\expandafter\def\csname ledger@metricpct@loop_mopd_fast_t1@ood_fp_pk\endcsname{6.83}
\expandafter\def\csname ledger@metric@loop_mopd_fast_t1@ood_macro_exact\endcsname{0.2688}
\expandafter\def\csname ledger@metricpct@loop_mopd_fast_t1@ood_macro_exact\endcsname{26.88}
\expandafter\def\csname ledger@metric@loop_mopd_fast_t4@gena_exact\endcsname{0.3476}
\expandafter\def\csname ledger@metricpct@loop_mopd_fast_t4@gena_exact\endcsname{34.76}
\expandafter\def\csname ledger@metric@loop_mopd_fast_t4@genc_exact\endcsname{0.2888}
\expandafter\def\csname ledger@metricpct@loop_mopd_fast_t4@genc_exact\endcsname{28.88}
\expandafter\def\csname ledger@metric@loop_mopd_fast_t4@genf_exact\endcsname{0.2139}
\expandafter\def\csname ledger@metricpct@loop_mopd_fast_t4@genf_exact\endcsname{21.39}
\expandafter\def\csname ledger@metric@loop_mopd_fast_t4@id_exact\endcsname{0.6189}
\expandafter\def\csname ledger@metricpct@loop_mopd_fast_t4@id_exact\endcsname{61.89}
\expandafter\def\csname ledger@metric@loop_mopd_fast_t4@id_flex\endcsname{0.6945}
\expandafter\def\csname ledger@metricpct@loop_mopd_fast_t4@id_flex\endcsname{69.45}
\expandafter\def\csname ledger@metric@loop_mopd_fast_t4@ood_exact\endcsname{0.3208}
\expandafter\def\csname ledger@metricpct@loop_mopd_fast_t4@ood_exact\endcsname{32.08}
\expandafter\def\csname ledger@metric@loop_mopd_fast_t4@ood_flex\endcsname{0.3642}
\expandafter\def\csname ledger@metricpct@loop_mopd_fast_t4@ood_flex\endcsname{36.42}
\expandafter\def\csname ledger@metric@loop_mopd_fast_t4@ood_fp_pk\endcsname{0.0470}
\expandafter\def\csname ledger@metricpct@loop_mopd_fast_t4@ood_fp_pk\endcsname{4.70}
\expandafter\def\csname ledger@metric@loop_mopd_fast_t4@ood_macro_exact\endcsname{0.2834}
\expandafter\def\csname ledger@metricpct@loop_mopd_fast_t4@ood_macro_exact\endcsname{28.34}
\expandafter\def\csname ledger@metric@loop_mopd_t1@gena_exact\endcsname{0.3592}
\expandafter\def\csname ledger@metricpct@loop_mopd_t1@gena_exact\endcsname{35.92}
\expandafter\def\csname ledger@metric@loop_mopd_t1@genc_exact\endcsname{0.3477}
\expandafter\def\csname ledger@metricpct@loop_mopd_t1@genc_exact\endcsname{34.77}
\expandafter\def\csname ledger@metric@loop_mopd_t1@genf_exact\endcsname{0.2281}
\expandafter\def\csname ledger@metricpct@loop_mopd_t1@genf_exact\endcsname{22.81}
\expandafter\def\csname ledger@metric@loop_mopd_t1@id_exact\endcsname{0.6294}
\expandafter\def\csname ledger@metricpct@loop_mopd_t1@id_exact\endcsname{62.94}
\expandafter\def\csname ledger@metric@loop_mopd_t1@id_flex\endcsname{0.7091}
\expandafter\def\csname ledger@metricpct@loop_mopd_t1@id_flex\endcsname{70.91}
\expandafter\def\csname ledger@metric@loop_mopd_t1@ood_exact\endcsname{0.3439}
\expandafter\def\csname ledger@metricpct@loop_mopd_t1@ood_exact\endcsname{34.39}
\expandafter\def\csname ledger@metric@loop_mopd_t1@ood_flex\endcsname{0.3979}
\expandafter\def\csname ledger@metricpct@loop_mopd_t1@ood_flex\endcsname{39.79}
\expandafter\def\csname ledger@metric@loop_mopd_t1@ood_fp_pk\endcsname{0.1693}
\expandafter\def\csname ledger@metricpct@loop_mopd_t1@ood_fp_pk\endcsname{16.93}
\expandafter\def\csname ledger@metric@loop_mopd_t1@ood_macro_exact\endcsname{0.3116}
\expandafter\def\csname ledger@metricpct@loop_mopd_t1@ood_macro_exact\endcsname{31.16}
\expandafter\def\csname ledger@metric@loop_mopd_t4@gena_exact\endcsname{0.3669}
\expandafter\def\csname ledger@metricpct@loop_mopd_t4@gena_exact\endcsname{36.69}
\expandafter\def\csname ledger@metric@loop_mopd_t4@genc_exact\endcsname{0.3680}
\expandafter\def\csname ledger@metricpct@loop_mopd_t4@genc_exact\endcsname{36.80}
\expandafter\def\csname ledger@metric@loop_mopd_t4@genf_exact\endcsname{0.2412}
\expandafter\def\csname ledger@metricpct@loop_mopd_t4@genf_exact\endcsname{24.12}
\expandafter\def\csname ledger@metric@loop_mopd_t4@id_exact\endcsname{0.6312}
\expandafter\def\csname ledger@metricpct@loop_mopd_t4@id_exact\endcsname{63.12}
\expandafter\def\csname ledger@metric@loop_mopd_t4@id_flex\endcsname{0.7116}
\expandafter\def\csname ledger@metricpct@loop_mopd_t4@id_flex\endcsname{71.16}
\expandafter\def\csname ledger@metric@loop_mopd_t4@ood_exact\endcsname{0.3551}
\expandafter\def\csname ledger@metricpct@loop_mopd_t4@ood_exact\endcsname{35.51}
\expandafter\def\csname ledger@metric@loop_mopd_t4@ood_flex\endcsname{0.4120}
\expandafter\def\csname ledger@metricpct@loop_mopd_t4@ood_flex\endcsname{41.20}
\expandafter\def\csname ledger@metric@loop_mopd_t4@ood_fp_pk\endcsname{0.1137}
\expandafter\def\csname ledger@metricpct@loop_mopd_t4@ood_fp_pk\endcsname{11.37}
\expandafter\def\csname ledger@metric@loop_mopd_t4@ood_macro_exact\endcsname{0.3253}
\expandafter\def\csname ledger@metricpct@loop_mopd_t4@ood_macro_exact\endcsname{32.53}
\expandafter\def\csname ledger@metric@loop_mopd_t8@gena_exact\endcsname{0.3674}
\expandafter\def\csname ledger@metricpct@loop_mopd_t8@gena_exact\endcsname{36.74}
\expandafter\def\csname ledger@metric@loop_mopd_t8@genc_exact\endcsname{0.3704}
\expandafter\def\csname ledger@metricpct@loop_mopd_t8@genc_exact\endcsname{37.04}
\expandafter\def\csname ledger@metric@loop_mopd_t8@genf_exact\endcsname{0.2436}
\expandafter\def\csname ledger@metricpct@loop_mopd_t8@genf_exact\endcsname{24.36}
\expandafter\def\csname ledger@metric@loop_mopd_t8@id_exact\endcsname{0.6301}
\expandafter\def\csname ledger@metricpct@loop_mopd_t8@id_exact\endcsname{63.01}
\expandafter\def\csname ledger@metric@loop_mopd_t8@id_flex\endcsname{0.7109}
\expandafter\def\csname ledger@metricpct@loop_mopd_t8@id_flex\endcsname{71.09}
\expandafter\def\csname ledger@metric@loop_mopd_t8@ood_exact\endcsname{0.3562}
\expandafter\def\csname ledger@metricpct@loop_mopd_t8@ood_exact\endcsname{35.62}
\expandafter\def\csname ledger@metric@loop_mopd_t8@ood_flex\endcsname{0.4138}
\expandafter\def\csname ledger@metricpct@loop_mopd_t8@ood_flex\endcsname{41.38}
\expandafter\def\csname ledger@metric@loop_mopd_t8@ood_fp_pk\endcsname{0.0938}
\expandafter\def\csname ledger@metricpct@loop_mopd_t8@ood_fp_pk\endcsname{9.38}
\expandafter\def\csname ledger@metric@loop_mopd_t8@ood_macro_exact\endcsname{0.3271}
\expandafter\def\csname ledger@metricpct@loop_mopd_t8@ood_macro_exact\endcsname{32.71}
\expandafter\def\csname ledger@metric@loop_stage2@gena_exact\endcsname{0.3705}
\expandafter\def\csname ledger@metricpct@loop_stage2@gena_exact\endcsname{37.05}
\expandafter\def\csname ledger@metric@loop_stage2@genc_exact\endcsname{0.2796}
\expandafter\def\csname ledger@metricpct@loop_stage2@genc_exact\endcsname{27.96}
\expandafter\def\csname ledger@metric@loop_stage2@genf_exact\endcsname{0.2404}
\expandafter\def\csname ledger@metricpct@loop_stage2@genf_exact\endcsname{24.04}
\expandafter\def\csname ledger@metric@loop_stage2@id_exact\endcsname{0.6552}
\expandafter\def\csname ledger@metricpct@loop_stage2@id_exact\endcsname{65.52}
\expandafter\def\csname ledger@metric@loop_stage2@id_flex\endcsname{0.7365}
\expandafter\def\csname ledger@metricpct@loop_stage2@id_flex\endcsname{73.65}
\expandafter\def\csname ledger@metric@loop_stage2@ood_exact\endcsname{0.3365}
\expandafter\def\csname ledger@metricpct@loop_stage2@ood_exact\endcsname{33.65}
\expandafter\def\csname ledger@metric@loop_stage2@ood_flex\endcsname{0.3920}
\expandafter\def\csname ledger@metricpct@loop_stage2@ood_flex\endcsname{39.20}
\expandafter\def\csname ledger@metric@loop_stage2@ood_fp_pk\endcsname{0.2029}
\expandafter\def\csname ledger@metricpct@loop_stage2@ood_fp_pk\endcsname{20.29}
\expandafter\def\csname ledger@metric@loop_stage2@ood_macro_exact\endcsname{0.2968}
\expandafter\def\csname ledger@metricpct@loop_stage2@ood_macro_exact\endcsname{29.68}
\expandafter\def\csname ledger@metric@loop_stage2_pass1@gena_exact\endcsname{0.3701}
\expandafter\def\csname ledger@metricpct@loop_stage2_pass1@gena_exact\endcsname{37.01}
\expandafter\def\csname ledger@metric@loop_stage2_pass1@genc_exact\endcsname{0.2925}
\expandafter\def\csname ledger@metricpct@loop_stage2_pass1@genc_exact\endcsname{29.25}
\expandafter\def\csname ledger@metric@loop_stage2_pass1@genf_exact\endcsname{0.2502}
\expandafter\def\csname ledger@metricpct@loop_stage2_pass1@genf_exact\endcsname{25.02}
\expandafter\def\csname ledger@metric@loop_stage2_pass1@id_exact\endcsname{0.6509}
\expandafter\def\csname ledger@metricpct@loop_stage2_pass1@id_exact\endcsname{65.09}
\expandafter\def\csname ledger@metric@loop_stage2_pass1@id_flex\endcsname{0.7342}
\expandafter\def\csname ledger@metricpct@loop_stage2_pass1@id_flex\endcsname{73.42}
\expandafter\def\csname ledger@metric@loop_stage2_pass1@ood_exact\endcsname{0.3403}
\expandafter\def\csname ledger@metricpct@loop_stage2_pass1@ood_exact\endcsname{34.03}
\expandafter\def\csname ledger@metric@loop_stage2_pass1@ood_flex\endcsname{0.3994}
\expandafter\def\csname ledger@metricpct@loop_stage2_pass1@ood_flex\endcsname{39.94}
\expandafter\def\csname ledger@metric@loop_stage2_pass1@ood_fp_pk\endcsname{0.3155}
\expandafter\def\csname ledger@metricpct@loop_stage2_pass1@ood_fp_pk\endcsname{31.55}
\expandafter\def\csname ledger@metric@loop_stage2_pass1@ood_macro_exact\endcsname{0.3043}
\expandafter\def\csname ledger@metricpct@loop_stage2_pass1@ood_macro_exact\endcsname{30.43}
\expandafter\def\csname ledger@metric@m1_sft_t1@gena_exact\endcsname{0.4110}
\expandafter\def\csname ledger@metricpct@m1_sft_t1@gena_exact\endcsname{41.10}
\expandafter\def\csname ledger@metric@m1_sft_t1@genc_exact\endcsname{0.3804}
\expandafter\def\csname ledger@metricpct@m1_sft_t1@genc_exact\endcsname{38.04}
\expandafter\def\csname ledger@metric@m1_sft_t1@genf_exact\endcsname{0.3397}
\expandafter\def\csname ledger@metricpct@m1_sft_t1@genf_exact\endcsname{33.97}
\expandafter\def\csname ledger@metric@m1_sft_t1@id_exact\endcsname{0.5571}
\expandafter\def\csname ledger@metricpct@m1_sft_t1@id_exact\endcsname{55.71}
\expandafter\def\csname ledger@metric@m1_sft_t1@id_flex\endcsname{0.6323}
\expandafter\def\csname ledger@metricpct@m1_sft_t1@id_flex\endcsname{63.23}
\expandafter\def\csname ledger@metric@m1_sft_t1@ood_exact\endcsname{0.3969}
\expandafter\def\csname ledger@metricpct@m1_sft_t1@ood_exact\endcsname{39.69}
\expandafter\def\csname ledger@metric@m1_sft_t1@ood_flex\endcsname{0.4482}
\expandafter\def\csname ledger@metricpct@m1_sft_t1@ood_flex\endcsname{44.82}
\expandafter\def\csname ledger@metric@m1_sft_t1@ood_fp_pk\endcsname{0.1991}
\expandafter\def\csname ledger@metricpct@m1_sft_t1@ood_fp_pk\endcsname{19.91}
\expandafter\def\csname ledger@metric@m1_sft_t1@ood_macro_exact\endcsname{0.3770}
\expandafter\def\csname ledger@metricpct@m1_sft_t1@ood_macro_exact\endcsname{37.70}
\expandafter\def\csname ledger@metric@m1_sft_t4@gena_exact\endcsname{0.3704}
\expandafter\def\csname ledger@metricpct@m1_sft_t4@gena_exact\endcsname{37.04}
\expandafter\def\csname ledger@metric@m1_sft_t4@genc_exact\endcsname{0.3518}
\expandafter\def\csname ledger@metricpct@m1_sft_t4@genc_exact\endcsname{35.18}
\expandafter\def\csname ledger@metric@m1_sft_t4@genf_exact\endcsname{0.3231}
\expandafter\def\csname ledger@metricpct@m1_sft_t4@genf_exact\endcsname{32.31}
\expandafter\def\csname ledger@metric@m1_sft_t4@id_exact\endcsname{0.5207}
\expandafter\def\csname ledger@metricpct@m1_sft_t4@id_exact\endcsname{52.07}
\expandafter\def\csname ledger@metric@m1_sft_t4@id_flex\endcsname{0.5741}
\expandafter\def\csname ledger@metricpct@m1_sft_t4@id_flex\endcsname{57.41}
\expandafter\def\csname ledger@metric@m1_sft_t4@ood_exact\endcsname{0.3615}
\expandafter\def\csname ledger@metricpct@m1_sft_t4@ood_exact\endcsname{36.15}
\expandafter\def\csname ledger@metric@m1_sft_t4@ood_flex\endcsname{0.3996}
\expandafter\def\csname ledger@metricpct@m1_sft_t4@ood_flex\endcsname{39.96}
\expandafter\def\csname ledger@metric@m1_sft_t4@ood_fp_pk\endcsname{0.0333}
\expandafter\def\csname ledger@metricpct@m1_sft_t4@ood_fp_pk\endcsname{3.33}
\expandafter\def\csname ledger@metric@m1_sft_t4@ood_macro_exact\endcsname{0.3484}
\expandafter\def\csname ledger@metricpct@m1_sft_t4@ood_macro_exact\endcsname{34.84}
\expandafter\def\csname ledger@metric@m1_sft_t8@gena_exact\endcsname{0.3710}
\expandafter\def\csname ledger@metricpct@m1_sft_t8@gena_exact\endcsname{37.10}
\expandafter\def\csname ledger@metric@m1_sft_t8@genc_exact\endcsname{0.3521}
\expandafter\def\csname ledger@metricpct@m1_sft_t8@genc_exact\endcsname{35.21}
\expandafter\def\csname ledger@metric@m1_sft_t8@genf_exact\endcsname{0.3233}
\expandafter\def\csname ledger@metricpct@m1_sft_t8@genf_exact\endcsname{32.33}
\expandafter\def\csname ledger@metric@m1_sft_t8@id_exact\endcsname{0.5212}
\expandafter\def\csname ledger@metricpct@m1_sft_t8@id_exact\endcsname{52.12}
\expandafter\def\csname ledger@metric@m1_sft_t8@id_flex\endcsname{0.5747}
\expandafter\def\csname ledger@metricpct@m1_sft_t8@id_flex\endcsname{57.47}
\expandafter\def\csname ledger@metric@m1_sft_t8@ood_exact\endcsname{0.3620}
\expandafter\def\csname ledger@metricpct@m1_sft_t8@ood_exact\endcsname{36.20}
\expandafter\def\csname ledger@metric@m1_sft_t8@ood_flex\endcsname{0.4000}
\expandafter\def\csname ledger@metricpct@m1_sft_t8@ood_flex\endcsname{40.00}
\expandafter\def\csname ledger@metric@m1_sft_t8@ood_fp_pk\endcsname{0.0330}
\expandafter\def\csname ledger@metricpct@m1_sft_t8@ood_fp_pk\endcsname{3.30}
\expandafter\def\csname ledger@metric@m1_sft_t8@ood_macro_exact\endcsname{0.3488}
\expandafter\def\csname ledger@metricpct@m1_sft_t8@ood_macro_exact\endcsname{34.88}
\expandafter\def\csname ledger@metric@m1_t1@gena_exact\endcsname{0.4184}
\expandafter\def\csname ledger@metricpct@m1_t1@gena_exact\endcsname{41.84}
\expandafter\def\csname ledger@metric@m1_t1@genc_exact\endcsname{0.3918}
\expandafter\def\csname ledger@metricpct@m1_t1@genc_exact\endcsname{39.18}
\expandafter\def\csname ledger@metric@m1_t1@genf_exact\endcsname{0.3294}
\expandafter\def\csname ledger@metricpct@m1_t1@genf_exact\endcsname{32.94}
\expandafter\def\csname ledger@metric@m1_t1@id_exact\endcsname{0.5693}
\expandafter\def\csname ledger@metricpct@m1_t1@id_exact\endcsname{56.93}
\expandafter\def\csname ledger@metric@m1_t1@id_flex\endcsname{0.6512}
\expandafter\def\csname ledger@metricpct@m1_t1@id_flex\endcsname{65.12}
\expandafter\def\csname ledger@metric@m1_t1@ood_exact\endcsname{0.4036}
\expandafter\def\csname ledger@metricpct@m1_t1@ood_exact\endcsname{40.36}
\expandafter\def\csname ledger@metric@m1_t1@ood_flex\endcsname{0.4607}
\expandafter\def\csname ledger@metricpct@m1_t1@ood_flex\endcsname{46.07}
\expandafter\def\csname ledger@metric@m1_t1@ood_fp_pk\endcsname{0.2636}
\expandafter\def\csname ledger@metricpct@m1_t1@ood_fp_pk\endcsname{26.36}
\expandafter\def\csname ledger@metric@m1_t1@ood_macro_exact\endcsname{0.3799}
\expandafter\def\csname ledger@metricpct@m1_t1@ood_macro_exact\endcsname{37.99}
\expandafter\def\csname ledger@metric@m1_t4@gena_exact\endcsname{0.4207}
\expandafter\def\csname ledger@metricpct@m1_t4@gena_exact\endcsname{42.07}
\expandafter\def\csname ledger@metric@m1_t4@genc_exact\endcsname{0.3949}
\expandafter\def\csname ledger@metricpct@m1_t4@genc_exact\endcsname{39.49}
\expandafter\def\csname ledger@metric@m1_t4@genf_exact\endcsname{0.3416}
\expandafter\def\csname ledger@metricpct@m1_t4@genf_exact\endcsname{34.16}
\expandafter\def\csname ledger@metric@m1_t4@id_exact\endcsname{0.5726}
\expandafter\def\csname ledger@metricpct@m1_t4@id_exact\endcsname{57.26}
\expandafter\def\csname ledger@metric@m1_t4@id_flex\endcsname{0.6550}
\expandafter\def\csname ledger@metricpct@m1_t4@id_flex\endcsname{65.50}
\expandafter\def\csname ledger@metric@m1_t4@ood_exact\endcsname{0.4070}
\expandafter\def\csname ledger@metricpct@m1_t4@ood_exact\endcsname{40.70}
\expandafter\def\csname ledger@metric@m1_t4@ood_flex\endcsname{0.4652}
\expandafter\def\csname ledger@metricpct@m1_t4@ood_flex\endcsname{46.52}
\expandafter\def\csname ledger@metric@m1_t4@ood_fp_pk\endcsname{0.1928}
\expandafter\def\csname ledger@metricpct@m1_t4@ood_fp_pk\endcsname{19.28}
\expandafter\def\csname ledger@metric@m1_t4@ood_macro_exact\endcsname{0.3857}
\expandafter\def\csname ledger@metricpct@m1_t4@ood_macro_exact\endcsname{38.57}
\expandafter\def\csname ledger@metric@m1_t8@gena_exact\endcsname{0.4202}
\expandafter\def\csname ledger@metricpct@m1_t8@gena_exact\endcsname{42.02}
\expandafter\def\csname ledger@metric@m1_t8@genc_exact\endcsname{0.3950}
\expandafter\def\csname ledger@metricpct@m1_t8@genc_exact\endcsname{39.50}
\expandafter\def\csname ledger@metric@m1_t8@genf_exact\endcsname{0.3432}
\expandafter\def\csname ledger@metricpct@m1_t8@genf_exact\endcsname{34.32}
\expandafter\def\csname ledger@metric@m1_t8@id_exact\endcsname{0.5721}
\expandafter\def\csname ledger@metricpct@m1_t8@id_exact\endcsname{57.21}
\expandafter\def\csname ledger@metric@m1_t8@id_flex\endcsname{0.6549}
\expandafter\def\csname ledger@metricpct@m1_t8@id_flex\endcsname{65.49}
\expandafter\def\csname ledger@metric@m1_t8@ood_exact\endcsname{0.4069}
\expandafter\def\csname ledger@metricpct@m1_t8@ood_exact\endcsname{40.69}
\expandafter\def\csname ledger@metric@m1_t8@ood_flex\endcsname{0.4653}
\expandafter\def\csname ledger@metricpct@m1_t8@ood_flex\endcsname{46.53}
\expandafter\def\csname ledger@metric@m1_t8@ood_fp_pk\endcsname{0.1629}
\expandafter\def\csname ledger@metricpct@m1_t8@ood_fp_pk\endcsname{16.29}
\expandafter\def\csname ledger@metric@m1_t8@ood_macro_exact\endcsname{0.3861}
\expandafter\def\csname ledger@metricpct@m1_t8@ood_macro_exact\endcsname{38.61}
\expandafter\def\csname ledger@metric@m2_sft_t1@gena_exact\endcsname{0.4197}
\expandafter\def\csname ledger@metricpct@m2_sft_t1@gena_exact\endcsname{41.97}
\expandafter\def\csname ledger@metric@m2_sft_t1@genc_exact\endcsname{0.4468}
\expandafter\def\csname ledger@metricpct@m2_sft_t1@genc_exact\endcsname{44.68}
\expandafter\def\csname ledger@metric@m2_sft_t1@genf_exact\endcsname{0.3653}
\expandafter\def\csname ledger@metricpct@m2_sft_t1@genf_exact\endcsname{36.53}
\expandafter\def\csname ledger@metric@m2_sft_t1@id_exact\endcsname{0.5847}
\expandafter\def\csname ledger@metricpct@m2_sft_t1@id_exact\endcsname{58.47}
\expandafter\def\csname ledger@metric@m2_sft_t1@id_flex\endcsname{0.6587}
\expandafter\def\csname ledger@metricpct@m2_sft_t1@id_flex\endcsname{65.87}
\expandafter\def\csname ledger@metric@m2_sft_t1@ood_exact\endcsname{0.4209}
\expandafter\def\csname ledger@metricpct@m2_sft_t1@ood_exact\endcsname{42.09}
\expandafter\def\csname ledger@metric@m2_sft_t1@ood_flex\endcsname{0.4816}
\expandafter\def\csname ledger@metricpct@m2_sft_t1@ood_flex\endcsname{48.16}
\expandafter\def\csname ledger@metric@m2_sft_t1@ood_fp_pk\endcsname{0.1871}
\expandafter\def\csname ledger@metricpct@m2_sft_t1@ood_fp_pk\endcsname{18.71}
\expandafter\def\csname ledger@metric@m2_sft_t1@ood_macro_exact\endcsname{0.4106}
\expandafter\def\csname ledger@metricpct@m2_sft_t1@ood_macro_exact\endcsname{41.06}
\expandafter\def\csname ledger@metric@m2_sft_t4@gena_exact\endcsname{0.3912}
\expandafter\def\csname ledger@metricpct@m2_sft_t4@gena_exact\endcsname{39.12}
\expandafter\def\csname ledger@metric@m2_sft_t4@genc_exact\endcsname{0.4248}
\expandafter\def\csname ledger@metricpct@m2_sft_t4@genc_exact\endcsname{42.48}
\expandafter\def\csname ledger@metric@m2_sft_t4@genf_exact\endcsname{0.3598}
\expandafter\def\csname ledger@metricpct@m2_sft_t4@genf_exact\endcsname{35.98}
\expandafter\def\csname ledger@metric@m2_sft_t4@id_exact\endcsname{0.5447}
\expandafter\def\csname ledger@metricpct@m2_sft_t4@id_exact\endcsname{54.47}
\expandafter\def\csname ledger@metric@m2_sft_t4@id_flex\endcsname{0.5951}
\expandafter\def\csname ledger@metricpct@m2_sft_t4@id_flex\endcsname{59.51}
\expandafter\def\csname ledger@metric@m2_sft_t4@ood_exact\endcsname{0.3961}
\expandafter\def\csname ledger@metricpct@m2_sft_t4@ood_exact\endcsname{39.61}
\expandafter\def\csname ledger@metric@m2_sft_t4@ood_flex\endcsname{0.4418}
\expandafter\def\csname ledger@metricpct@m2_sft_t4@ood_flex\endcsname{44.18}
\expandafter\def\csname ledger@metric@m2_sft_t4@ood_fp_pk\endcsname{0.0269}
\expandafter\def\csname ledger@metricpct@m2_sft_t4@ood_fp_pk\endcsname{2.69}
\expandafter\def\csname ledger@metric@m2_sft_t4@ood_macro_exact\endcsname{0.3919}
\expandafter\def\csname ledger@metricpct@m2_sft_t4@ood_macro_exact\endcsname{39.19}
\expandafter\def\csname ledger@metric@m2_sft_t8@gena_exact\endcsname{0.3914}
\expandafter\def\csname ledger@metricpct@m2_sft_t8@gena_exact\endcsname{39.14}
\expandafter\def\csname ledger@metric@m2_sft_t8@genc_exact\endcsname{0.4253}
\expandafter\def\csname ledger@metricpct@m2_sft_t8@genc_exact\endcsname{42.53}
\expandafter\def\csname ledger@metric@m2_sft_t8@genf_exact\endcsname{0.3590}
\expandafter\def\csname ledger@metricpct@m2_sft_t8@genf_exact\endcsname{35.90}
\expandafter\def\csname ledger@metric@m2_sft_t8@id_exact\endcsname{0.5444}
\expandafter\def\csname ledger@metricpct@m2_sft_t8@id_exact\endcsname{54.44}
\expandafter\def\csname ledger@metric@m2_sft_t8@id_flex\endcsname{0.5951}
\expandafter\def\csname ledger@metricpct@m2_sft_t8@id_flex\endcsname{59.51}
\expandafter\def\csname ledger@metric@m2_sft_t8@ood_exact\endcsname{0.3963}
\expandafter\def\csname ledger@metricpct@m2_sft_t8@ood_exact\endcsname{39.63}
\expandafter\def\csname ledger@metric@m2_sft_t8@ood_flex\endcsname{0.4420}
\expandafter\def\csname ledger@metricpct@m2_sft_t8@ood_flex\endcsname{44.20}
\expandafter\def\csname ledger@metric@m2_sft_t8@ood_fp_pk\endcsname{0.0268}
\expandafter\def\csname ledger@metricpct@m2_sft_t8@ood_fp_pk\endcsname{2.68}
\expandafter\def\csname ledger@metric@m2_sft_t8@ood_macro_exact\endcsname{0.3919}
\expandafter\def\csname ledger@metricpct@m2_sft_t8@ood_macro_exact\endcsname{39.19}
\expandafter\def\csname ledger@metric@m2_t1@gena_exact\endcsname{0.4213}
\expandafter\def\csname ledger@metricpct@m2_t1@gena_exact\endcsname{42.13}
\expandafter\def\csname ledger@metric@m2_t1@genc_exact\endcsname{0.4211}
\expandafter\def\csname ledger@metricpct@m2_t1@genc_exact\endcsname{42.11}
\expandafter\def\csname ledger@metric@m2_t1@genf_exact\endcsname{0.3529}
\expandafter\def\csname ledger@metricpct@m2_t1@genf_exact\endcsname{35.29}
\expandafter\def\csname ledger@metric@m2_t1@id_exact\endcsname{0.5907}
\expandafter\def\csname ledger@metricpct@m2_t1@id_exact\endcsname{59.07}
\expandafter\def\csname ledger@metric@m2_t1@id_flex\endcsname{0.6739}
\expandafter\def\csname ledger@metricpct@m2_t1@id_flex\endcsname{67.39}
\expandafter\def\csname ledger@metric@m2_t1@ood_exact\endcsname{0.4147}
\expandafter\def\csname ledger@metricpct@m2_t1@ood_exact\endcsname{41.47}
\expandafter\def\csname ledger@metric@m2_t1@ood_flex\endcsname{0.4783}
\expandafter\def\csname ledger@metricpct@m2_t1@ood_flex\endcsname{47.83}
\expandafter\def\csname ledger@metric@m2_t1@ood_fp_pk\endcsname{0.3712}
\expandafter\def\csname ledger@metricpct@m2_t1@ood_fp_pk\endcsname{37.12}
\expandafter\def\csname ledger@metric@m2_t1@ood_macro_exact\endcsname{0.3984}
\expandafter\def\csname ledger@metricpct@m2_t1@ood_macro_exact\endcsname{39.84}
\expandafter\def\csname ledger@metric@m2_t4@gena_exact\endcsname{0.4243}
\expandafter\def\csname ledger@metricpct@m2_t4@gena_exact\endcsname{42.43}
\expandafter\def\csname ledger@metric@m2_t4@genc_exact\endcsname{0.4269}
\expandafter\def\csname ledger@metricpct@m2_t4@genc_exact\endcsname{42.69}
\expandafter\def\csname ledger@metric@m2_t4@genf_exact\endcsname{0.3680}
\expandafter\def\csname ledger@metricpct@m2_t4@genf_exact\endcsname{36.80}
\expandafter\def\csname ledger@metric@m2_t4@id_exact\endcsname{0.5954}
\expandafter\def\csname ledger@metricpct@m2_t4@id_exact\endcsname{59.54}
\expandafter\def\csname ledger@metric@m2_t4@id_flex\endcsname{0.6788}
\expandafter\def\csname ledger@metricpct@m2_t4@id_flex\endcsname{67.88}
\expandafter\def\csname ledger@metric@m2_t4@ood_exact\endcsname{0.4195}
\expandafter\def\csname ledger@metricpct@m2_t4@ood_exact\endcsname{41.95}
\expandafter\def\csname ledger@metric@m2_t4@ood_flex\endcsname{0.4838}
\expandafter\def\csname ledger@metricpct@m2_t4@ood_flex\endcsname{48.38}
\expandafter\def\csname ledger@metric@m2_t4@ood_fp_pk\endcsname{0.2617}
\expandafter\def\csname ledger@metricpct@m2_t4@ood_fp_pk\endcsname{26.17}
\expandafter\def\csname ledger@metric@m2_t4@ood_macro_exact\endcsname{0.4064}
\expandafter\def\csname ledger@metricpct@m2_t4@ood_macro_exact\endcsname{40.64}
\expandafter\def\csname ledger@metric@m2_t8@gena_exact\endcsname{0.4242}
\expandafter\def\csname ledger@metricpct@m2_t8@gena_exact\endcsname{42.42}
\expandafter\def\csname ledger@metric@m2_t8@genc_exact\endcsname{0.4274}
\expandafter\def\csname ledger@metricpct@m2_t8@genc_exact\endcsname{42.74}
\expandafter\def\csname ledger@metric@m2_t8@genf_exact\endcsname{0.3705}
\expandafter\def\csname ledger@metricpct@m2_t8@genf_exact\endcsname{37.05}
\expandafter\def\csname ledger@metric@m2_t8@id_exact\endcsname{0.5950}
\expandafter\def\csname ledger@metricpct@m2_t8@id_exact\endcsname{59.50}
\expandafter\def\csname ledger@metric@m2_t8@id_flex\endcsname{0.6787}
\expandafter\def\csname ledger@metricpct@m2_t8@id_flex\endcsname{67.87}
\expandafter\def\csname ledger@metric@m2_t8@ood_exact\endcsname{0.4198}
\expandafter\def\csname ledger@metricpct@m2_t8@ood_exact\endcsname{41.98}
\expandafter\def\csname ledger@metric@m2_t8@ood_flex\endcsname{0.4843}
\expandafter\def\csname ledger@metricpct@m2_t8@ood_flex\endcsname{48.43}
\expandafter\def\csname ledger@metric@m2_t8@ood_fp_pk\endcsname{0.2373}
\expandafter\def\csname ledger@metricpct@m2_t8@ood_fp_pk\endcsname{23.73}
\expandafter\def\csname ledger@metric@m2_t8@ood_macro_exact\endcsname{0.4074}
\expandafter\def\csname ledger@metricpct@m2_t8@ood_macro_exact\endcsname{40.74}
\expandafter\def\csname ledger@metric@micro_loop@gena_exact\endcsname{0.1726}
\expandafter\def\csname ledger@metricpct@micro_loop@gena_exact\endcsname{17.26}
\expandafter\def\csname ledger@metric@micro_loop@genc_exact\endcsname{0.1868}
\expandafter\def\csname ledger@metricpct@micro_loop@genc_exact\endcsname{18.68}
\expandafter\def\csname ledger@metric@micro_loop@genf_exact\endcsname{0.1941}
\expandafter\def\csname ledger@metricpct@micro_loop@genf_exact\endcsname{19.41}
\expandafter\def\csname ledger@metric@micro_loop@id_exact\endcsname{0.6997}
\expandafter\def\csname ledger@metricpct@micro_loop@id_exact\endcsname{69.97}
\expandafter\def\csname ledger@metric@micro_loop@id_flex\endcsname{0.7476}
\expandafter\def\csname ledger@metricpct@micro_loop@id_flex\endcsname{74.76}
\expandafter\def\csname ledger@metric@micro_loop@ood_exact\endcsname{0.1780}
\expandafter\def\csname ledger@metricpct@micro_loop@ood_exact\endcsname{17.80}
\expandafter\def\csname ledger@metric@micro_loop@ood_flex\endcsname{0.2019}
\expandafter\def\csname ledger@metricpct@micro_loop@ood_flex\endcsname{20.19}
\expandafter\def\csname ledger@metric@micro_loop@ood_fp_pk\endcsname{0.0181}
\expandafter\def\csname ledger@metricpct@micro_loop@ood_fp_pk\endcsname{1.81}
\expandafter\def\csname ledger@metric@micro_loop@ood_macro_exact\endcsname{0.1845}
\expandafter\def\csname ledger@metricpct@micro_loop@ood_macro_exact\endcsname{18.45}
\expandafter\def\csname ledger@metric@mopd_v2@gena_exact\endcsname{0.3528}
\expandafter\def\csname ledger@metricpct@mopd_v2@gena_exact\endcsname{35.28}
\expandafter\def\csname ledger@metric@mopd_v2@genc_exact\endcsname{0.3335}
\expandafter\def\csname ledger@metricpct@mopd_v2@genc_exact\endcsname{33.35}
\expandafter\def\csname ledger@metric@mopd_v2@genf_exact\endcsname{0.2265}
\expandafter\def\csname ledger@metricpct@mopd_v2@genf_exact\endcsname{22.65}
\expandafter\def\csname ledger@metric@mopd_v2@id_exact\endcsname{0.6484}
\expandafter\def\csname ledger@metricpct@mopd_v2@id_exact\endcsname{64.84}
\expandafter\def\csname ledger@metric@mopd_v2@id_flex\endcsname{0.7273}
\expandafter\def\csname ledger@metricpct@mopd_v2@id_flex\endcsname{72.73}
\expandafter\def\csname ledger@metric@mopd_v2@ood_exact\endcsname{0.3361}
\expandafter\def\csname ledger@metricpct@mopd_v2@ood_exact\endcsname{33.61}
\expandafter\def\csname ledger@metric@mopd_v2@ood_flex\endcsname{0.3878}
\expandafter\def\csname ledger@metricpct@mopd_v2@ood_flex\endcsname{38.78}
\expandafter\def\csname ledger@metric@mopd_v2@ood_fp_pk\endcsname{0.0617}
\expandafter\def\csname ledger@metricpct@mopd_v2@ood_fp_pk\endcsname{6.17}
\expandafter\def\csname ledger@metric@mopd_v2@ood_macro_exact\endcsname{0.3043}
\expandafter\def\csname ledger@metricpct@mopd_v2@ood_macro_exact\endcsname{30.43}
\expandafter\def\csname ledger@metric@mopd_v2_t1@gena_exact\endcsname{0.3447}
\expandafter\def\csname ledger@metricpct@mopd_v2_t1@gena_exact\endcsname{34.47}
\expandafter\def\csname ledger@metric@mopd_v2_t1@genc_exact\endcsname{0.3043}
\expandafter\def\csname ledger@metricpct@mopd_v2_t1@genc_exact\endcsname{30.43}
\expandafter\def\csname ledger@metric@mopd_v2_t1@genf_exact\endcsname{0.2158}
\expandafter\def\csname ledger@metricpct@mopd_v2_t1@genf_exact\endcsname{21.58}
\expandafter\def\csname ledger@metric@mopd_v2_t1@id_exact\endcsname{0.6462}
\expandafter\def\csname ledger@metricpct@mopd_v2_t1@id_exact\endcsname{64.62}
\expandafter\def\csname ledger@metric@mopd_v2_t1@id_flex\endcsname{0.7236}
\expandafter\def\csname ledger@metricpct@mopd_v2_t1@id_flex\endcsname{72.36}
\expandafter\def\csname ledger@metric@mopd_v2_t1@ood_exact\endcsname{0.3228}
\expandafter\def\csname ledger@metricpct@mopd_v2_t1@ood_exact\endcsname{32.28}
\expandafter\def\csname ledger@metric@mopd_v2_t1@ood_flex\endcsname{0.3710}
\expandafter\def\csname ledger@metricpct@mopd_v2_t1@ood_flex\endcsname{37.10}
\expandafter\def\csname ledger@metric@mopd_v2_t1@ood_fp_pk\endcsname{0.1007}
\expandafter\def\csname ledger@metricpct@mopd_v2_t1@ood_fp_pk\endcsname{10.07}
\expandafter\def\csname ledger@metric@mopd_v2_t1@ood_macro_exact\endcsname{0.2883}
\expandafter\def\csname ledger@metricpct@mopd_v2_t1@ood_macro_exact\endcsname{28.83}
\expandafter\def\csname ledger@metric@mopd_v2_t4@gena_exact\endcsname{0.3512}
\expandafter\def\csname ledger@metricpct@mopd_v2_t4@gena_exact\endcsname{35.12}
\expandafter\def\csname ledger@metric@mopd_v2_t4@genc_exact\endcsname{0.3286}
\expandafter\def\csname ledger@metricpct@mopd_v2_t4@genc_exact\endcsname{32.86}
\expandafter\def\csname ledger@metric@mopd_v2_t4@genf_exact\endcsname{0.2250}
\expandafter\def\csname ledger@metricpct@mopd_v2_t4@genf_exact\endcsname{22.50}
\expandafter\def\csname ledger@metric@mopd_v2_t4@id_exact\endcsname{0.6485}
\expandafter\def\csname ledger@metricpct@mopd_v2_t4@id_exact\endcsname{64.85}
\expandafter\def\csname ledger@metric@mopd_v2_t4@id_flex\endcsname{0.7268}
\expandafter\def\csname ledger@metricpct@mopd_v2_t4@id_flex\endcsname{72.68}
\expandafter\def\csname ledger@metric@mopd_v2_t4@ood_exact\endcsname{0.3338}
\expandafter\def\csname ledger@metricpct@mopd_v2_t4@ood_exact\endcsname{33.38}
\expandafter\def\csname ledger@metric@mopd_v2_t4@ood_flex\endcsname{0.3848}
\expandafter\def\csname ledger@metricpct@mopd_v2_t4@ood_flex\endcsname{38.48}
\expandafter\def\csname ledger@metric@mopd_v2_t4@ood_fp_pk\endcsname{0.0759}
\expandafter\def\csname ledger@metricpct@mopd_v2_t4@ood_fp_pk\endcsname{7.59}
\expandafter\def\csname ledger@metric@mopd_v2_t4@ood_macro_exact\endcsname{0.3016}
\expandafter\def\csname ledger@metricpct@mopd_v2_t4@ood_macro_exact\endcsname{30.16}
\expandafter\def\csname ledger@metric@ofoldna@approx_ood_weighted_exact\endcsname{0.3896}
\expandafter\def\csname ledger@metricpct@ofoldna@approx_ood_weighted_exact\endcsname{38.96}
\expandafter\def\csname ledger@metric@ofoldna@gena_exact\endcsname{0.3937}
\expandafter\def\csname ledger@metricpct@ofoldna@gena_exact\endcsname{39.37}
\expandafter\def\csname ledger@metric@ofoldna@genc_exact\endcsname{0.3723}
\expandafter\def\csname ledger@metricpct@ofoldna@genc_exact\endcsname{37.23}
\expandafter\def\csname ledger@metric@ofoldna@genf_exact\endcsname{0.4035}
\expandafter\def\csname ledger@metricpct@ofoldna@genf_exact\endcsname{40.35}
\expandafter\def\csname ledger@metric@ofoldna@id_exact\endcsname{0.4813}
\expandafter\def\csname ledger@metricpct@ofoldna@id_exact\endcsname{48.13}
\expandafter\def\csname ledger@metric@ofoldna@ood_macro_exact\endcsname{0.3898}
\expandafter\def\csname ledger@metricpct@ofoldna@ood_macro_exact\endcsname{38.98}
\expandafter\def\csname ledger@metric@posthoc_search_t8@gena_exact\endcsname{0.4233}
\expandafter\def\csname ledger@metricpct@posthoc_search_t8@gena_exact\endcsname{42.33}
\expandafter\def\csname ledger@metric@posthoc_search_t8@genc_exact\endcsname{0.3971}
\expandafter\def\csname ledger@metricpct@posthoc_search_t8@genc_exact\endcsname{39.71}
\expandafter\def\csname ledger@metric@posthoc_search_t8@genf_exact\endcsname{0.2682}
\expandafter\def\csname ledger@metricpct@posthoc_search_t8@genf_exact\endcsname{26.82}
\expandafter\def\csname ledger@metric@posthoc_search_t8@id_exact\endcsname{0.6031}
\expandafter\def\csname ledger@metricpct@posthoc_search_t8@id_exact\endcsname{60.31}
\expandafter\def\csname ledger@metric@posthoc_search_t8@ood_exact\endcsname{0.4022}
\expandafter\def\csname ledger@metricpct@posthoc_search_t8@ood_exact\endcsname{40.22}
\expandafter\def\csname ledger@metric@posthoc_search_t8@ood_flex\endcsname{0.4528}
\expandafter\def\csname ledger@metricpct@posthoc_search_t8@ood_flex\endcsname{45.28}
\expandafter\def\csname ledger@metric@posthoc_search_t8@ood_fp_pk\endcsname{0.1279}
\expandafter\def\csname ledger@metricpct@posthoc_search_t8@ood_fp_pk\endcsname{12.79}
\expandafter\def\csname ledger@metric@posthoc_search_t8@ood_macro_exact\endcsname{0.3628}
\expandafter\def\csname ledger@metricpct@posthoc_search_t8@ood_macro_exact\endcsname{36.28}
\expandafter\def\csname ledger@metric@prior_sft_t1@gena_exact\endcsname{0.3425}
\expandafter\def\csname ledger@metricpct@prior_sft_t1@gena_exact\endcsname{34.25}
\expandafter\def\csname ledger@metric@prior_sft_t1@genc_exact\endcsname{0.3168}
\expandafter\def\csname ledger@metricpct@prior_sft_t1@genc_exact\endcsname{31.68}
\expandafter\def\csname ledger@metric@prior_sft_t1@genf_exact\endcsname{0.2208}
\expandafter\def\csname ledger@metricpct@prior_sft_t1@genf_exact\endcsname{22.08}
\expandafter\def\csname ledger@metric@prior_sft_t1@id_exact\endcsname{0.6180}
\expandafter\def\csname ledger@metricpct@prior_sft_t1@id_exact\endcsname{61.80}
\expandafter\def\csname ledger@metric@prior_sft_t1@id_flex\endcsname{0.6914}
\expandafter\def\csname ledger@metricpct@prior_sft_t1@id_flex\endcsname{69.14}
\expandafter\def\csname ledger@metric@prior_sft_t1@ood_exact\endcsname{0.3248}
\expandafter\def\csname ledger@metricpct@prior_sft_t1@ood_exact\endcsname{32.48}
\expandafter\def\csname ledger@metric@prior_sft_t1@ood_flex\endcsname{0.3793}
\expandafter\def\csname ledger@metricpct@prior_sft_t1@ood_flex\endcsname{37.93}
\expandafter\def\csname ledger@metric@prior_sft_t1@ood_fp_pk\endcsname{0.1775}
\expandafter\def\csname ledger@metricpct@prior_sft_t1@ood_fp_pk\endcsname{17.75}
\expandafter\def\csname ledger@metric@prior_sft_t1@ood_macro_exact\endcsname{0.2934}
\expandafter\def\csname ledger@metricpct@prior_sft_t1@ood_macro_exact\endcsname{29.34}
\expandafter\def\csname ledger@metric@prior_sft_t4@gena_exact\endcsname{0.3093}
\expandafter\def\csname ledger@metricpct@prior_sft_t4@gena_exact\endcsname{30.93}
\expandafter\def\csname ledger@metric@prior_sft_t4@genc_exact\endcsname{0.2917}
\expandafter\def\csname ledger@metricpct@prior_sft_t4@genc_exact\endcsname{29.17}
\expandafter\def\csname ledger@metric@prior_sft_t4@genf_exact\endcsname{0.2120}
\expandafter\def\csname ledger@metricpct@prior_sft_t4@genf_exact\endcsname{21.20}
\expandafter\def\csname ledger@metric@prior_sft_t4@id_exact\endcsname{0.5744}
\expandafter\def\csname ledger@metricpct@prior_sft_t4@id_exact\endcsname{57.44}
\expandafter\def\csname ledger@metric@prior_sft_t4@id_flex\endcsname{0.6142}
\expandafter\def\csname ledger@metricpct@prior_sft_t4@id_flex\endcsname{61.42}
\expandafter\def\csname ledger@metric@prior_sft_t4@ood_exact\endcsname{0.2958}
\expandafter\def\csname ledger@metricpct@prior_sft_t4@ood_exact\endcsname{29.58}
\expandafter\def\csname ledger@metric@prior_sft_t4@ood_flex\endcsname{0.3347}
\expandafter\def\csname ledger@metricpct@prior_sft_t4@ood_flex\endcsname{33.47}
\expandafter\def\csname ledger@metric@prior_sft_t4@ood_fp_pk\endcsname{0.0100}
\expandafter\def\csname ledger@metricpct@prior_sft_t4@ood_fp_pk\endcsname{1.00}
\expandafter\def\csname ledger@metric@prior_sft_t4@ood_macro_exact\endcsname{0.2710}
\expandafter\def\csname ledger@metricpct@prior_sft_t4@ood_macro_exact\endcsname{27.10}
\expandafter\def\csname ledger@metric@riboloop_bprna_zero_shot@gena_exact\endcsname{0.4235}
\expandafter\def\csname ledger@metricpct@riboloop_bprna_zero_shot@gena_exact\endcsname{42.35}
\expandafter\def\csname ledger@metric@riboloop_bprna_zero_shot@genc_exact\endcsname{0.3954}
\expandafter\def\csname ledger@metricpct@riboloop_bprna_zero_shot@genc_exact\endcsname{39.54}
\expandafter\def\csname ledger@metric@riboloop_bprna_zero_shot@genf_exact\endcsname{0.2499}
\expandafter\def\csname ledger@metricpct@riboloop_bprna_zero_shot@genf_exact\endcsname{24.99}
\expandafter\def\csname ledger@metric@riboloop_bprna_zero_shot@id_exact\endcsname{0.4958}
\expandafter\def\csname ledger@metricpct@riboloop_bprna_zero_shot@id_exact\endcsname{49.58}
\expandafter\def\csname ledger@metric@riboloop_bprna_zero_shot@id_flex\endcsname{0.5681}
\expandafter\def\csname ledger@metricpct@riboloop_bprna_zero_shot@id_flex\endcsname{56.81}
\expandafter\def\csname ledger@metric@riboloop_bprna_zero_shot@ood_exact\endcsname{0.4002}
\expandafter\def\csname ledger@metricpct@riboloop_bprna_zero_shot@ood_exact\endcsname{40.02}
\expandafter\def\csname ledger@metric@riboloop_bprna_zero_shot@ood_flex\endcsname{0.4559}
\expandafter\def\csname ledger@metricpct@riboloop_bprna_zero_shot@ood_flex\endcsname{45.59}
\expandafter\def\csname ledger@metric@riboloop_bprna_zero_shot@ood_fp_pk\endcsname{0.7130}
\expandafter\def\csname ledger@metricpct@riboloop_bprna_zero_shot@ood_fp_pk\endcsname{71.30}
\expandafter\def\csname ledger@metric@riboloop_bprna_zero_shot@ood_macro_exact\endcsname{0.3562}
\expandafter\def\csname ledger@metricpct@riboloop_bprna_zero_shot@ood_macro_exact\endcsname{35.62}
\expandafter\def\csname ledger@metric@riboloop_sel_t1@gena_exact\endcsname{0.4193}
\expandafter\def\csname ledger@metricpct@riboloop_sel_t1@gena_exact\endcsname{41.93}
\expandafter\def\csname ledger@metric@riboloop_sel_t1@genc_exact\endcsname{0.3950}
\expandafter\def\csname ledger@metricpct@riboloop_sel_t1@genc_exact\endcsname{39.50}
\expandafter\def\csname ledger@metric@riboloop_sel_t1@genf_exact\endcsname{0.2617}
\expandafter\def\csname ledger@metricpct@riboloop_sel_t1@genf_exact\endcsname{26.17}
\expandafter\def\csname ledger@metric@riboloop_sel_t1@id_exact\endcsname{0.6080}
\expandafter\def\csname ledger@metricpct@riboloop_sel_t1@id_exact\endcsname{60.80}
\expandafter\def\csname ledger@metric@riboloop_sel_t1@id_flex\endcsname{0.6870}
\expandafter\def\csname ledger@metricpct@riboloop_sel_t1@id_flex\endcsname{68.70}
\expandafter\def\csname ledger@metric@riboloop_sel_t1@ood_exact\endcsname{0.3985}
\expandafter\def\csname ledger@metricpct@riboloop_sel_t1@ood_exact\endcsname{39.85}
\expandafter\def\csname ledger@metric@riboloop_sel_t1@ood_flex\endcsname{0.4500}
\expandafter\def\csname ledger@metricpct@riboloop_sel_t1@ood_flex\endcsname{45.00}
\expandafter\def\csname ledger@metric@riboloop_sel_t1@ood_fp_pk\endcsname{0.1441}
\expandafter\def\csname ledger@metricpct@riboloop_sel_t1@ood_fp_pk\endcsname{14.41}
\expandafter\def\csname ledger@metric@riboloop_sel_t1@ood_macro_exact\endcsname{0.3587}
\expandafter\def\csname ledger@metricpct@riboloop_sel_t1@ood_macro_exact\endcsname{35.87}
\expandafter\def\csname ledger@metric@riboloop_sel_t4@gena_exact\endcsname{0.4216}
\expandafter\def\csname ledger@metricpct@riboloop_sel_t4@gena_exact\endcsname{42.16}
\expandafter\def\csname ledger@metric@riboloop_sel_t4@genc_exact\endcsname{0.4025}
\expandafter\def\csname ledger@metricpct@riboloop_sel_t4@genc_exact\endcsname{40.25}
\expandafter\def\csname ledger@metric@riboloop_sel_t4@genf_exact\endcsname{0.2757}
\expandafter\def\csname ledger@metricpct@riboloop_sel_t4@genf_exact\endcsname{27.57}
\expandafter\def\csname ledger@metric@riboloop_sel_t4@id_exact\endcsname{0.6113}
\expandafter\def\csname ledger@metricpct@riboloop_sel_t4@id_exact\endcsname{61.13}
\expandafter\def\csname ledger@metric@riboloop_sel_t4@id_flex\endcsname{0.6915}
\expandafter\def\csname ledger@metricpct@riboloop_sel_t4@id_flex\endcsname{69.15}
\expandafter\def\csname ledger@metric@riboloop_sel_t4@ood_exact\endcsname{0.4031}
\expandafter\def\csname ledger@metricpct@riboloop_sel_t4@ood_exact\endcsname{40.31}
\expandafter\def\csname ledger@metric@riboloop_sel_t4@ood_flex\endcsname{0.4568}
\expandafter\def\csname ledger@metricpct@riboloop_sel_t4@ood_flex\endcsname{45.68}
\expandafter\def\csname ledger@metric@riboloop_sel_t4@ood_fp_pk\endcsname{0.1315}
\expandafter\def\csname ledger@metricpct@riboloop_sel_t4@ood_fp_pk\endcsname{13.15}
\expandafter\def\csname ledger@metric@riboloop_sel_t4@ood_macro_exact\endcsname{0.3666}
\expandafter\def\csname ledger@metricpct@riboloop_sel_t4@ood_macro_exact\endcsname{36.66}
\expandafter\def\csname ledger@metric@riboloop_sel_t8@gena_exact\endcsname{0.4221}
\expandafter\def\csname ledger@metricpct@riboloop_sel_t8@gena_exact\endcsname{42.21}
\expandafter\def\csname ledger@metric@riboloop_sel_t8@genc_exact\endcsname{0.4036}
\expandafter\def\csname ledger@metricpct@riboloop_sel_t8@genc_exact\endcsname{40.36}
\expandafter\def\csname ledger@metric@riboloop_sel_t8@genf_exact\endcsname{0.2791}
\expandafter\def\csname ledger@metricpct@riboloop_sel_t8@genf_exact\endcsname{27.91}
\expandafter\def\csname ledger@metric@riboloop_sel_t8@id_exact\endcsname{0.6110}
\expandafter\def\csname ledger@metricpct@riboloop_sel_t8@id_exact\endcsname{61.10}
\expandafter\def\csname ledger@metric@riboloop_sel_t8@id_flex\endcsname{0.6916}
\expandafter\def\csname ledger@metricpct@riboloop_sel_t8@id_flex\endcsname{69.16}
\expandafter\def\csname ledger@metric@riboloop_sel_t8@ood_exact\endcsname{0.4040}
\expandafter\def\csname ledger@metricpct@riboloop_sel_t8@ood_exact\endcsname{40.40}
\expandafter\def\csname ledger@metric@riboloop_sel_t8@ood_flex\endcsname{0.4583}
\expandafter\def\csname ledger@metricpct@riboloop_sel_t8@ood_flex\endcsname{45.83}
\expandafter\def\csname ledger@metric@riboloop_sel_t8@ood_fp_pk\endcsname{0.1224}
\expandafter\def\csname ledger@metricpct@riboloop_sel_t8@ood_fp_pk\endcsname{12.24}
\expandafter\def\csname ledger@metric@riboloop_sel_t8@ood_macro_exact\endcsname{0.3683}
\expandafter\def\csname ledger@metricpct@riboloop_sel_t8@ood_macro_exact\endcsname{36.83}
\expandafter\def\csname ledger@metric@rinalmo_giga@approx_ood_weighted_exact\endcsname{0.2282}
\expandafter\def\csname ledger@metricpct@rinalmo_giga@approx_ood_weighted_exact\endcsname{22.82}
\expandafter\def\csname ledger@metric@rinalmo_giga@gena_exact\endcsname{0.2509}
\expandafter\def\csname ledger@metricpct@rinalmo_giga@gena_exact\endcsname{25.09}
\expandafter\def\csname ledger@metric@rinalmo_giga@genc_exact\endcsname{0.1651}
\expandafter\def\csname ledger@metricpct@rinalmo_giga@genc_exact\endcsname{16.51}
\expandafter\def\csname ledger@metric@rinalmo_giga@genf_exact\endcsname{0.2260}
\expandafter\def\csname ledger@metricpct@rinalmo_giga@genf_exact\endcsname{22.60}
\expandafter\def\csname ledger@metric@rinalmo_giga@id_exact\endcsname{0.7579}
\expandafter\def\csname ledger@metricpct@rinalmo_giga@id_exact\endcsname{75.79}
\expandafter\def\csname ledger@metric@rinalmo_giga@ood_macro_exact\endcsname{0.2140}
\expandafter\def\csname ledger@metricpct@rinalmo_giga@ood_macro_exact\endcsname{21.40}
\expandafter\def\csname ledger@metric@rinalmo_mega@id_exact\endcsname{0.7122}
\expandafter\def\csname ledger@metricpct@rinalmo_mega@id_exact\endcsname{71.22}
\expandafter\def\csname ledger@metric@rinalmo_mega@ood_macro_exact\endcsname{0.1697}
\expandafter\def\csname ledger@metricpct@rinalmo_mega@ood_macro_exact\endcsname{16.97}
\expandafter\def\csname ledger@metric@rinalmo_micro@id_exact\endcsname{0.6222}
\expandafter\def\csname ledger@metricpct@rinalmo_micro@id_exact\endcsname{62.22}
\expandafter\def\csname ledger@metric@rinalmo_micro@ood_macro_exact\endcsname{0.1460}
\expandafter\def\csname ledger@metricpct@rinalmo_micro@ood_macro_exact\endcsname{14.60}
\expandafter\def\csname ledger@metric@rnafold@approx_ood_weighted_exact\endcsname{0.2856}
\expandafter\def\csname ledger@metricpct@rnafold@approx_ood_weighted_exact\endcsname{28.56}
\expandafter\def\csname ledger@metric@rnafold@gena_exact\endcsname{0.2802}
\expandafter\def\csname ledger@metricpct@rnafold@gena_exact\endcsname{28.02}
\expandafter\def\csname ledger@metric@rnafold@genc_exact\endcsname{0.3011}
\expandafter\def\csname ledger@metricpct@rnafold@genc_exact\endcsname{30.11}
\expandafter\def\csname ledger@metric@rnafold@genf_exact\endcsname{0.2846}
\expandafter\def\csname ledger@metricpct@rnafold@genf_exact\endcsname{28.46}
\expandafter\def\csname ledger@metric@rnafold@id_exact\endcsname{0.3013}
\expandafter\def\csname ledger@metricpct@rnafold@id_exact\endcsname{30.13}
\expandafter\def\csname ledger@metric@rnafold@ood_macro_exact\endcsname{0.2886}
\expandafter\def\csname ledger@metricpct@rnafold@ood_macro_exact\endcsname{28.86}
\expandafter\def\csname ledger@metric@sft_overtrained@gena_exact\endcsname{0.3515}
\expandafter\def\csname ledger@metricpct@sft_overtrained@gena_exact\endcsname{35.15}
\expandafter\def\csname ledger@metric@sft_overtrained@genc_exact\endcsname{0.2682}
\expandafter\def\csname ledger@metricpct@sft_overtrained@genc_exact\endcsname{26.82}
\expandafter\def\csname ledger@metric@sft_overtrained@genf_exact\endcsname{0.2226}
\expandafter\def\csname ledger@metricpct@sft_overtrained@genf_exact\endcsname{22.26}
\expandafter\def\csname ledger@metric@sft_overtrained@id_exact\endcsname{0.6526}
\expandafter\def\csname ledger@metricpct@sft_overtrained@id_exact\endcsname{65.26}
\expandafter\def\csname ledger@metric@sft_overtrained@id_flex\endcsname{0.7249}
\expandafter\def\csname ledger@metricpct@sft_overtrained@id_flex\endcsname{72.49}
\expandafter\def\csname ledger@metric@sft_overtrained@ood_exact\endcsname{0.3194}
\expandafter\def\csname ledger@metricpct@sft_overtrained@ood_exact\endcsname{31.94}
\expandafter\def\csname ledger@metric@sft_overtrained@ood_flex\endcsname{0.3784}
\expandafter\def\csname ledger@metricpct@sft_overtrained@ood_flex\endcsname{37.84}
\expandafter\def\csname ledger@metric@sft_overtrained@ood_fp_pk\endcsname{0.0675}
\expandafter\def\csname ledger@metricpct@sft_overtrained@ood_fp_pk\endcsname{6.75}
\expandafter\def\csname ledger@metric@sft_overtrained@ood_macro_exact\endcsname{0.2808}
\expandafter\def\csname ledger@metricpct@sft_overtrained@ood_macro_exact\endcsname{28.08}
\expandafter\def\csname ledger@metric@sft_overtrained_mopd@gena_exact\endcsname{0.3632}
\expandafter\def\csname ledger@metricpct@sft_overtrained_mopd@gena_exact\endcsname{36.32}
\expandafter\def\csname ledger@metric@sft_overtrained_mopd@genc_exact\endcsname{0.2616}
\expandafter\def\csname ledger@metricpct@sft_overtrained_mopd@genc_exact\endcsname{26.16}
\expandafter\def\csname ledger@metric@sft_overtrained_mopd@genf_exact\endcsname{0.2013}
\expandafter\def\csname ledger@metricpct@sft_overtrained_mopd@genf_exact\endcsname{20.13}
\expandafter\def\csname ledger@metric@sft_overtrained_mopd@id_exact\endcsname{0.6527}
\expandafter\def\csname ledger@metricpct@sft_overtrained_mopd@id_exact\endcsname{65.27}
\expandafter\def\csname ledger@metric@sft_overtrained_mopd@id_flex\endcsname{0.7362}
\expandafter\def\csname ledger@metricpct@sft_overtrained_mopd@id_flex\endcsname{73.62}
\expandafter\def\csname ledger@metric@sft_overtrained_mopd@ood_exact\endcsname{0.3236}
\expandafter\def\csname ledger@metricpct@sft_overtrained_mopd@ood_exact\endcsname{32.36}
\expandafter\def\csname ledger@metric@sft_overtrained_mopd@ood_flex\endcsname{0.3856}
\expandafter\def\csname ledger@metricpct@sft_overtrained_mopd@ood_flex\endcsname{38.56}
\expandafter\def\csname ledger@metric@sft_overtrained_mopd@ood_fp_pk\endcsname{0.1036}
\expandafter\def\csname ledger@metricpct@sft_overtrained_mopd@ood_fp_pk\endcsname{10.36}
\expandafter\def\csname ledger@metric@sft_overtrained_mopd@ood_macro_exact\endcsname{0.2754}
\expandafter\def\csname ledger@metricpct@sft_overtrained_mopd@ood_macro_exact\endcsname{27.54}
\expandafter\def\csname ledger@metric@sft_overtrained_mopd_t1@gena_exact\endcsname{0.3615}
\expandafter\def\csname ledger@metricpct@sft_overtrained_mopd_t1@gena_exact\endcsname{36.15}
\expandafter\def\csname ledger@metric@sft_overtrained_mopd_t1@genc_exact\endcsname{0.2553}
\expandafter\def\csname ledger@metricpct@sft_overtrained_mopd_t1@genc_exact\endcsname{25.53}
\expandafter\def\csname ledger@metric@sft_overtrained_mopd_t1@genf_exact\endcsname{0.1957}
\expandafter\def\csname ledger@metricpct@sft_overtrained_mopd_t1@genf_exact\endcsname{19.57}
\expandafter\def\csname ledger@metric@sft_overtrained_mopd_t1@id_exact\endcsname{0.6534}
\expandafter\def\csname ledger@metricpct@sft_overtrained_mopd_t1@id_exact\endcsname{65.34}
\expandafter\def\csname ledger@metric@sft_overtrained_mopd_t1@id_flex\endcsname{0.7364}
\expandafter\def\csname ledger@metricpct@sft_overtrained_mopd_t1@id_flex\endcsname{73.64}
\expandafter\def\csname ledger@metric@sft_overtrained_mopd_t1@ood_exact\endcsname{0.3205}
\expandafter\def\csname ledger@metricpct@sft_overtrained_mopd_t1@ood_exact\endcsname{32.05}
\expandafter\def\csname ledger@metric@sft_overtrained_mopd_t1@ood_flex\endcsname{0.3827}
\expandafter\def\csname ledger@metricpct@sft_overtrained_mopd_t1@ood_flex\endcsname{38.27}
\expandafter\def\csname ledger@metric@sft_overtrained_mopd_t1@ood_fp_pk\endcsname{0.1113}
\expandafter\def\csname ledger@metricpct@sft_overtrained_mopd_t1@ood_fp_pk\endcsname{11.13}
\expandafter\def\csname ledger@metric@sft_overtrained_mopd_t1@ood_macro_exact\endcsname{0.2708}
\expandafter\def\csname ledger@metricpct@sft_overtrained_mopd_t1@ood_macro_exact\endcsname{27.08}
\expandafter\def\csname ledger@metric@sft_overtrained_mopd_t4@gena_exact\endcsname{0.3629}
\expandafter\def\csname ledger@metricpct@sft_overtrained_mopd_t4@gena_exact\endcsname{36.29}
\expandafter\def\csname ledger@metric@sft_overtrained_mopd_t4@genc_exact\endcsname{0.2607}
\expandafter\def\csname ledger@metricpct@sft_overtrained_mopd_t4@genc_exact\endcsname{26.07}
\expandafter\def\csname ledger@metric@sft_overtrained_mopd_t4@genf_exact\endcsname{0.2002}
\expandafter\def\csname ledger@metricpct@sft_overtrained_mopd_t4@genf_exact\endcsname{20.02}
\expandafter\def\csname ledger@metric@sft_overtrained_mopd_t4@id_exact\endcsname{0.6528}
\expandafter\def\csname ledger@metricpct@sft_overtrained_mopd_t4@id_exact\endcsname{65.28}
\expandafter\def\csname ledger@metric@sft_overtrained_mopd_t4@id_flex\endcsname{0.7362}
\expandafter\def\csname ledger@metricpct@sft_overtrained_mopd_t4@id_flex\endcsname{73.62}
\expandafter\def\csname ledger@metric@sft_overtrained_mopd_t4@ood_exact\endcsname{0.3231}
\expandafter\def\csname ledger@metricpct@sft_overtrained_mopd_t4@ood_exact\endcsname{32.31}
\expandafter\def\csname ledger@metric@sft_overtrained_mopd_t4@ood_flex\endcsname{0.3852}
\expandafter\def\csname ledger@metricpct@sft_overtrained_mopd_t4@ood_flex\endcsname{38.52}
\expandafter\def\csname ledger@metric@sft_overtrained_mopd_t4@ood_fp_pk\endcsname{0.1069}
\expandafter\def\csname ledger@metricpct@sft_overtrained_mopd_t4@ood_fp_pk\endcsname{10.69}
\expandafter\def\csname ledger@metric@sft_overtrained_mopd_t4@ood_macro_exact\endcsname{0.2746}
\expandafter\def\csname ledger@metricpct@sft_overtrained_mopd_t4@ood_macro_exact\endcsname{27.46}
\expandafter\def\csname ledger@metric@sft_overtrained_t1@gena_exact\endcsname{0.3470}
\expandafter\def\csname ledger@metricpct@sft_overtrained_t1@gena_exact\endcsname{34.70}
\expandafter\def\csname ledger@metric@sft_overtrained_t1@genc_exact\endcsname{0.2497}
\expandafter\def\csname ledger@metricpct@sft_overtrained_t1@genc_exact\endcsname{24.97}
\expandafter\def\csname ledger@metric@sft_overtrained_t1@genf_exact\endcsname{0.2109}
\expandafter\def\csname ledger@metricpct@sft_overtrained_t1@genf_exact\endcsname{21.09}
\expandafter\def\csname ledger@metric@sft_overtrained_t1@id_exact\endcsname{0.6528}
\expandafter\def\csname ledger@metricpct@sft_overtrained_t1@id_exact\endcsname{65.28}
\expandafter\def\csname ledger@metric@sft_overtrained_t1@id_flex\endcsname{0.7244}
\expandafter\def\csname ledger@metricpct@sft_overtrained_t1@id_flex\endcsname{72.44}
\expandafter\def\csname ledger@metric@sft_overtrained_t1@ood_exact\endcsname{0.3110}
\expandafter\def\csname ledger@metricpct@sft_overtrained_t1@ood_exact\endcsname{31.10}
\expandafter\def\csname ledger@metric@sft_overtrained_t1@ood_flex\endcsname{0.3711}
\expandafter\def\csname ledger@metricpct@sft_overtrained_t1@ood_flex\endcsname{37.11}
\expandafter\def\csname ledger@metric@sft_overtrained_t1@ood_fp_pk\endcsname{0.1153}
\expandafter\def\csname ledger@metricpct@sft_overtrained_t1@ood_fp_pk\endcsname{11.53}
\expandafter\def\csname ledger@metric@sft_overtrained_t1@ood_macro_exact\endcsname{0.2692}
\expandafter\def\csname ledger@metricpct@sft_overtrained_t1@ood_macro_exact\endcsname{26.92}
\expandafter\def\csname ledger@metric@sft_overtrained_t4@gena_exact\endcsname{0.3500}
\expandafter\def\csname ledger@metricpct@sft_overtrained_t4@gena_exact\endcsname{35.00}
\expandafter\def\csname ledger@metric@sft_overtrained_t4@genc_exact\endcsname{0.2643}
\expandafter\def\csname ledger@metricpct@sft_overtrained_t4@genc_exact\endcsname{26.43}
\expandafter\def\csname ledger@metric@sft_overtrained_t4@genf_exact\endcsname{0.2204}
\expandafter\def\csname ledger@metricpct@sft_overtrained_t4@genf_exact\endcsname{22.04}
\expandafter\def\csname ledger@metric@sft_overtrained_t4@id_exact\endcsname{0.6528}
\expandafter\def\csname ledger@metricpct@sft_overtrained_t4@id_exact\endcsname{65.28}
\expandafter\def\csname ledger@metric@sft_overtrained_t4@id_flex\endcsname{0.7246}
\expandafter\def\csname ledger@metricpct@sft_overtrained_t4@id_flex\endcsname{72.46}
\expandafter\def\csname ledger@metric@sft_overtrained_t4@ood_exact\endcsname{0.3173}
\expandafter\def\csname ledger@metricpct@sft_overtrained_t4@ood_exact\endcsname{31.73}
\expandafter\def\csname ledger@metric@sft_overtrained_t4@ood_flex\endcsname{0.3762}
\expandafter\def\csname ledger@metricpct@sft_overtrained_t4@ood_flex\endcsname{37.62}
\expandafter\def\csname ledger@metric@sft_overtrained_t4@ood_fp_pk\endcsname{0.0763}
\expandafter\def\csname ledger@metricpct@sft_overtrained_t4@ood_fp_pk\endcsname{7.63}
\expandafter\def\csname ledger@metric@sft_overtrained_t4@ood_macro_exact\endcsname{0.2783}
\expandafter\def\csname ledger@metricpct@sft_overtrained_t4@ood_macro_exact\endcsname{27.83}
\expandafter\def\csname ledger@metric@spot_rna@approx_ood_weighted_exact\endcsname{0.3362}
\expandafter\def\csname ledger@metricpct@spot_rna@approx_ood_weighted_exact\endcsname{33.62}
\expandafter\def\csname ledger@metric@spot_rna@gena_exact\endcsname{0.3477}
\expandafter\def\csname ledger@metricpct@spot_rna@gena_exact\endcsname{34.77}
\expandafter\def\csname ledger@metric@spot_rna@genc_exact\endcsname{0.3378}
\expandafter\def\csname ledger@metricpct@spot_rna@genc_exact\endcsname{33.78}
\expandafter\def\csname ledger@metric@spot_rna@genf_exact\endcsname{0.2524}
\expandafter\def\csname ledger@metricpct@spot_rna@genf_exact\endcsname{25.24}
\expandafter\def\csname ledger@metric@spot_rna@id_exact\endcsname{0.3761}
\expandafter\def\csname ledger@metricpct@spot_rna@id_exact\endcsname{37.61}
\expandafter\def\csname ledger@metric@spot_rna@ood_macro_exact\endcsname{0.3126}
\expandafter\def\csname ledger@metricpct@spot_rna@ood_macro_exact\endcsname{31.26}
\expandafter\def\csname ledger@metric@stage_a_t1@gena_exact\endcsname{0.4132}
\expandafter\def\csname ledger@metricpct@stage_a_t1@gena_exact\endcsname{41.32}
\expandafter\def\csname ledger@metric@stage_a_t1@genc_exact\endcsname{0.4017}
\expandafter\def\csname ledger@metricpct@stage_a_t1@genc_exact\endcsname{40.17}
\expandafter\def\csname ledger@metric@stage_a_t1@genf_exact\endcsname{0.2497}
\expandafter\def\csname ledger@metricpct@stage_a_t1@genf_exact\endcsname{24.97}
\expandafter\def\csname ledger@metric@stage_a_t1@id_exact\endcsname{0.5990}
\expandafter\def\csname ledger@metricpct@stage_a_t1@id_exact\endcsname{59.90}
\expandafter\def\csname ledger@metric@stage_a_t1@id_flex\endcsname{0.6736}
\expandafter\def\csname ledger@metricpct@stage_a_t1@id_flex\endcsname{67.36}
\expandafter\def\csname ledger@metric@stage_a_t1@ood_exact\endcsname{0.3948}
\expandafter\def\csname ledger@metricpct@stage_a_t1@ood_exact\endcsname{39.48}
\expandafter\def\csname ledger@metric@stage_a_t1@ood_flex\endcsname{0.4477}
\expandafter\def\csname ledger@metricpct@stage_a_t1@ood_flex\endcsname{44.77}
\expandafter\def\csname ledger@metric@stage_a_t1@ood_fp_pk\endcsname{0.1533}
\expandafter\def\csname ledger@metricpct@stage_a_t1@ood_fp_pk\endcsname{15.33}
\expandafter\def\csname ledger@metric@stage_a_t1@ood_macro_exact\endcsname{0.3548}
\expandafter\def\csname ledger@metricpct@stage_a_t1@ood_macro_exact\endcsname{35.48}
\expandafter\def\csname ledger@metric@stage_a_t4@gena_exact\endcsname{0.3886}
\expandafter\def\csname ledger@metricpct@stage_a_t4@gena_exact\endcsname{38.86}
\expandafter\def\csname ledger@metric@stage_a_t4@genc_exact\endcsname{0.3897}
\expandafter\def\csname ledger@metricpct@stage_a_t4@genc_exact\endcsname{38.97}
\expandafter\def\csname ledger@metric@stage_a_t4@genf_exact\endcsname{0.2512}
\expandafter\def\csname ledger@metricpct@stage_a_t4@genf_exact\endcsname{25.12}
\expandafter\def\csname ledger@metric@stage_a_t4@id_exact\endcsname{0.5707}
\expandafter\def\csname ledger@metricpct@stage_a_t4@id_exact\endcsname{57.07}
\expandafter\def\csname ledger@metric@stage_a_t4@id_flex\endcsname{0.6212}
\expandafter\def\csname ledger@metricpct@stage_a_t4@id_flex\endcsname{62.12}
\expandafter\def\csname ledger@metric@stage_a_t4@ood_exact\endcsname{0.3757}
\expandafter\def\csname ledger@metricpct@stage_a_t4@ood_exact\endcsname{37.57}
\expandafter\def\csname ledger@metric@stage_a_t4@ood_flex\endcsname{0.4162}
\expandafter\def\csname ledger@metricpct@stage_a_t4@ood_flex\endcsname{41.62}
\expandafter\def\csname ledger@metric@stage_a_t4@ood_fp_pk\endcsname{0.0092}
\expandafter\def\csname ledger@metricpct@stage_a_t4@ood_fp_pk\endcsname{0.92}
\expandafter\def\csname ledger@metric@stage_a_t4@ood_macro_exact\endcsname{0.3432}
\expandafter\def\csname ledger@metricpct@stage_a_t4@ood_macro_exact\endcsname{34.32}
\expandafter\def\csname ledger@metric@stage_a_t8@gena_exact\endcsname{0.3882}
\expandafter\def\csname ledger@metricpct@stage_a_t8@gena_exact\endcsname{38.82}
\expandafter\def\csname ledger@metric@stage_a_t8@genc_exact\endcsname{0.3888}
\expandafter\def\csname ledger@metricpct@stage_a_t8@genc_exact\endcsname{38.88}
\expandafter\def\csname ledger@metric@stage_a_t8@genf_exact\endcsname{0.2506}
\expandafter\def\csname ledger@metricpct@stage_a_t8@genf_exact\endcsname{25.06}
\expandafter\def\csname ledger@metric@stage_a_t8@id_exact\endcsname{0.5703}
\expandafter\def\csname ledger@metricpct@stage_a_t8@id_exact\endcsname{57.03}
\expandafter\def\csname ledger@metric@stage_a_t8@id_flex\endcsname{0.6205}
\expandafter\def\csname ledger@metricpct@stage_a_t8@id_flex\endcsname{62.05}
\expandafter\def\csname ledger@metric@stage_a_t8@ood_exact\endcsname{0.3751}
\expandafter\def\csname ledger@metricpct@stage_a_t8@ood_exact\endcsname{37.51}
\expandafter\def\csname ledger@metric@stage_a_t8@ood_flex\endcsname{0.4154}
\expandafter\def\csname ledger@metricpct@stage_a_t8@ood_flex\endcsname{41.54}
\expandafter\def\csname ledger@metric@stage_a_t8@ood_fp_pk\endcsname{0.0088}
\expandafter\def\csname ledger@metricpct@stage_a_t8@ood_fp_pk\endcsname{0.88}
\expandafter\def\csname ledger@metric@stage_a_t8@ood_macro_exact\endcsname{0.3425}
\expandafter\def\csname ledger@metricpct@stage_a_t8@ood_macro_exact\endcsname{34.25}
\expandafter\def\csname ledger@metric@structrfm@approx_ood_weighted_exact\endcsname{0.3487}
\expandafter\def\csname ledger@metricpct@structrfm@approx_ood_weighted_exact\endcsname{34.87}
\expandafter\def\csname ledger@metric@structrfm@gena_exact\endcsname{0.3781}
\expandafter\def\csname ledger@metricpct@structrfm@gena_exact\endcsname{37.81}
\expandafter\def\csname ledger@metric@structrfm@genc_exact\endcsname{0.3033}
\expandafter\def\csname ledger@metricpct@structrfm@genc_exact\endcsname{30.33}
\expandafter\def\csname ledger@metric@structrfm@genf_exact\endcsname{0.2557}
\expandafter\def\csname ledger@metricpct@structrfm@genf_exact\endcsname{25.57}
\expandafter\def\csname ledger@metric@structrfm@id_exact\endcsname{0.4236}
\expandafter\def\csname ledger@metricpct@structrfm@id_exact\endcsname{42.36}
\expandafter\def\csname ledger@metric@structrfm@ood_macro_exact\endcsname{0.3124}
\expandafter\def\csname ledger@metricpct@structrfm@ood_macro_exact\endcsname{31.24}
\expandafter\def\csname ledger@metric@vizsla_3seed_std@gena_exact\endcsname{0.0025}
\expandafter\def\csname ledger@metricpct@vizsla_3seed_std@gena_exact\endcsname{0.25}
\expandafter\def\csname ledger@metric@vizsla_3seed_std@genc_exact\endcsname{0.0154}
\expandafter\def\csname ledger@metricpct@vizsla_3seed_std@genc_exact\endcsname{1.54}
\expandafter\def\csname ledger@metric@vizsla_3seed_std@genf_exact\endcsname{0.0324}
\expandafter\def\csname ledger@metricpct@vizsla_3seed_std@genf_exact\endcsname{3.24}
\expandafter\def\csname ledger@metric@vizsla_3seed_std@id_exact\endcsname{0.0051}
\expandafter\def\csname ledger@metricpct@vizsla_3seed_std@id_exact\endcsname{0.51}
\expandafter\def\csname ledger@metric@vizsla_3seed_std@id_flex\endcsname{0.0050}
\expandafter\def\csname ledger@metricpct@vizsla_3seed_std@id_flex\endcsname{0.50}
\expandafter\def\csname ledger@metric@vizsla_3seed_std@ood_exact\endcsname{0.0066}
\expandafter\def\csname ledger@metricpct@vizsla_3seed_std@ood_exact\endcsname{0.66}
\expandafter\def\csname ledger@metric@vizsla_3seed_std@ood_flex\endcsname{0.0094}
\expandafter\def\csname ledger@metricpct@vizsla_3seed_std@ood_flex\endcsname{0.94}
\expandafter\def\csname ledger@metric@vizsla_3seed_std@ood_fp_pk\endcsname{0.0159}
\expandafter\def\csname ledger@metricpct@vizsla_3seed_std@ood_fp_pk\endcsname{1.59}
\expandafter\def\csname ledger@metric@vizsla_3seed_std@ood_macro_exact\endcsname{0.0157}
\expandafter\def\csname ledger@metricpct@vizsla_3seed_std@ood_macro_exact\endcsname{1.57}
\expandafter\def\csname ledger@metric@vizsla_3seed_t1@id_exact\endcsname{0.6019}
\expandafter\def\csname ledger@metricpct@vizsla_3seed_t1@id_exact\endcsname{60.19}
\expandafter\def\csname ledger@metric@vizsla_3seed_t1@ood_exact\endcsname{0.4002}
\expandafter\def\csname ledger@metricpct@vizsla_3seed_t1@ood_exact\endcsname{40.02}
\expandafter\def\csname ledger@metric@vizsla_3seed_t4@id_exact\endcsname{0.6056}
\expandafter\def\csname ledger@metricpct@vizsla_3seed_t4@id_exact\endcsname{60.56}
\expandafter\def\csname ledger@metric@vizsla_3seed_t4@ood_exact\endcsname{0.4055}
\expandafter\def\csname ledger@metricpct@vizsla_3seed_t4@ood_exact\endcsname{40.55}
\expandafter\def\csname ledger@metric@vizsla_3seed_t8@gena_exact\endcsname{0.4195}
\expandafter\def\csname ledger@metricpct@vizsla_3seed_t8@gena_exact\endcsname{41.95}
\expandafter\def\csname ledger@metric@vizsla_3seed_t8@genc_exact\endcsname{0.4185}
\expandafter\def\csname ledger@metricpct@vizsla_3seed_t8@genc_exact\endcsname{41.85}
\expandafter\def\csname ledger@metric@vizsla_3seed_t8@genf_exact\endcsname{0.2840}
\expandafter\def\csname ledger@metricpct@vizsla_3seed_t8@genf_exact\endcsname{28.40}
\expandafter\def\csname ledger@metric@vizsla_3seed_t8@id_exact\endcsname{0.6055}
\expandafter\def\csname ledger@metricpct@vizsla_3seed_t8@id_exact\endcsname{60.55}
\expandafter\def\csname ledger@metric@vizsla_3seed_t8@id_flex\endcsname{0.6862}
\expandafter\def\csname ledger@metricpct@vizsla_3seed_t8@id_flex\endcsname{68.62}
\expandafter\def\csname ledger@metric@vizsla_3seed_t8@ood_exact\endcsname{0.4063}
\expandafter\def\csname ledger@metricpct@vizsla_3seed_t8@ood_exact\endcsname{40.63}
\expandafter\def\csname ledger@metric@vizsla_3seed_t8@ood_flex\endcsname{0.4634}
\expandafter\def\csname ledger@metricpct@vizsla_3seed_t8@ood_flex\endcsname{46.34}
\expandafter\def\csname ledger@metric@vizsla_3seed_t8@ood_fp_pk\endcsname{0.1179}
\expandafter\def\csname ledger@metricpct@vizsla_3seed_t8@ood_fp_pk\endcsname{11.79}
\expandafter\def\csname ledger@metric@vizsla_3seed_t8@ood_macro_exact\endcsname{0.3740}
\expandafter\def\csname ledger@metricpct@vizsla_3seed_t8@ood_macro_exact\endcsname{37.40}
\expandafter\def\csname ledger@metric@vizsla_seed42@gena_exact\endcsname{0.4219}
\expandafter\def\csname ledger@metricpct@vizsla_seed42@gena_exact\endcsname{42.19}
\expandafter\def\csname ledger@metric@vizsla_seed42@genc_exact\endcsname{0.4047}
\expandafter\def\csname ledger@metricpct@vizsla_seed42@genc_exact\endcsname{40.47}
\expandafter\def\csname ledger@metric@vizsla_seed42@genf_exact\endcsname{0.2633}
\expandafter\def\csname ledger@metricpct@vizsla_seed42@genf_exact\endcsname{26.33}
\expandafter\def\csname ledger@metric@vizsla_seed42@id_exact\endcsname{0.6087}
\expandafter\def\csname ledger@metricpct@vizsla_seed42@id_exact\endcsname{60.87}
\expandafter\def\csname ledger@metric@vizsla_seed42@id_flex\endcsname{0.6893}
\expandafter\def\csname ledger@metricpct@vizsla_seed42@id_flex\endcsname{68.93}
\expandafter\def\csname ledger@metric@vizsla_seed42@ood_exact\endcsname{0.4026}
\expandafter\def\csname ledger@metricpct@vizsla_seed42@ood_exact\endcsname{40.26}
\expandafter\def\csname ledger@metric@vizsla_seed42@ood_flex\endcsname{0.4566}
\expandafter\def\csname ledger@metricpct@vizsla_seed42@ood_flex\endcsname{45.66}
\expandafter\def\csname ledger@metric@vizsla_seed42@ood_fp_pk\endcsname{0.1240}
\expandafter\def\csname ledger@metricpct@vizsla_seed42@ood_fp_pk\endcsname{12.40}
\expandafter\def\csname ledger@metric@vizsla_seed42@ood_macro_exact\endcsname{0.3633}
\expandafter\def\csname ledger@metricpct@vizsla_seed42@ood_macro_exact\endcsname{36.33}
\expandafter\def\csname ledger@metric@vizsla_seed42@ood_t1\endcsname{0.3975}
\expandafter\def\csname ledger@metricpct@vizsla_seed42@ood_t1\endcsname{39.75}
\expandafter\def\csname ledger@metric@vizsla_seed42@ood_t4\endcsname{0.4017}
\expandafter\def\csname ledger@metricpct@vizsla_seed42@ood_t4\endcsname{40.17}
\expandafter\def\csname ledger@metric@vizsla_seed43@gena_exact\endcsname{0.4170}
\expandafter\def\csname ledger@metricpct@vizsla_seed43@gena_exact\endcsname{41.70}
\expandafter\def\csname ledger@metric@vizsla_seed43@genc_exact\endcsname{0.4159}
\expandafter\def\csname ledger@metricpct@vizsla_seed43@genc_exact\endcsname{41.59}
\expandafter\def\csname ledger@metric@vizsla_seed43@genf_exact\endcsname{0.2674}
\expandafter\def\csname ledger@metricpct@vizsla_seed43@genf_exact\endcsname{26.74}
\expandafter\def\csname ledger@metric@vizsla_seed43@id_exact\endcsname{0.6081}
\expandafter\def\csname ledger@metricpct@vizsla_seed43@id_exact\endcsname{60.81}
\expandafter\def\csname ledger@metric@vizsla_seed43@id_flex\endcsname{0.6889}
\expandafter\def\csname ledger@metricpct@vizsla_seed43@id_flex\endcsname{68.89}
\expandafter\def\csname ledger@metric@vizsla_seed43@ood_exact\endcsname{0.4023}
\expandafter\def\csname ledger@metricpct@vizsla_seed43@ood_exact\endcsname{40.23}
\expandafter\def\csname ledger@metric@vizsla_seed43@ood_flex\endcsname{0.4595}
\expandafter\def\csname ledger@metricpct@vizsla_seed43@ood_flex\endcsname{45.95}
\expandafter\def\csname ledger@metric@vizsla_seed43@ood_fp_pk\endcsname{0.0999}
\expandafter\def\csname ledger@metricpct@vizsla_seed43@ood_fp_pk\endcsname{9.99}
\expandafter\def\csname ledger@metric@vizsla_seed43@ood_macro_exact\endcsname{0.3668}
\expandafter\def\csname ledger@metricpct@vizsla_seed43@ood_macro_exact\endcsname{36.68}
\expandafter\def\csname ledger@metric@vizsla_seed43@ood_t1\endcsname{0.3967}
\expandafter\def\csname ledger@metricpct@vizsla_seed43@ood_t1\endcsname{39.67}
\expandafter\def\csname ledger@metric@vizsla_seed43@ood_t4\endcsname{0.4019}
\expandafter\def\csname ledger@metricpct@vizsla_seed43@ood_t4\endcsname{40.19}
\expandafter\def\csname ledger@metric@vizsla_seed44@gena_exact\endcsname{0.4198}
\expandafter\def\csname ledger@metricpct@vizsla_seed44@gena_exact\endcsname{41.98}
\expandafter\def\csname ledger@metric@vizsla_seed44@genc_exact\endcsname{0.4351}
\expandafter\def\csname ledger@metricpct@vizsla_seed44@genc_exact\endcsname{43.51}
\expandafter\def\csname ledger@metric@vizsla_seed44@genf_exact\endcsname{0.3214}
\expandafter\def\csname ledger@metricpct@vizsla_seed44@genf_exact\endcsname{32.14}
\expandafter\def\csname ledger@metric@vizsla_seed44@id_exact\endcsname{0.5997}
\expandafter\def\csname ledger@metricpct@vizsla_seed44@id_exact\endcsname{59.97}
\expandafter\def\csname ledger@metric@vizsla_seed44@id_flex\endcsname{0.6803}
\expandafter\def\csname ledger@metricpct@vizsla_seed44@id_flex\endcsname{68.03}
\expandafter\def\csname ledger@metric@vizsla_seed44@ood_exact\endcsname{0.4140}
\expandafter\def\csname ledger@metricpct@vizsla_seed44@ood_exact\endcsname{41.40}
\expandafter\def\csname ledger@metric@vizsla_seed44@ood_flex\endcsname{0.4741}
\expandafter\def\csname ledger@metricpct@vizsla_seed44@ood_flex\endcsname{47.41}
\expandafter\def\csname ledger@metric@vizsla_seed44@ood_fp_pk\endcsname{0.1299}
\expandafter\def\csname ledger@metricpct@vizsla_seed44@ood_fp_pk\endcsname{12.99}
\expandafter\def\csname ledger@metric@vizsla_seed44@ood_macro_exact\endcsname{0.3921}
\expandafter\def\csname ledger@metricpct@vizsla_seed44@ood_macro_exact\endcsname{39.21}
\expandafter\def\csname ledger@metric@vizsla_seed44@ood_t1\endcsname{0.4063}
\expandafter\def\csname ledger@metricpct@vizsla_seed44@ood_t1\endcsname{40.63}
\expandafter\def\csname ledger@metric@vizsla_seed44@ood_t4\endcsname{0.4130}
\expandafter\def\csname ledger@metricpct@vizsla_seed44@ood_t4\endcsname{41.30}
\expandafter\def\csname ledger@metric@vizsla_t1@gena_exact\endcsname{0.4188}
\expandafter\def\csname ledger@metricpct@vizsla_t1@gena_exact\endcsname{41.88}
\expandafter\def\csname ledger@metric@vizsla_t1@genc_exact\endcsname{0.3960}
\expandafter\def\csname ledger@metricpct@vizsla_t1@genc_exact\endcsname{39.60}
\expandafter\def\csname ledger@metric@vizsla_t1@genf_exact\endcsname{0.2525}
\expandafter\def\csname ledger@metricpct@vizsla_t1@genf_exact\endcsname{25.25}
\expandafter\def\csname ledger@metric@vizsla_t1@id_exact\endcsname{0.6052}
\expandafter\def\csname ledger@metricpct@vizsla_t1@id_exact\endcsname{60.52}
\expandafter\def\csname ledger@metric@vizsla_t1@id_flex\endcsname{0.6844}
\expandafter\def\csname ledger@metricpct@vizsla_t1@id_flex\endcsname{68.44}
\expandafter\def\csname ledger@metric@vizsla_t1@ood_exact\endcsname{0.3975}
\expandafter\def\csname ledger@metricpct@vizsla_t1@ood_exact\endcsname{39.75}
\expandafter\def\csname ledger@metric@vizsla_t1@ood_flex\endcsname{0.4493}
\expandafter\def\csname ledger@metricpct@vizsla_t1@ood_flex\endcsname{44.93}
\expandafter\def\csname ledger@metric@vizsla_t1@ood_fp_pk\endcsname{0.1515}
\expandafter\def\csname ledger@metricpct@vizsla_t1@ood_fp_pk\endcsname{15.15}
\expandafter\def\csname ledger@metric@vizsla_t1@ood_macro_exact\endcsname{0.3558}
\expandafter\def\csname ledger@metricpct@vizsla_t1@ood_macro_exact\endcsname{35.58}
\expandafter\def\csname ledger@metric@vizsla_t4@gena_exact\endcsname{0.4212}
\expandafter\def\csname ledger@metricpct@vizsla_t4@gena_exact\endcsname{42.12}
\expandafter\def\csname ledger@metric@vizsla_t4@genc_exact\endcsname{0.4035}
\expandafter\def\csname ledger@metricpct@vizsla_t4@genc_exact\endcsname{40.35}
\expandafter\def\csname ledger@metric@vizsla_t4@genf_exact\endcsname{0.2611}
\expandafter\def\csname ledger@metricpct@vizsla_t4@genf_exact\endcsname{26.11}
\expandafter\def\csname ledger@metric@vizsla_t4@id_exact\endcsname{0.6089}
\expandafter\def\csname ledger@metricpct@vizsla_t4@id_exact\endcsname{60.89}
\expandafter\def\csname ledger@metric@vizsla_t4@id_flex\endcsname{0.6890}
\expandafter\def\csname ledger@metricpct@vizsla_t4@id_flex\endcsname{68.90}
\expandafter\def\csname ledger@metric@vizsla_t4@ood_exact\endcsname{0.4017}
\expandafter\def\csname ledger@metricpct@vizsla_t4@ood_exact\endcsname{40.17}
\expandafter\def\csname ledger@metric@vizsla_t4@ood_flex\endcsname{0.4552}
\expandafter\def\csname ledger@metricpct@vizsla_t4@ood_flex\endcsname{45.52}
\expandafter\def\csname ledger@metric@vizsla_t4@ood_fp_pk\endcsname{0.1342}
\expandafter\def\csname ledger@metricpct@vizsla_t4@ood_fp_pk\endcsname{13.42}
\expandafter\def\csname ledger@metric@vizsla_t4@ood_macro_exact\endcsname{0.3620}
\expandafter\def\csname ledger@metricpct@vizsla_t4@ood_macro_exact\endcsname{36.20}
\expandafter\def\csname ledger@metric@vizsla_t8@gena_exact\endcsname{0.4219}
\expandafter\def\csname ledger@metricpct@vizsla_t8@gena_exact\endcsname{42.19}
\expandafter\def\csname ledger@metric@vizsla_t8@genc_exact\endcsname{0.4047}
\expandafter\def\csname ledger@metricpct@vizsla_t8@genc_exact\endcsname{40.47}
\expandafter\def\csname ledger@metric@vizsla_t8@genf_exact\endcsname{0.2633}
\expandafter\def\csname ledger@metricpct@vizsla_t8@genf_exact\endcsname{26.33}
\expandafter\def\csname ledger@metric@vizsla_t8@id_exact\endcsname{0.6087}
\expandafter\def\csname ledger@metricpct@vizsla_t8@id_exact\endcsname{60.87}
\expandafter\def\csname ledger@metric@vizsla_t8@id_flex\endcsname{0.6893}
\expandafter\def\csname ledger@metricpct@vizsla_t8@id_flex\endcsname{68.93}
\expandafter\def\csname ledger@metric@vizsla_t8@ood_exact\endcsname{0.4026}
\expandafter\def\csname ledger@metricpct@vizsla_t8@ood_exact\endcsname{40.26}
\expandafter\def\csname ledger@metric@vizsla_t8@ood_flex\endcsname{0.4566}
\expandafter\def\csname ledger@metricpct@vizsla_t8@ood_flex\endcsname{45.66}
\expandafter\def\csname ledger@metric@vizsla_t8@ood_fp_pk\endcsname{0.1240}
\expandafter\def\csname ledger@metricpct@vizsla_t8@ood_fp_pk\endcsname{12.40}
\expandafter\def\csname ledger@metric@vizsla_t8@ood_macro_exact\endcsname{0.3633}
\expandafter\def\csname ledger@metricpct@vizsla_t8@ood_macro_exact\endcsname{36.33}

%% file: tables/values_imrad.tex
\expandafter\def\csname ledger@metric@m2_3seed_sd@gena_exact\endcsname{0.0053}
\expandafter\def\csname ledger@metricpct@m2_3seed_sd@gena_exact\endcsname{0.53}
\expandafter\def\csname ledger@metric@m2_3seed_sd@genc_exact\endcsname{0.0045}
\expandafter\def\csname ledger@metricpct@m2_3seed_sd@genc_exact\endcsname{0.45}
\expandafter\def\csname ledger@metric@m2_3seed_sd@genf_exact\endcsname{0.0331}
\expandafter\def\csname ledger@metricpct@m2_3seed_sd@genf_exact\endcsname{3.31}
\expandafter\def\csname ledger@metric@m2_3seed_sd@id_exact\endcsname{0.0034}
\expandafter\def\csname ledger@metricpct@m2_3seed_sd@id_exact\endcsname{0.34}
\expandafter\def\csname ledger@metric@m2_3seed_sd@id_flex\endcsname{0.0033}
\expandafter\def\csname ledger@metricpct@m2_3seed_sd@id_flex\endcsname{0.33}
\expandafter\def\csname ledger@metric@m2_3seed_sd@id_pk_f1\endcsname{0.0027}
\expandafter\def\csname ledger@metricpct@m2_3seed_sd@id_pk_f1\endcsname{0.27}
\expandafter\def\csname ledger@metric@m2_3seed_sd@ood_exact\endcsname{0.0028}
\expandafter\def\csname ledger@metricpct@m2_3seed_sd@ood_exact\endcsname{0.28}
\expandafter\def\csname ledger@metric@m2_3seed_sd@ood_flex\endcsname{0.0026}
\expandafter\def\csname ledger@metricpct@m2_3seed_sd@ood_flex\endcsname{0.26}
\expandafter\def\csname ledger@metric@m2_3seed_sd@ood_fp_pk\endcsname{0.0277}
\expandafter\def\csname ledger@metricpct@m2_3seed_sd@ood_fp_pk\endcsname{2.77}
\expandafter\def\csname ledger@metric@m2_3seed_sd@ood_macro_exact\endcsname{0.0096}
\expandafter\def\csname ledger@metricpct@m2_3seed_sd@ood_macro_exact\endcsname{0.96}
\expandafter\def\csname ledger@metric@m2_3seed_sd@ood_pk_f1\endcsname{0.0017}
\expandafter\def\csname ledger@metricpct@m2_3seed_sd@ood_pk_f1\endcsname{0.17}
\expandafter\def\csname ledger@metric@m2_3seed_t1@gena_exact\endcsname{0.4218}
\expandafter\def\csname ledger@metricpct@m2_3seed_t1@gena_exact\endcsname{42.18}
\expandafter\def\csname ledger@metric@m2_3seed_t1@genc_exact\endcsname{0.4198}
\expandafter\def\csname ledger@metricpct@m2_3seed_t1@genc_exact\endcsname{41.98}
\expandafter\def\csname ledger@metric@m2_3seed_t1@genf_exact\endcsname{0.3324}
\expandafter\def\csname ledger@metricpct@m2_3seed_t1@genf_exact\endcsname{33.24}
\expandafter\def\csname ledger@metric@m2_3seed_t1@id_exact\endcsname{0.5915}
\expandafter\def\csname ledger@metricpct@m2_3seed_t1@id_exact\endcsname{59.15}
\expandafter\def\csname ledger@metric@m2_3seed_t1@id_flex\endcsname{0.6759}
\expandafter\def\csname ledger@metricpct@m2_3seed_t1@id_flex\endcsname{67.59}
\expandafter\def\csname ledger@metric@m2_3seed_t1@id_pk_f1\endcsname{0.0318}
\expandafter\def\csname ledger@metricpct@m2_3seed_t1@id_pk_f1\endcsname{3.18}
\expandafter\def\csname ledger@metric@m2_3seed_t1@ood_exact\endcsname{0.4127}
\expandafter\def\csname ledger@metricpct@m2_3seed_t1@ood_exact\endcsname{41.27}
\expandafter\def\csname ledger@metric@m2_3seed_t1@ood_flex\endcsname{0.4761}
\expandafter\def\csname ledger@metricpct@m2_3seed_t1@ood_flex\endcsname{47.61}
\expandafter\def\csname ledger@metric@m2_3seed_t1@ood_fp_pk\endcsname{0.3284}
\expandafter\def\csname ledger@metricpct@m2_3seed_t1@ood_fp_pk\endcsname{32.84}
\expandafter\def\csname ledger@metric@m2_3seed_t1@ood_macro_exact\endcsname{0.3913}
\expandafter\def\csname ledger@metricpct@m2_3seed_t1@ood_macro_exact\endcsname{39.13}
\expandafter\def\csname ledger@metric@m2_3seed_t1@ood_pk_f1\endcsname{0.0188}
\expandafter\def\csname ledger@metricpct@m2_3seed_t1@ood_pk_f1\endcsname{1.88}
\expandafter\def\csname ledger@metric@m2_3seed_t4@gena_exact\endcsname{0.4253}
\expandafter\def\csname ledger@metricpct@m2_3seed_t4@gena_exact\endcsname{42.53}
\expandafter\def\csname ledger@metric@m2_3seed_t4@genc_exact\endcsname{0.4236}
\expandafter\def\csname ledger@metricpct@m2_3seed_t4@genc_exact\endcsname{42.36}
\expandafter\def\csname ledger@metric@m2_3seed_t4@genf_exact\endcsname{0.3443}
\expandafter\def\csname ledger@metricpct@m2_3seed_t4@genf_exact\endcsname{34.43}
\expandafter\def\csname ledger@metric@m2_3seed_t4@id_exact\endcsname{0.5951}
\expandafter\def\csname ledger@metricpct@m2_3seed_t4@id_exact\endcsname{59.51}
\expandafter\def\csname ledger@metric@m2_3seed_t4@id_flex\endcsname{0.6798}
\expandafter\def\csname ledger@metricpct@m2_3seed_t4@id_flex\endcsname{67.98}
\expandafter\def\csname ledger@metric@m2_3seed_t4@id_pk_f1\endcsname{0.0243}
\expandafter\def\csname ledger@metricpct@m2_3seed_t4@id_pk_f1\endcsname{2.43}
\expandafter\def\csname ledger@metric@m2_3seed_t4@ood_exact\endcsname{0.4171}
\expandafter\def\csname ledger@metricpct@m2_3seed_t4@ood_exact\endcsname{41.71}
\expandafter\def\csname ledger@metric@m2_3seed_t4@ood_flex\endcsname{0.4813}
\expandafter\def\csname ledger@metricpct@m2_3seed_t4@ood_flex\endcsname{48.13}
\expandafter\def\csname ledger@metric@m2_3seed_t4@ood_fp_pk\endcsname{0.2394}
\expandafter\def\csname ledger@metricpct@m2_3seed_t4@ood_fp_pk\endcsname{23.94}
\expandafter\def\csname ledger@metric@m2_3seed_t4@ood_macro_exact\endcsname{0.3977}
\expandafter\def\csname ledger@metricpct@m2_3seed_t4@ood_macro_exact\endcsname{39.77}
\expandafter\def\csname ledger@metric@m2_3seed_t4@ood_pk_f1\endcsname{0.0161}
\expandafter\def\csname ledger@metricpct@m2_3seed_t4@ood_pk_f1\endcsname{1.61}
\expandafter\def\csname ledger@metric@m2_3seed_t8@gena_exact\endcsname{0.4252}
\expandafter\def\csname ledger@metricpct@m2_3seed_t8@gena_exact\endcsname{42.52}
\expandafter\def\csname ledger@metric@m2_3seed_t8@genc_exact\endcsname{0.4237}
\expandafter\def\csname ledger@metricpct@m2_3seed_t8@genc_exact\endcsname{42.37}
\expandafter\def\csname ledger@metric@m2_3seed_t8@genf_exact\endcsname{0.3461}
\expandafter\def\csname ledger@metricpct@m2_3seed_t8@genf_exact\endcsname{34.61}
\expandafter\def\csname ledger@metric@m2_3seed_t8@id_exact\endcsname{0.5947}
\expandafter\def\csname ledger@metricpct@m2_3seed_t8@id_exact\endcsname{59.47}
\expandafter\def\csname ledger@metric@m2_3seed_t8@id_flex\endcsname{0.6795}
\expandafter\def\csname ledger@metricpct@m2_3seed_t8@id_flex\endcsname{67.95}
\expandafter\def\csname ledger@metric@m2_3seed_t8@id_pk_f1\endcsname{0.0249}
\expandafter\def\csname ledger@metricpct@m2_3seed_t8@id_pk_f1\endcsname{2.49}
\expandafter\def\csname ledger@metric@m2_3seed_t8@ood_exact\endcsname{0.4173}
\expandafter\def\csname ledger@metricpct@m2_3seed_t8@ood_exact\endcsname{41.73}
\expandafter\def\csname ledger@metric@m2_3seed_t8@ood_flex\endcsname{0.4817}
\expandafter\def\csname ledger@metricpct@m2_3seed_t8@ood_flex\endcsname{48.17}
\expandafter\def\csname ledger@metric@m2_3seed_t8@ood_fp_pk\endcsname{0.2169}
\expandafter\def\csname ledger@metricpct@m2_3seed_t8@ood_fp_pk\endcsname{21.69}
\expandafter\def\csname ledger@metric@m2_3seed_t8@ood_macro_exact\endcsname{0.3984}
\expandafter\def\csname ledger@metricpct@m2_3seed_t8@ood_macro_exact\endcsname{39.84}
\expandafter\def\csname ledger@metric@m2_3seed_t8@ood_pk_f1\endcsname{0.0150}
\expandafter\def\csname ledger@metricpct@m2_3seed_t8@ood_pk_f1\endcsname{1.50}
\expandafter\def\csname ledger@metric@m2_seed42_t8@gena_exact\endcsname{0.4242}
\expandafter\def\csname ledger@metricpct@m2_seed42_t8@gena_exact\endcsname{42.42}
\expandafter\def\csname ledger@metric@m2_seed42_t8@genc_exact\endcsname{0.4274}
\expandafter\def\csname ledger@metricpct@m2_seed42_t8@genc_exact\endcsname{42.74}
\expandafter\def\csname ledger@metric@m2_seed42_t8@genf_exact\endcsname{0.3705}
\expandafter\def\csname ledger@metricpct@m2_seed42_t8@genf_exact\endcsname{37.05}
\expandafter\def\csname ledger@metric@m2_seed42_t8@id_exact\endcsname{0.5950}
\expandafter\def\csname ledger@metricpct@m2_seed42_t8@id_exact\endcsname{59.50}
\expandafter\def\csname ledger@metric@m2_seed42_t8@id_flex\endcsname{0.6787}
\expandafter\def\csname ledger@metricpct@m2_seed42_t8@id_flex\endcsname{67.87}
\expandafter\def\csname ledger@metric@m2_seed42_t8@id_pk_f1\endcsname{0.0249}
\expandafter\def\csname ledger@metricpct@m2_seed42_t8@id_pk_f1\endcsname{2.49}
\expandafter\def\csname ledger@metric@m2_seed42_t8@ood_exact\endcsname{0.4198}
\expandafter\def\csname ledger@metricpct@m2_seed42_t8@ood_exact\endcsname{41.98}
\expandafter\def\csname ledger@metric@m2_seed42_t8@ood_flex\endcsname{0.4843}
\expandafter\def\csname ledger@metricpct@m2_seed42_t8@ood_flex\endcsname{48.43}
\expandafter\def\csname ledger@metric@m2_seed42_t8@ood_fp_pk\endcsname{0.2418}
\expandafter\def\csname ledger@metricpct@m2_seed42_t8@ood_fp_pk\endcsname{24.18}
\expandafter\def\csname ledger@metric@m2_seed42_t8@ood_macro_exact\endcsname{0.4074}
\expandafter\def\csname ledger@metricpct@m2_seed42_t8@ood_macro_exact\endcsname{40.74}
\expandafter\def\csname ledger@metric@m2_seed42_t8@ood_pk_f1\endcsname{0.0153}
\expandafter\def\csname ledger@metricpct@m2_seed42_t8@ood_pk_f1\endcsname{1.53}
\expandafter\def\csname ledger@metric@wave4_3d@gena_exact\endcsname{0.4231}
\expandafter\def\csname ledger@metricpct@wave4_3d@gena_exact\endcsname{42.31}
\expandafter\def\csname ledger@metric@wave4_3d@genc_exact\endcsname{0.4197}
\expandafter\def\csname ledger@metricpct@wave4_3d@genc_exact\endcsname{41.97}
\expandafter\def\csname ledger@metric@wave4_3d@genf_exact\endcsname{0.2619}
\expandafter\def\csname ledger@metricpct@wave4_3d@genf_exact\endcsname{26.19}
\expandafter\def\csname ledger@metric@wave4_3d@id_exact\endcsname{0.6190}
\expandafter\def\csname ledger@metricpct@wave4_3d@id_exact\endcsname{61.90}
\expandafter\def\csname ledger@metric@wave4_3d@id_flex\endcsname{0.6984}
\expandafter\def\csname ledger@metricpct@wave4_3d@id_flex\endcsname{69.84}
\expandafter\def\csname ledger@metric@wave4_3d@id_pk_f1\endcsname{0.0873}
\expandafter\def\csname ledger@metricpct@wave4_3d@id_pk_f1\endcsname{8.73}
\expandafter\def\csname ledger@metric@wave4_3d@ood_exact\endcsname{0.4068}
\expandafter\def\csname ledger@metricpct@wave4_3d@ood_exact\endcsname{40.68}
\expandafter\def\csname ledger@metric@wave4_3d@ood_flex\endcsname{0.4639}
\expandafter\def\csname ledger@metricpct@wave4_3d@ood_flex\endcsname{46.39}
\expandafter\def\csname ledger@metric@wave4_3d@ood_fp_pk\endcsname{0.0856}
\expandafter\def\csname ledger@metricpct@wave4_3d@ood_fp_pk\endcsname{8.56}
\expandafter\def\csname ledger@metric@wave4_3d@ood_macro_exact\endcsname{0.3683}
\expandafter\def\csname ledger@metricpct@wave4_3d@ood_macro_exact\endcsname{36.83}
\expandafter\def\csname ledger@metric@wave4_3d@ood_pk_f1\endcsname{0.0128}
\expandafter\def\csname ledger@metricpct@wave4_3d@ood_pk_f1\endcsname{1.28}
\expandafter\def\csname ledger@metric@wave4_3d_ref@gena_exact\endcsname{0.4221}
\expandafter\def\csname ledger@metricpct@wave4_3d_ref@gena_exact\endcsname{42.21}
\expandafter\def\csname ledger@metric@wave4_3d_ref@genc_exact\endcsname{0.4036}
\expandafter\def\csname ledger@metricpct@wave4_3d_ref@genc_exact\endcsname{40.36}
\expandafter\def\csname ledger@metric@wave4_3d_ref@genf_exact\endcsname{0.2791}
\expandafter\def\csname ledger@metricpct@wave4_3d_ref@genf_exact\endcsname{27.91}
\expandafter\def\csname ledger@metric@wave4_3d_ref@id_exact\endcsname{0.6110}
\expandafter\def\csname ledger@metricpct@wave4_3d_ref@id_exact\endcsname{61.10}
\expandafter\def\csname ledger@metric@wave4_3d_ref@id_flex\endcsname{0.6916}
\expandafter\def\csname ledger@metricpct@wave4_3d_ref@id_flex\endcsname{69.16}
\expandafter\def\csname ledger@metric@wave4_3d_ref@id_pk_f1\endcsname{0.0272}
\expandafter\def\csname ledger@metricpct@wave4_3d_ref@id_pk_f1\endcsname{2.72}
\expandafter\def\csname ledger@metric@wave4_3d_ref@ood_exact\endcsname{0.4040}
\expandafter\def\csname ledger@metricpct@wave4_3d_ref@ood_exact\endcsname{40.40}
\expandafter\def\csname ledger@metric@wave4_3d_ref@ood_flex\endcsname{0.4583}
\expandafter\def\csname ledger@metricpct@wave4_3d_ref@ood_flex\endcsname{45.83}
\expandafter\def\csname ledger@metric@wave4_3d_ref@ood_fp_pk\endcsname{0.1248}
\expandafter\def\csname ledger@metricpct@wave4_3d_ref@ood_fp_pk\endcsname{12.48}
\expandafter\def\csname ledger@metric@wave4_3d_ref@ood_macro_exact\endcsname{0.3683}
\expandafter\def\csname ledger@metricpct@wave4_3d_ref@ood_macro_exact\endcsname{36.83}
\expandafter\def\csname ledger@metric@wave4_3d_ref@ood_pk_f1\endcsname{0.0219}
\expandafter\def\csname ledger@metricpct@wave4_3d_ref@ood_pk_f1\endcsname{2.19}
\expandafter\def\csname ledger@metric@wave4_v2_3d@gena_exact\endcsname{0.4243}
\expandafter\def\csname ledger@metricpct@wave4_v2_3d@gena_exact\endcsname{42.43}
\expandafter\def\csname ledger@metric@wave4_v2_3d@genc_exact\endcsname{0.4366}
\expandafter\def\csname ledger@metricpct@wave4_v2_3d@genc_exact\endcsname{43.66}
\expandafter\def\csname ledger@metric@wave4_v2_3d@genf_exact\endcsname{0.3588}
\expandafter\def\csname ledger@metricpct@wave4_v2_3d@genf_exact\endcsname{35.88}
\expandafter\def\csname ledger@metric@wave4_v2_3d@id_exact\endcsname{0.5970}
\expandafter\def\csname ledger@metricpct@wave4_v2_3d@id_exact\endcsname{59.70}
\expandafter\def\csname ledger@metric@wave4_v2_3d@id_flex\endcsname{0.6848}
\expandafter\def\csname ledger@metricpct@wave4_v2_3d@id_flex\endcsname{68.48}
\expandafter\def\csname ledger@metric@wave4_v2_3d@id_pk_f1\endcsname{0.0799}
\expandafter\def\csname ledger@metricpct@wave4_v2_3d@id_pk_f1\endcsname{7.99}
\expandafter\def\csname ledger@metric@wave4_v2_3d@ood_exact\endcsname{0.4209}
\expandafter\def\csname ledger@metricpct@wave4_v2_3d@ood_exact\endcsname{42.09}
\expandafter\def\csname ledger@metric@wave4_v2_3d@ood_flex\endcsname{0.4882}
\expandafter\def\csname ledger@metricpct@wave4_v2_3d@ood_flex\endcsname{48.82}
\expandafter\def\csname ledger@metric@wave4_v2_3d@ood_fp_pk\endcsname{0.2579}
\expandafter\def\csname ledger@metricpct@wave4_v2_3d@ood_fp_pk\endcsname{25.79}
\expandafter\def\csname ledger@metric@wave4_v2_3d@ood_macro_exact\endcsname{0.4066}
\expandafter\def\csname ledger@metricpct@wave4_v2_3d@ood_macro_exact\endcsname{40.66}
\expandafter\def\csname ledger@metric@wave4_v2_3d@ood_pk_f1\endcsname{0.0217}
\expandafter\def\csname ledger@metricpct@wave4_v2_3d@ood_pk_f1\endcsname{2.17}
\expandafter\def\csname ledger@metric@wave4_v2_3d@ood_pk_rel_gain\endcsname{0.4203}
\expandafter\def\csname ledger@metricpct@wave4_v2_3d@ood_pk_rel_gain\endcsname{42.03}

%% file: method_final.tex
\section{Method}
\label{sec:method}
Let $x = (x_1,\dots,x_L) \in \{\mathrm{A,C,G,U,N}\}^L$ denote an RNA sequence of length $L$, and let
\begin{equation}
  \mathcal{E}(x) = \bigl\{(i,j) : 1 \le i < j \le L,\ j - i \ge 4,\ (x_i,x_j) \in \{\mathrm{AU,UA,CG,GC,GU,UG}\}\bigr\}
\end{equation}
denote the set of candidate canonical and wobble base pairs satisfying the minimum hairpin loop separation. A secondary structure is a degree-at-most-one matching $M \subseteq \mathcal{E}(x)$ in which each nucleotide participates in at most one pair; crossing pairs $(i,j),(k,l)\in M$ with $i<k<j<l$ remain legal so genuine pseudoknots can be predicted.

Vizsla separates frozen sequence encoding from iterative 2D base-pair refinement through two design choices (Fig.~\ref{fig:architecture}): (1) zero-shock extraction of interior hidden layers and biophysical pair features with zero encoder gradients, and (2) a single epoch of simultaneous multi-teacher on-policy distillation on the student's own partial-fold rollouts to support $T=8$ deterministic pair-revision rounds.

\subsection{Zero-shock interior-layer and biophysical pair extraction}
\label{sec:pillar1}
Let $\{f^{(m)}_{\mathrm{enc}}\}_{m=1}^{M_{\mathrm{enc}}}$ denote $M_{\mathrm{enc}} \ge 1$ frozen pretrained RNA foundation encoders, where encoder $m$ produces hidden states $\bigl(H^{(m,0)},\dots,H^{(m,L_m)}\bigr)$ with $H^{(m,\ell)} \in \mathbb{R}^{L \times d_m}$ across its embedding and $L_m$ transformer layers (or recurrent passes). All encoder weights stay frozen throughout training. We evaluate three model configurations: single-backbone \emph{Vizsla} ($5.66\mathrm{M}$ trainable parameters over $156.8\mathrm{M}$ frozen RiboLoop-160M-Beta weights at pair width $C=128$, fixed at native depth $K=5$), open-source \emph{Vizsla-Open} ($1.66\mathrm{M}$ trainable parameters at $d_b=128, C=64$ over $833.4\mathrm{M}$ frozen weights from FP32 RiNALMo-651M, RNA-FM, and ERNIE-RNA), and four-backbone \emph{Vizsla-MultiRep} ($1.83\mathrm{M}$ trainable parameters at $d_b=128, C=64$ over $990.2\mathrm{M}$ frozen weights across all four encoders).

\paragraph{Tertiary supervision control.}
The three configurations above train without 3D labels. In a separate MultiRep control we predict intrachain C4$'$ distances in 32 bins and tertiary or coaxial contacts during supervised fitting and distillation. We also omit annotated crossings from the teacher penalty and supply a second set of thermodynamic pairing probabilities.

\paragraph{Interior-layer depth mixing and zero-gated bottleneck fusion.}
Because final masked-language-modeling layers project hidden features toward single-token reconstruction and discard intermediate contact structure (Section~\ref{sec:failures}), multi-backbone Vizsla takes a learned convex combination across all $L_m + 1$ depth states of each frozen encoder \citep{elmo} using softmax logits $s^{(m)} \in \mathbb{R}^{L_m+1}$ initialized to zero (uniform weight $\alpha^{(m)}_\ell = (L_m+1)^{-1}$):
\begin{equation}
  \bar H^{(m)} = \operatorname{LN}_m\!\Biggl(\sum_{\ell=0}^{L_m} \alpha^{(m)}_\ell H^{(m,\ell)}\Biggr), \qquad \alpha^{(m)}_\ell = \frac{\exp(s^{(m)}_\ell)}{\sum_{r=0}^{L_m}\exp(s^{(m)}_r)}.
  \label{eq:depthmix}
\end{equation}
Primary encoder $m=1$ projects directly into the residue bottleneck $U_1 \bar H^{(1)} \in \mathbb{R}^{L \times d_b}$, while each secondary encoder $m \ge 2$ is modulated by a channelwise gate $g^{\mathrm{tr}}_m \in \mathbb{R}^{d_b}$ initialized to $g^{\mathrm{tr}}_m = \mathbf{0}$:
\begin{equation}
  B = \operatorname{LN}_{\mathrm{out}}\!\Biggl(U_1 \bar H^{(1)} + \sum_{m=2}^{M_{\mathrm{enc}}} g^{\mathrm{tr}}_m \odot \bigl(U_m \bar H^{(m)}\bigr)\Biggr).
  \label{eq:trunkgate}
\end{equation}
At round $t$, given current partial matching $M^{(t)} \subseteq \mathcal{E}(x)$ and normalized revision clock $\tau_t = t / \max(1, T-1)$, Vizsla forms initial pair tensor $Z^{(0)} \in \mathbb{R}^{L \times L \times C}$ by summing additive and bilinear multiplicative projections of $(B_i, B_j)$ with nucleotide-pair embeddings, signed relative positional embeddings, and a linear encoding of $M^{(t)}$ (edge membership, single-endpoint occupancy, dual-endpoint occupancy, and $\tau_t$).

\paragraph{Zero-shock thermodynamic and triangle-multiplicative residuals.}
Inserting random layers ahead of a pair scorer ordinarily disturbs its initial feature distribution. We add global loop thermodynamics and triplet consistency through two zero-gated residuals ahead of the scorer. First, using ViennaRNA \citep{viennarna} (\texttt{Turner2004} parameters at $37^\circ\mathrm{C}$), we precompute equilibrium base-pair marginal probabilities $P_{ij} \in [0,1]$ and unpaired marginals $u_i = \max(0,\, 1 - \sum_j P_{ij})$ from sequence $x$ alone, and apply a bias-free projection $W_{\mathrm{bpp}} \in \mathbb{R}^{C \times 3}$ gated by $g \in \mathbb{R}^C$ initialized to $g = \mathbf{0}$:
\begin{equation}
  Z_{ij} \leftarrow Z_{ij} + g \odot \bigl(W_{\mathrm{bpp}}[P_{ij},\,u_i,\,u_j]^{\mathsf T}\bigr).
  \label{eq:bpp}
\end{equation}
Since $P_{ij}$ enters only as a soft continuous input rather than a hard nestedness mask, the downstream scorer can still predict pseudoknots whenever sequence context overrides the nested partition function. Second, to coordinate competing pairs across triples $(i,j,k)$, we apply outgoing ($i\to k,\, j\to k$) and incoming ($k\to i,\, k\to j$) triangle multiplicative updates \citep{alphafold}. With $\tilde Z = \operatorname{LN}(Z)$, non-padding mask $V_{ij} \in \{0,1\}$, and rank $R = C/2$, each direction computes
\begin{align}
  A_{ij} &= V_{ij}\operatorname{GLU}(W_A \tilde Z_{ij}), &
  B_{ij} &= V_{ij}\operatorname{GLU}(W_B \tilde Z_{ij}), \\
  C^{\mathrm{out}}_{ij} &= \sum_{k=1}^L A_{ik} \odot B_{jk}, &
  C^{\mathrm{in}}_{ij} &= \sum_{k=1}^L A_{ki} \odot B_{kj},
\end{align}
recomputes $\tilde Z$ before the incoming update, and projects back through bias-free $W_O \in \mathbb{R}^{C \times R}$ initialized to $W_O = \mathbf{0}$:
\begin{equation}
  Z_{ij} \leftarrow Z_{ij} + V_{ij}\,W_O\bigl[\operatorname{LN}(C_{ij}) \odot \sigma(W_G \tilde Z_{ij})\bigr].
  \label{eq:triangle}
\end{equation}
We stack two distinct triangle blocks and run them twice with shared weights ($2\times 2$ passes).

\begin{proposition}[Exact step-0 functional identity]
\label{prop:identity}
Let $f_{\mathrm{score}}$ denote any downstream pair scorer. At initialization ($g^{\mathrm{tr}}_m = \mathbf{0}$ for all $m \ge 2$ in Eq.~\ref{eq:trunkgate}, $g = \mathbf{0}$ in Eq.~\ref{eq:bpp}, and $W_O = \mathbf{0}$ in every outgoing and incoming update of Eq.~\ref{eq:triangle}), secondary encoder branches give $B = \operatorname{LN}_{\mathrm{out}}(U_1 \bar H^{(1)})$ identically and the biophysical pair core satisfies $Z_{\mathrm{after}} = Z_{\mathrm{before}}$ identically for all finite inputs, partial matchings $M^{(t)}$, and padding masks, preserving $f_{\mathrm{score}}(Z_{\mathrm{after}}) = f_{\mathrm{score}}(Z_{\mathrm{before}})$ at step~$0$ while admitting nonzero first-step gradients with respect to $g^{\mathrm{tr}}_m$, $g$, and $W_O$ (proof and FP32/BF16 numerical verification in Appendix~\ref{app:identity}).
\end{proposition}

\paragraph{Brief clan-disjoint supervised fitting (Stage~a).}
The adapted pair representation feeds a seven-block axial pair scorer (triangle updates, four-head row and column axial attention, dilated 2D convolutions, and feed-forward blocks; Appendix~\ref{app:training}) outputting upper-triangle probabilities $p_{ij} = \sigma(z_{ij})$ for $(i,j)\in\mathcal{E}(x)$. To avoid dominant-family overfitting and ID-validation leakage, we group the $117{,}477$ leakage-audited CHANRG training RNAs ($\le 512$ nt) into $3{,}438$ Rfam clans (or unannotated families), hold out $337$ whole groups ($6{,}014$ RNAs) strictly for student checkpoint and threshold selection, and cap training at $64$ sequences per family per epoch ($28{,}695$ RNAs per epoch). Stage~a runs for $2$ epochs ($3{,}588$ updates), scoring each RNA with $m = |Y|$ legal reference pairs from both $M=\varnothing$ and a random ground-truth subset $M_r \subset Y$ of size $r \sim \mathcal{U}\{0,\dots,m\}$ under
\begin{equation}
  \mathcal{L}_{\mathrm{pair}}(E, Y_E) = \operatorname{BCE}_{10}(E, Y_E) + 0.25\,\mathcal{L}_{\mathrm{Dice}}(E, Y_E) + 0.25\,\mathcal{L}_{\mathrm{swap}}(E, Y_E)
  \label{eq:pairloss}
\end{equation}
on free legal edges $E \subseteq \mathcal{E}(x)$ ($Y_E = Y \cap E$), plus $0.20\,\mathcal{L}_{\mathrm{stop}}$ on an auxiliary stopping head (Appendix~\ref{app:training}). Here $\operatorname{BCE}_{10}$ upweights positive pairs tenfold, $\mathcal{L}_{\mathrm{Dice}}$ calibrates global \fscore{}, and $\mathcal{L}_{\mathrm{swap}}$ imposes a partner-competition margin at paired nucleotides.

\subsection{Simultaneous on-policy distillation for iterative pair refinement}
\label{sec:pillar2}
Off-policy Stage~a subsets $M_r \subset Y$ contain zero false positives, and sequential multi-stage tuning (\emph{Cascade}-style staging; \citealp{nemotroncascade2}) risks forgetting earlier cross-clan features. Stage~b fixes both in one simultaneous on-policy distillation epoch ($1{,}994$ updates; \citealp{mopd,minimaxm4}).

\paragraph{Simultaneous multi-teacher on-policy distillation (SF-MOPD).}
On each step, we run the student's decoder (Algorithm~\ref{alg:remdm}, proposal threshold $0.20$) under stop-gradient for $t \sim \mathcal{U}\{1,2,3\}$ rounds of a four-round horizon to construct an on-policy partial matching $M^{(t)}$. We evaluate loss across \emph{all} legal candidate edges $e \in \mathcal{E}(x)$, even those contesting already occupied endpoints, so that the scorer learns to retract false early commitments. The student's Bernoulli edge probabilities $p_\theta(\cdot\mid e)$ are distilled concurrently against three frozen teachers with prior weights $w=(3,3,1)$: sequence-only Loop-148M ($w_1=3$), clock-conditioned RNA-EditFlow with strong GenF accuracy ($w_2=3$), and the partial-matching donor ($w_3=1$). Teacher log-probabilities $\{q_m(\cdot\mid e)\}_{m=1}^3$ are weighted per edge by confidence and clipped asymmetrically:
\begin{align}
  c_m(e) &= w_m \max\bigl\{q_m(0\mid e),\, q_m(1\mid e)\bigr\}, \qquad
  \alpha_m(e) = \frac{c_m(e)}{\sum_{j=1}^3 c_j(e)}, \\
  A_a(e) &= \sum_{m=1}^3 \alpha_m(e)\log q_m(a\mid e) - \log p_\theta(a\mid e), \\
  \ell_{\mathrm{dist}}(e) &= -\!\sum_{a\in\{0,1\}} p_\theta(a\mid e)\,\operatorname{sg}\!\bigl[\operatorname{clip}(A_a(e), -0.20, 0.28)\bigr],
  \label{eq:mopd}
\end{align}
where $\operatorname{sg}[\cdot]$ stops gradients. When unclipped, $\nabla_\theta \ell_{\mathrm{dist}}(e)$ matches the gradient of the confidence-weighted reverse Kullback-Leibler divergence $\sum_m \alpha_m D_{\mathrm{KL}}(p_\theta \,\|\, q_m)$, favoring mode-seeking precision over blurry averaging while clipping bounds negative log-odds spikes. Stage~b combines $\ell_{\mathrm{dist}} + \operatorname{BCE}_{10}$ on the $28{,}695$ family-capped labeled RNAs with $\ell_{\mathrm{dist}}$ alone on $3{,}188$ MMseqs2-screened unlabeled RNAcentral sequences ($10\%$ of draws), tracking fast weights $\theta$ and a Polyak exponential moving average $\bar\theta \leftarrow 0.995\bar\theta + 0.005\theta$ calibrated on the $337$ held-out clan groups ($\tau_{\mathrm{b}}=0.62$).

\paragraph{Deterministic stem-locking pair revision (Pair-ReMDM).}
The discrete remasking framework of \citet{remdm} adapts directly to degree-at-most-one base-pair matching. Algorithm~\ref{alg:remdm} performs $T=8$ deterministic rounds of pair-space inference with zero teacher overhead: intermediate rounds lock cooperatively stacked double-stranded helix cores permanently while reopening up to $b_t$ uncertain pairs under a cosine schedule, releasing crossing, unstacked, and endpoint-contested edges first.

\begin{figure}[!t]
  \centering\small
  \begin{tabular*}{\linewidth}{@{}p{\linewidth}@{}}
    \toprule
    \refstepcounter{algorithm}\label{alg:remdm}\textbf{Algorithm~\thealgorithm\quad Pair-ReMDM: Deterministic Confidence-Gated Structural Remasking} \\
    \midrule
    \textbf{Input:} Sequence $x$, frozen bottleneck features $B = f_{\mathrm{fuse}}(x)$ (computed once), horizon $T \ge 1$, threshold $\tau$. \\
    \textbf{Initialize:} Retained matching $M^{(0)} \leftarrow \varnothing$, locked helix set $L^{(0)} \leftarrow \varnothing$. \\
    \textbf{For} round $t = 0, \dots, T-1$ \textbf{do} \\
    \quad 1.\ \textbf{Score:} Compute pair probabilities $p^{(t)}_{ij} = \sigma\bigl(f_{\mathrm{pair}}(B, M^{(t)}, \tau_t)_{ij}\bigr)$ for all $(i,j) \in \mathcal{E}(x)$. \\
    \quad 2.\ \textbf{Complete matching:} Starting from $M^{(t)}$, greedily add free edges $(i,j)\in\mathcal{E}(x)$ with $p^{(t)}_{ij} > \tau$ (without \\
    \quad\phantom{2.\ }reusing occupied endpoints), giving local priority around previously released endpoints to replacements \\
    \quad\phantom{2.\ }that eliminate crossings or form adjacent stacks $(i\pm 1, j\mp 1)$, sorted by decreasing $p^{(t)}_{ij}$ to obtain $\widehat M^{(t)}$. \\
    \quad 3.\ \textbf{If} $t = T - 1$ \textbf{return} $\widehat M^{(T-1)}$. \\
    \quad 4.\ \textbf{Lock confident stems:} Mark $e \in \widehat M^{(t)}$ as supported if $e \in L^{(t)}$ or $\bigl(p^{(t)}_e > 0.5 \text{ and } |2p^{(t)}_e - 1| \ge 0.8\bigr)$. \\
    \quad\phantom{4.\ }Set $L^{(t+1)} \leftarrow L^{(t)} \cup \bigl\{e=(i,j) \text{ supported} : (i{+}1,j{-}1) \text{ or } (i{-}1,j{+}1) \text{ is also supported in } \widehat M^{(t)}\bigr\}$. \\
    \quad 5.\ \textbf{Cosine remask:} Compute release cap $b_t = \min\bigl\{\lceil \frac{|\widehat M^{(t)}|}{4}(1 + \cos\frac{\pi t}{T-1})\rceil,\, \max(1, |\widehat M^{(t)}|-1)\bigr\}$. \\
    \quad\phantom{5.\ }Among unlocked edges $\widehat M^{(t)} \setminus L^{(t+1)}$ that are unsupported, crossing, unstacked, or contested by another \\
    \quad\phantom{5.\ }candidate above $\tau$, release up to $b_t$ edges ordered lexicographically by: (i) crossing, (ii) unstacked, \\
    \quad\phantom{5.\ }(iii) contested, and (iv) ascending confidence $|2p^{(t)}_e - 1|$, yielding $M^{(t+1)}$ for round $t+1$. \\
    \bottomrule
  \end{tabular*}
\end{figure}

%% file: tables/chanrg_imrad.tex
{\footnotesize\setlength{\tabcolsep}{2.0pt}
\begin{tabular*}{\linewidth}{@{\extracolsep{\fill}}lrrrrrrrrr@{}}
\toprule
 & \multicolumn{2}{c}{ID Test} & \multicolumn{3}{c}{OOD strata (Exact)} & \multicolumn{2}{c}{OOD pooled} & OOD & FP-PK \\
\cmidrule(lr){2-3}\cmidrule(lr){4-6}\cmidrule(lr){7-8}
Predictor & Exact & Flex & GenA & GenC & GenF & Exact & Flex & Macro & (\%) \\
\midrule
\multicolumn{10}{@{}l}{\textit{Published CHANRG references}} \\
RNAfold & 0.3013 & \textendash{} & 0.2802 & 0.3011 & 0.2846 & \textendash{} & \textendash{} & 0.2886 & \textendash{} \\
EternaFold & 0.3189 & \textendash{} & 0.3171 & 0.3108 & 0.2913 & \textendash{} & \textendash{} & 0.3064 & \textendash{} \\
RiNALMo-micro (33.5M) & 0.6222 & \textendash{} & \textendash{} & \textendash{} & \textendash{} & \textendash{} & \textendash{} & 0.1460 & \textendash{} \\
RiNALMo-mega (148M) & 0.7122 & \textendash{} & \textendash{} & \textendash{} & \textendash{} & \textendash{} & \textendash{} & 0.1697 & \textendash{} \\
RiNALMo-giga (651M) & \textbf{0.7579} & \textendash{} & 0.2509 & 0.1651 & 0.2260 & \textendash{} & \textendash{} & 0.2140 & \textendash{} \\
ERNIE-RNA (86M) & 0.7061 & \textendash{} & 0.3308 & 0.2803 & 0.2309 & \textendash{} & \textendash{} & 0.2807 & \textendash{} \\
structRFM & 0.4236 & \textendash{} & 0.3781 & 0.3033 & 0.2557 & \textendash{} & \textendash{} & 0.3124 & \textendash{} \\
BPfold & 0.4065 & \textendash{} & 0.3876 & 0.4137 & 0.2811 & \textendash{} & \textendash{} & 0.3608 & \textendash{} \\
OFoldNA-SS (3D PDB) & 0.4813 & \textendash{} & 0.3937 & 0.3723 & \textbf{0.4035} & \textendash{} & \textendash{} & 0.3898 & \textendash{} \\
\multicolumn{10}{@{}l}{\textit{Matched locked evaluation}} \\
RiboLoop-160M A1 (frozen, K=5) & 0.5545 & 0.6324 & 0.3890 & 0.3864 & 0.2474 & 0.3748 & 0.4277 & 0.3409 & 74.7 \\
RiboLoop-160M A2 (full SFT, K=5) & 0.6601 & \textbf{0.7496} & 0.3798 & 0.3715 & 0.2417 & 0.3646 & 0.4196 & 0.3310 & 35.7 \\
Loop-148M SF-MOPD (seq, T=8) & 0.6301 & 0.7109 & 0.3674 & 0.3704 & 0.2436 & 0.3562 & 0.4138 & 0.3271 & \textbf{9.4} \\
Vizsla Stage a (SFT, T=1) & 0.5990 & 0.6736 & 0.4132 & 0.4017 & 0.2497 & 0.3948 & 0.4477 & 0.3548 & 15.3 \\
\textbf{Vizsla (3-seed mean, T=8)} & 0.6055 & 0.6862 & 0.4195 & 0.4185 & 0.2840 & 0.4063 & 0.4634 & 0.3740 & 11.8 \\
\textbf{Vizsla-Open (1.66M, T=8)} & 0.5721 & 0.6549 & 0.4202 & 0.3950 & 0.3432 & 0.4069 & 0.4653 & 0.3861 & 16.3 \\
\textbf{Vizsla-MultiRep (3-seed mean, T=8)} & 0.5947 & 0.6795 & \textbf{0.4252} & \textbf{0.4237} & 0.3461 & \textbf{0.4173} & \textbf{0.4817} & \textbf{0.3984} & 21.7 \\
\bottomrule
\end{tabular*}
}

%% file: tables/ablations.tex
{\footnotesize\setlength{\tabcolsep}{2.0pt}
\begin{tabular*}{\linewidth}{@{\extracolsep{\fill}}lrrrrrrrrr@{}}
\toprule
 & \multicolumn{2}{c}{Depth} & ID & \multicolumn{3}{c}{OOD strata (Exact)} & \multicolumn{2}{c}{OOD mean} & FP-PK \\
\cmidrule(lr){2-3}\cmidrule(lr){5-7}\cmidrule(lr){8-9}
Configuration & $K$ & $T$ & Exact & GenA & GenC & GenF & Pooled & Macro & (\%) \\
\midrule
\multicolumn{10}{@{}l}{\textit{Sequential ID tuning \& over-training controls (Loop-148M, K=3)}} \\
Uncapped unweighted SFT (ID-selected) & 3 & 1 & 0.6997 & 0.1726 & 0.1868 & 0.1941 & 0.1780 & 0.1845 & 1.8 \\
Family-capped 6-ep SFT (ID-selected) & 3 & 8 & 0.6526 & 0.3515 & 0.2682 & 0.2226 & 0.3194 & 0.2808 & 6.8 \\
Seq. ID-tuned + P2D + MOPD & 3 & 8 & 0.6454 & 0.3732 & 0.2690 & 0.2241 & 0.3343 & 0.2888 & 13.1 \\
Early-stopped + 1-ep SF-MOPD (seq) & 3 & 8 & 0.6301 & 0.3674 & 0.3704 & 0.2436 & 0.3562 & 0.3271 & 9.4 \\
\multicolumn{10}{@{}l}{\textit{1D encoder unrolling \& full trunk fine-tuning (RiboLoop-160M-Beta)}} \\
End-to-end trunk fine-tuning (A2) & 5 & 1 & 0.6601 & 0.3798 & 0.3715 & 0.2417 & 0.3646 & 0.3310 & 35.7 \\
Frozen looped trunk (A1, off-depth) & 1 & 1 & 0.1849 & 0.1323 & 0.1449 & 0.2060 & 0.1424 & 0.1611 & 99.3 \\
Frozen looped trunk (A1, off-depth) & 3 & 1 & 0.4990 & 0.3545 & 0.3449 & 0.2489 & 0.3421 & 0.3161 & 85.5 \\
Frozen looped trunk (A1, native depth) & 5 & 1 & 0.5545 & 0.3890 & 0.3864 & 0.2474 & 0.3748 & 0.3409 & 74.7 \\
Frozen looped trunk (A1, unrolled depth) & 8 & 1 & 0.4964 & 0.3612 & 0.3503 & 0.1653 & 0.3398 & 0.2923 & 80.4 \\
\multicolumn{10}{@{}l}{\textit{Single-trunk Vizsla post-training \& search control (frozen RiboLoop-160M, 5.66M)}} \\
Stage a: + Zero-shock BPP/Tri + clan-val & 5 & 1 & 0.5990 & 0.4132 & 0.4017 & 0.2497 & 0.3948 & 0.3548 & 15.3 \\
Stage a: + off-policy Pair-ReMDM & 5 & 4 & 0.5707 & 0.3886 & 0.3897 & 0.2512 & 0.3757 & 0.3432 & 0.9 \\
Stage a: + off-policy Pair-ReMDM & 5 & 8 & 0.5703 & 0.3882 & 0.3888 & 0.2506 & 0.3751 & 0.3425 & 0.9 \\
Post-hoc Best-of-13 search (no retrain) & 5 & 8 & 0.6031 & 0.4233 & 0.3971 & 0.2682 & 0.4022 & 0.3628 & 12.8 \\
Stage b: + 1-ep SF-MOPD (seed 42) & 5 & 1 & 0.6052 & 0.4188 & 0.3960 & 0.2525 & 0.3975 & 0.3558 & 15.2 \\
Stage b: + Pair-ReMDM (seed 42) & 5 & 4 & 0.6089 & 0.4212 & 0.4035 & 0.2611 & 0.4017 & 0.3620 & 13.4 \\
Stage b: + Pair-ReMDM (seed 42) & 5 & 8 & 0.6087 & 0.4219 & 0.4047 & 0.2633 & 0.4026 & 0.3633 & 12.4 \\
\textbf{Stage b: + Pair-ReMDM (3-seed mean)} & 5 & 8 & 0.6055 & 0.4195 & 0.4185 & 0.2840 & 0.4063 & 0.3740 & 11.8 \\
\multicolumn{10}{@{}l}{\textit{Multi-backbone zero-gated interior-layer fusion (<2M trainable)}} \\
Vizsla-Open Stage a: SFT only (3 open FMs) & 1 & 1 & 0.5571 & 0.4110 & 0.3804 & 0.3397 & 0.3969 & 0.3770 & 19.9 \\
Vizsla-Open Stage a: + off-policy Pair-ReMDM & 1 & 8 & 0.5212 & 0.3710 & 0.3521 & 0.3233 & 0.3620 & 0.3488 & 3.3 \\
Vizsla-Open Stage b: + 1-ep SF-MOPD & 1 & 1 & 0.5693 & 0.4184 & 0.3918 & 0.3294 & 0.4036 & 0.3799 & 26.4 \\
Vizsla-Open Stage b: + Pair-ReMDM & 1 & 4 & 0.5726 & 0.4207 & 0.3949 & 0.3416 & 0.4070 & 0.3857 & 19.3 \\
\textbf{Vizsla-Open (1.66M, 3 open FMs)} & 1 & 8 & 0.5721 & 0.4202 & 0.3950 & 0.3432 & 0.4069 & 0.3861 & 16.3 \\
Vizsla-MultiRep Stage a: SFT only (4 FMs) & 5 & 1 & 0.5847 & 0.4197 & 0.4468 & 0.3653 & 0.4209 & 0.4106 & 18.7 \\
Vizsla-MultiRep Stage a: + off-policy Pair-ReMDM & 5 & 8 & 0.5444 & 0.3914 & 0.4253 & 0.3590 & 0.3963 & 0.3919 & 2.7 \\
Vizsla-MultiRep Stage b: + 1-ep SF-MOPD & 5 & 1 & 0.5907 & 0.4213 & 0.4211 & 0.3529 & 0.4147 & 0.3984 & 37.1 \\
Vizsla-MultiRep Stage b: + Pair-ReMDM & 5 & 4 & 0.5954 & 0.4243 & 0.4269 & 0.3680 & 0.4195 & 0.4064 & 26.2 \\
\textbf{Vizsla-MultiRep (1.83M, 4 frozen FMs)} & 5 & 8 & 0.5950 & 0.4242 & 0.4274 & 0.3705 & 0.4198 & 0.4074 & 23.7 \\
\bottomrule
\end{tabular*}
}

%% file: tables/paired.tex
{\footnotesize\setlength{\tabcolsep}{2.4pt}
\begin{tabular*}{\linewidth}{@{\extracolsep{\fill}}llrrrr@{}}
\toprule
Contrast & OOD view & Units & $\Delta$ (pp) & 95\% CI (pp) & $p$ \\
\midrule
\multicolumn{6}{@{}l}{\textit{Family-clustered OOD bootstrap (310 unseen families, 18,718 RNAs)}} \\
Vizsla-MultiRep vs. Seq. ID-tuned + P2D & Pooled & 310 fams & +8.55 & [+4.98, +13.59] & $<10^{-4}$ \\
Vizsla-MultiRep vs. Seq. ID-tuned + P2D & Macro & 310 fams & +11.86 & [+7.51, +17.36] & $<10^{-4}$ \\
Vizsla-Open vs. Seq. ID-tuned + P2D & Pooled & 310 fams & +7.26 & [+4.49, +11.14] & $<10^{-4}$ \\
Vizsla-Open vs. Seq. ID-tuned + P2D & Macro & 310 fams & +9.74 & [+6.46, +14.08] & $<10^{-4}$ \\
Vizsla-MultiRep vs. Single-trunk Vizsla & Pooled & 310 fams & +1.58 & [+0.04, +3.45] & 0.0204 \\
Vizsla-MultiRep vs. Single-trunk Vizsla & Macro & 310 fams & +3.91 & [-0.30, +7.00] & 0.0390 \\
Vizsla-MultiRep vs. Vizsla-Open & Pooled & 310 fams & +1.29 & [+0.19, +2.79] & 0.0084 \\
Vizsla-MultiRep vs. Vizsla-Open & Macro & 310 fams & +2.12 & [+0.36, +3.96] & 0.0102 \\
Vizsla-Open Stage b vs. Stage a (T=8) & Pooled & 310 fams & +4.49 & [+2.72, +6.40] & $<10^{-4}$ \\
Vizsla-Open Stage b vs. Stage a (T=8) & Macro & 310 fams & +3.73 & [+2.25, +6.40] & $<10^{-4}$ \\
Vizsla-MultiRep Stage b vs. Stage a (T=8) & Pooled & 310 fams & +2.35 & [+0.65, +4.03] & 0.0029 \\
Vizsla-MultiRep Stage b vs. Stage a (T=8) & Macro & 310 fams & +1.55 & [+0.03, +4.05] & 0.0232 \\
\multicolumn{6}{@{}l}{\textit{Per-RNA paired bootstrap (single-trunk Vizsla T=8 vs. matched controls)}} \\
Vizsla (T=8) vs. RiboLoop-160M A1 (frozen, K=5) & Pooled & 18,718 & +2.78 & [+2.61, +2.95] & $9.999\times10^{-5}$ \\
Vizsla (T=8) vs. Vizsla Stage a (SFT, T=1) & Pooled & 18,718 & +0.78 & [+0.64, +0.92] & $9.999\times10^{-5}$ \\
Vizsla (T=8) vs. Vizsla single-trunk (seed 42, T=1) & Pooled & 18,718 & +0.51 & [+0.46, +0.57] & $9.999\times10^{-5}$ \\
Vizsla (T=8) vs. Loop-148M SF-MOPD (seq, T=8) & Pooled & 18,718 & +4.63 & [+4.33, +4.94] & $9.999\times10^{-5}$ \\
\bottomrule
\end{tabular*}
}

%% file: tables/archiveii.tex
{\footnotesize\setlength{\tabcolsep}{2.1pt}
\begin{tabular*}{\linewidth}{@{\extracolsep{\fill}}lrrrrrrrr@{}}
\toprule
 & & \multicolumn{3}{c}{Matched 9-fam ($\le 512$ nt)} & \multicolumn{4}{c}{Full 10-fam ($\le 1{,}022$ nt, $T=8$)} \\
\cmidrule(lr){3-5}\cmidrule(lr){6-9}
Held-out family & $n$ & Loop-148M & Vizsla & $\Delta$ (pp) & Exact & Flex & PK \fscore{} & FP-PK (\%) \\
\midrule
tRNA & 557 & 0.9207 & 0.9375 & +1.68 & 0.9375 & 0.9419 & \textendash{} & 0.0 \\
5S rRNA & 1283 & 0.7436 & 0.8557 & +11.21 & 0.8557 & 0.8745 & \textendash{} & 8.4 \\
tmRNA & 462 & 0.6857 & 0.8099 & +12.42 & 0.8099 & 0.8460 & 0.8096 & 0.0 \\
RNase P & 454 & 0.6513 & 0.8018 & +15.06 & 0.8018 & 0.8162 & 0.3557 & 18.9 \\
23S rRNA & 15 / 30 & 0.7489 & 0.7866 & +3.77 & 0.7567 & 0.7706 & 0.1017 & 38.9 \\
Group I intron & 74 / 98 & 0.4016 & 0.7396 & +33.81 & 0.7097 & 0.7258 & 0.6778 & \textendash{} \\
SRP & 918 / 928 & 0.5014 & 0.7288 & +22.74 & 0.7243 & 0.7598 & \textendash{} & 18.6 \\
16S rRNA & 67 / 90 & 0.6383 & 0.7143 & +7.60 & 0.6746 & 0.6877 & 0.0762 & 38.0 \\
Telomerase & 35 / 37 & 0.1245 & 0.2378 & +11.33 & 0.2274 & 0.2349 & 0.0000 & \textendash{} \\
Group II intron & 0 / 11 & \textendash{} & \textendash{} & \textendash{} & 0.2593 & 0.2641 & \textendash{} & 9.1 \\
\midrule
\textbf{9-fam macro} ($\le 512$ nt) & 3,865 & 0.6018 & \textbf{0.7347} & \textbf{+13.29} & \textendash{} & \textendash{} & \textbf{0.5720} & \textendash{} \\
\textbf{9-fam pooled} ($\le 512$ nt) & 3,865 & 0.6799 & \textbf{0.8150} & \textbf{+13.51} & \textendash{} & \textendash{} & \textbf{0.5720} & \textendash{} \\
10-fam macro ($\le 1{,}022$ nt, $T{=}1$) & 3,950 & \textendash{} & \textendash{} & \textendash{} & 0.6772 & 0.6940 & 0.3462 & 28.7 \\
\textbf{10-fam macro} ($\le 1{,}022$ nt, $T{=}8$) & 3,950 & \textendash{} & \textendash{} & \textendash{} & \textbf{0.6757} & \textbf{0.6922} & 0.3368 & \textbf{16.5} \\
\textbf{10-fam pooled} ($\le 1{,}022$ nt, $T{=}8$) & 3,950 & \textendash{} & \textendash{} & \textendash{} & \textbf{0.8088} & \textbf{0.8306} & \textbf{0.5556} & \textbf{10.9} \\
\bottomrule
\end{tabular*}
}

%% file: appendix_method.tex
\section{Architecture, parameter ledger, and precision audit}
\label{app:training}
\paragraph{Module-level parameter breakdown across single- and multi-backbone arms.}
Single-trunk \emph{Vizsla} ($C=128$, $R=64$) totals $162{,}470{,}276$ parameters: $156{,}812{,}032$ frozen parameters in the RiboLoop-160M-Beta base encoder \citep{riboloop} (hidden width $1{,}280$, $20$ heads, SwiGLU intermediate width $3{,}392$, $1$ prelude block, $6$ weight-shared core blocks applied $K=5$ times, and $1$ coda block, with the language-modeling head omitted) plus $5{,}658{,}244$ trainable parameters in the 2D pair refiner ($512$ parameters in the gated ViennaRNA prior, $197{,}376$ in the $2\times 2$ weight-shared triangle adapter, $5{,}459{,}073$ in the seven-block axial scorer and residue-to-pair projections warm-started across $300$ compatible donor tensors, and $1{,}283$ in the Stage~a stopping head).

To test frozen multi-representation synergy under a strict $<2\mathrm{M}$ trainable parameter budget without donor warm-starting, \emph{Vizsla-Open} and \emph{Vizsla-MultiRep} compress the residue bottleneck to $d_b=128$ and the pair width to $C=64$ ($R=32$, shared looped axial core initialized from scratch). \emph{Vizsla-Open} comprises exactly $1{,}659{,}392$ trainable parameters over $833{,}429{,}867$ frozen open-source parameters (RiNALMo-giga $649{,}239{,}051$; RNA-FM $99{,}111{,}680$; ERNIE-RNA $85{,}079{,}136$). \emph{Vizsla-MultiRep} comprises exactly $1{,}826{,}055$ trainable parameters over $990{,}241{,}899$ frozen parameters (adding frozen RiboLoop-160M-Beta $156{,}812{,}032$). Within the trainable multi-backbone refiner (\emph{Vizsla-Open} / \emph{Vizsla-MultiRep}), scalar layer-mixing logits account for $60$ / $67$ parameters ($34$ RiNALMo states, $13$ RNA-FM states, $13$ ERNIE-RNA states, plus $7$ RiboLoop states), per-trunk LayerNorms $5{,}376$ / $7{,}936$, bottleneck projections $344{,}448$ / $508{,}416$, zero-initialized secondary gates $256$ / $384$, bottleneck output LayerNorm $256$, pair embeddings and state projections $73{,}472$, biophysical prior and $2\times 2$ triangle core $49{,}792$, prelude-core-coda axial scorer $1{,}185{,}408$ ($169{,}344 + 846{,}720 + 169{,}344$), and output readout plus Stage~a stopping head $324$.

\paragraph{Frozen-encoder numerical precision audit (FP32 vs.\ BF16).}
Before training multi-backbone models, we audited hidden-state numerical fidelity across all depth states on the longest locked benchmark sequences ($1{,}024$ tokens) against an IEEE FP32 CPU reference. While RiboLoop-160M, RNA-FM, and ERNIE-RNA maintain $\ge 0.9998$ per-layer cosine similarity under BF16 execution ($302\mathrm{MB}$, $190\mathrm{MB}$, and $163\mathrm{MB}$ weight VRAM), running RiNALMo-651M in BF16 induces severe activation overflow in interior layers at $1{,}024$ tokens, collapsing minimum hidden-state cosine similarity against FP32 to $0.22$. Executing frozen RiNALMo-651M in full IEEE FP32 ($2{,}477\mathrm{MB}$ weight VRAM, $6{,}850\mathrm{MB}$ peak VRAM, $52.8\mathrm{ms}$ per $1{,}024$-token forward pass) restores exact $1.0000$ cosine fidelity across all $34$ states while keeping total frozen multi-backbone memory under $3.2\mathrm{GB}$ of static weights.

\paragraph{Partition-function precomputation and Stage~a loss terms.}
Input sequences were uppercased ($\mathrm{T}\mapsto\mathrm{U}$, ambiguous IUPAC bases mapped to $\mathrm{N}$) before invoking ViennaRNA~2.8.0 (\texttt{Turner2004} parameters at $37^\circ\mathrm{C}$, \texttt{dangles=2}, canonical and wobble $\mathrm{G{\cdot}U}$ pairs enabled, isolated pairs permitted, G-quadruplexes disabled, partition function scaled by minimum free energy). Symmetric pair probabilities $P_{ij}$ were stored in FP16, summed per row in FP64 to compute $u_i = \max(0, 1 - \sum_j P_{ij})$ without cancellation, and cast back to FP16 with padding masked to zero before Eq.~\ref{eq:bpp}. On free legal candidate edges $E \subseteq \mathcal{E}(x)$ with remaining positives $Y_E = Y \cap E$ and paired endpoints $I \subseteq \{1,\dots,L\}$ possessing true partner logit $z_i^+$ and top competing false logit $z_i^- = \max_{e\in E\setminus Y_E,\, i\in e} z_e$, Eq.~\ref{eq:pairloss} evaluates
\begin{align}
  \operatorname{BCE}_{10}(E, Y_E) &= -\frac{1}{|E|}\sum_{e\in E}\Bigl[10\,\mathbf{1}[e\in Y_E]\log p_e + \mathbf{1}[e\notin Y_E]\log(1-p_e)\Bigr], \\
  \mathcal{L}_{\mathrm{Dice}}(E, Y_E) &= 1 - \frac{2\sum_{e\in Y_E} p_e + 1}{\sum_{e\in E} p_e + |Y_E| + 1}, \\
  \mathcal{L}_{\mathrm{swap}}(E, Y_E) &= \frac{1}{\max(1,|I|)}\sum_{i\in I}\log\bigl(1 + \exp(1 + z_i^- - z_i^+)\bigr),
\end{align}
averaged evenly between $M=\varnothing$ and $M_r \subset Y$ whenever $r>0$, plus $0.20\,\mathcal{L}_{\mathrm{stop}}$ on stopping logit $s_{\mathrm{stop}} - \log\sum_{e\in E}\exp(z_e)$.

\paragraph{Optimization, threshold calibration, and Pair-ReMDM tie-breaking.}
All runs used effective global batch size $16$ ($32$-nt length bucketing, BF16 pair-head autocasting, global gradient-norm clip $1.0$), fused AdamW with $(\beta_1,\beta_2)=(0.9,0.95)$, weight decay $0.02$ on rank-$\ge 2$ tensors, and peak learning rate $3\times 10^{-4}$ with $5\%$ linear warmup and cosine decay to $3\times 10^{-5}$ over $N=3{,}588$ Stage~a updates and $N=1{,}994$ Stage~b updates. We select thresholds on the 6,014 internal validation RNAs. Stage~a uses 0.30 for Vizsla, 0.26 for Vizsla-Open and 0.38 for Vizsla-MultiRep. Stage~b uses 0.62 for all three at $T\in\{1,4,8\}$. The single-trunk confirmations use EMA weights. Internal $T=4$ exact \fscore{} selects fast rather than EMA weights for all three matched seed-42 comparisons and for MultiRep seed~43, but EMA weights for seed~44. MultiRep uses initialization seed~0 for training seed~42 and the training seed itself for seeds 43 and 44. In Step~2 of Algorithm~\ref{alg:remdm}, candidate edges incident to endpoints released at round $t-1$ receive priority whenever they strictly improve the four-level lexicographic criterion relative to the released edge: (1) avoid crossing $M^{(t)}$, (2) stack $(i\pm 1, j\mp 1)$ with $M^{(t)}$, (3) avoid crossing $\widehat M^{(t-1)}$, and (4) stack with $\widehat M^{(t-1)}$, breaking ties by descending $p^{(t)}_{ij}$.

\paragraph{PDB screening.}
Of 1,992 distinct candidate chains, we exclude 1,372 with an exact sequence match, a local alignment of at least 80\% identity over at least 25 columns, or a shared Rfam family or clan with CHANRG evaluation or validation sequences, ArchiveII, bpRNA TS0 or bpRNA-new. We screen both strands with MMseqs2 and Rfam~15.1 covariance models at gathering thresholds. The remaining 620 chains supply geometry labels only for the control.

\section{Data hygiene, leakage audit, and metric definitions}
\label{app:hygiene}
Starting from the raw CHANRG training split ($123{,}223$ sequences), enforcing the $512$-nt training cap removed $5{,}692$ rows and exact uppercase ($\mathrm{T}\mapsto\mathrm{U}$) matching against the union of CHANRG Test and ArchiveII removed $54$ overlaps, leaving $117{,}477$ unique training RNAs across $3{,}707$ families ($3{,}438$ clan-or-family groups). Permuting group keys under seed~$0$ (skipping giant groups exceeding half the $5\%$ target) defined the $337$-group, $6{,}014$-RNA held-out student validation split and the disjoint $111{,}463$-RNA fitting pool. For Stage~b unlabeled rollouts, $545{,}369$ RNAcentral candidates were screened against all benchmark pools by exact match, family/clan metadata exclusions, and MMseqs2 local alignment ($\ge 80\%$ identity over $\ge 25$ aligned nt); removing $766$ homolog hits and $516{,}201$ unannotated entries yielded $28{,}402$ clean unlabeled RNAs ($0$ hits on re-query), from which $3{,}188$ were drawn without replacement. At evaluation, the $1{,}024$-token encoder window ($\le 1{,}022$ nt plus boundary tokens) excludes $374$ ID Test and $2$ GenA sequences ($0$ in GenC or GenF), defining the locked $32{,}414$-RNA cohort ($13{,}696$ ID, $12{,}497$ GenA, $4{,}424$ GenC, $1{,}797$ GenF). All reference pairs (including non-canonical pairs outside $\mathcal{E}(x)$) remain in the ground-truth denominator.

\section{Proof and numerical check of Proposition~\ref{prop:identity}}
\label{app:identity}
\begin{proof}[Proof of Proposition~\ref{prop:identity}]
Fix any input sequence $x$, valid-residue mask $V \in \{0,1\}^{L\times L}$, partial matching $M^{(t)}$, and finite primary encoder states. In Eq.~\ref{eq:trunkgate}, setting $g^{\mathrm{tr}}_m = \mathbf{0} \in \mathbb{R}^{d_b}$ zeros every secondary branch $g^{\mathrm{tr}}_m \odot (U_m \bar H^{(m)}) = \mathbf{0}$, reducing $B$ identically to $\operatorname{LN}_{\mathrm{out}}(U_1 \bar H^{(1)})$ while leaving $\partial \mathcal{L}/\partial g^{\mathrm{tr}}_m = \sum_i (\partial \mathcal{L}/\partial \tilde B_i) \odot (U_m \bar H^{(m)}_i)$ nonzero whenever upstream sensitivities and $U_m \bar H^{(m)}$ are nonzero. Next, given finite pre-adapter pair state $Z_{\mathrm{before}} \in \mathbb{R}^{L\times L\times C}$, setting $g = \mathbf{0} \in \mathbb{R}^C$ in Eq.~\ref{eq:bpp} yields $Z^{(1)} = Z_{\mathrm{before}}$. In the first outgoing triangle update (Eq.~\ref{eq:triangle}), finite $\tilde Z = \operatorname{LN}(Z^{(1)})$ produces finite gated factors $\operatorname{LN}(C^{\mathrm{out}}_{ij}) \odot \sigma(W_G \tilde Z_{ij})$; multiplying by bias-free $W_O = \mathbf{0} \in \mathbb{R}^{C\times R}$ gives an identically zero residual. Induction across the incoming update, the second triangle block, and the second shared pass yields $Z_{\mathrm{after}} = Z_{\mathrm{before}}$ and $f_{\mathrm{score}}(Z_{\mathrm{after}}) = f_{\mathrm{score}}(Z_{\mathrm{before}})$, with nonzero first-step gradients $\partial \mathcal{L}/\partial g = \sum_{i,j} (\partial \mathcal{L}/\partial Z_{\mathrm{after},ij}) \odot (W_{\mathrm{bpp}}[P_{ij},u_i,u_j]^{\mathsf T})$ and $\partial \mathcal{L}/\partial W_O = \sum_{i,j} V_{ij}(\partial \mathcal{L}/\partial Z_{\mathrm{after},ij})\bigl[\operatorname{LN}(C_{ij})\odot\sigma(W_G\tilde Z_{ij})\bigr]^{\mathsf T}$.
\end{proof}

We verified Proposition~\ref{prop:identity} numerically on live checkpoints: at step~$0$, the maximum absolute pair-logit discrepancy before versus after inserting the zero-gated modules was $\max_{i,j}|\Delta z_{ij}| = 0.0$ in both IEEE FP32 and BF16, while the initial backward pass produced nonzero parameter gradients ($\|\nabla_g\|_\infty = 3.25\times 10^{-3}$ and $\min_{\text{dirs}}\|\nabla_{W_O}\|_\infty = 2.21\times 10^{-2}$).

%% file: tables/confirmations_imrad.tex
{\footnotesize\setlength{\tabcolsep}{2.0pt}
\begin{tabular*}{\linewidth}{@{\extracolsep{\fill}}lrrrrrr@{}}
\toprule
 & \multicolumn{3}{c}{OOD pooled exact} & \multicolumn{3}{c}{OOD equal-stratum exact} \\
\cmidrule(lr){2-4}\cmidrule(lr){5-7}
Model / seed & $T=1$ & $T=4$ & $T=8$ & $T=1$ & $T=4$ & $T=8$ \\
\midrule
Vizsla: 42 & 0.3975 & 0.4017 & 0.4026 & 0.3558 & 0.3620 & 0.3633 \\
Vizsla: 43 & 0.3967 & 0.4019 & 0.4023 & 0.3586 & 0.3659 & 0.3668 \\
Vizsla: 44 & 0.4063 & 0.4130 & 0.4140 & 0.3777 & 0.3901 & 0.3921 \\
\textbf{Vizsla: Mean} & \textbf{0.4002} & \textbf{0.4055} & \textbf{0.4063} & \textbf{0.3640} & \textbf{0.3726} & \textbf{0.3740} \\
Vizsla: Sample SD & 0.0053 & 0.0065 & 0.0066 & 0.0119 & 0.0152 & 0.0157 \\
\addlinespace[2pt]
Vizsla-MultiRep: 42 & 0.4147 & 0.4195 & 0.4198 & 0.3984 & 0.4064 & 0.4074 \\
Vizsla-MultiRep: 43 & 0.4110 & 0.4143 & 0.4142 & 0.3942 & 0.3993 & 0.3995 \\
Vizsla-MultiRep: 44 & 0.4125 & 0.4176 & 0.4178 & 0.3813 & 0.3875 & 0.3882 \\
\textbf{Vizsla-MultiRep: Mean} & \textbf{0.4127} & \textbf{0.4171} & \textbf{0.4173} & \textbf{0.3913} & \textbf{0.3977} & \textbf{0.3984} \\
Vizsla-MultiRep: Sample SD & 0.0019 & 0.0026 & 0.0028 & 0.0089 & 0.0095 & 0.0096 \\
\midrule
 & \multicolumn{6}{c}{Additional endpoints at $T=8$} \\
\cmidrule(lr){2-7}
Model / seed & ID exact & OOD flex & GenF exact & ID PK F1 & OOD PK F1 & OOD FP-PK (\%) \\
\midrule
Vizsla: 42 & 0.6087 & 0.4566 & 0.2633 & 0.0217 & 0.0203 & 12.40 \\
Vizsla: 43 & 0.6081 & 0.4595 & 0.2674 & 0.0209 & 0.0112 & 9.99 \\
Vizsla: 44 & 0.5997 & 0.4741 & 0.3214 & 0.0257 & 0.0137 & 12.99 \\
\textbf{Vizsla: Mean} & \textbf{0.6055} & \textbf{0.4634} & \textbf{0.2840} & \textbf{0.0227} & \textbf{0.0151} & \textbf{11.79} \\
Vizsla: Sample SD & 0.0051 & 0.0094 & 0.0324 & 0.0026 & 0.0047 & 1.59 \\
\addlinespace[2pt]
Vizsla-MultiRep: 42 & 0.5950 & 0.4843 & 0.3705 & 0.0249 & 0.0153 & 24.18 \\
Vizsla-MultiRep: 43 & 0.5911 & 0.4790 & 0.3594 & 0.0222 & 0.0166 & 18.70 \\
Vizsla-MultiRep: 44 & 0.5979 & 0.4817 & 0.3084 & 0.0275 & 0.0132 & 22.17 \\
\textbf{Vizsla-MultiRep: Mean} & \textbf{0.5947} & \textbf{0.4817} & \textbf{0.3461} & \textbf{0.0249} & \textbf{0.0150} & \textbf{21.69} \\
Vizsla-MultiRep: Sample SD & 0.0034 & 0.0026 & 0.0331 & 0.0027 & 0.0017 & 2.77 \\
\bottomrule
\end{tabular*}
}